\pdfoutput=1
\documentclass[10pt]{article}
\usepackage[letterpaper,margin=0.75in,top=1in,bottom=1in,footskip=0.45in]{geometry}
\usepackage[utf8]{inputenc}
\usepackage[T1]{fontenc}
\usepackage{times}
\usepackage{array}
\usepackage[square,sort]{natbib}
\setcitestyle{authoryear,square,citesep={,},aysep={,},yysep={,}}
\usepackage{xcolor}
\definecolor{linkblue}{RGB}{30,60,190}
\usepackage[hyperfootnotes=false,colorlinks=true,linkcolor=linkblue,citecolor=linkblue,urlcolor=linkblue]{hyperref}
\usepackage{url}
\usepackage{titlesec}
\titleformat{\part}[block]{\LARGE\bfseries}{Part \thepart\enspace--}{0.5em}{}
\titlespacing*{\part}{0pt}{20pt plus 3pt minus 2pt}{8pt plus 2pt}
\titleformat{\section}{\Large\bfseries}{\thesection}{0.8em}{}
\titleformat{\subsection}{\large\bfseries}{\thesubsection}{0.8em}{}
\titleformat{\subsubsection}{\normalsize\bfseries}{\thesubsubsection}{0.8em}{}
\titlespacing*{\section}{0pt}{16pt plus 3pt minus 2pt}{8pt plus 2pt}
\titlespacing*{\subsection}{0pt}{12pt plus 3pt minus 2pt}{6pt plus 2pt}
\titlespacing*{\subsubsection}{0pt}{10pt plus 2pt minus 2pt}{4pt plus 1pt}
\titleformat{\paragraph}[runin]{\normalsize\bfseries}{}{0pt}{}
\titlespacing*{\paragraph}{0pt}{8pt plus 2pt minus 1pt}{0.8em}
\usepackage[labelfont=bf,labelsep=colon,font=small]{caption}

\usepackage{amsmath,amssymb,amsthm}
\usepackage{microtype}
\usepackage{enumitem}
\allowdisplaybreaks[1]
\usepackage{graphicx}
\usepackage{booktabs}
\usepackage{tikz}
\usetikzlibrary{angles,quotes}

\newcommand{\R}{\mathbb{R}}
\newcommand{\dk}{d_k}

\newcommand{\Asph}{A_{\mathrm{sph}}}
\newcommand{\Nmax}{N_{\mathrm{ident}}}
\newcommand{\graw}{\gamma}
\newtheoremstyle{preprint}{6pt plus 2pt}{6pt plus 2pt}{\normalfont}{}{\bfseries}{.}{0.5em}%
  {\thmname{#1}\thmnumber{ #2}\thmnote{ \normalfont(#3)}}
\theoremstyle{preprint}
\newtheorem{theorem}{Theorem}
\newtheorem{lemma}[theorem]{Lemma}
\newtheorem{corollary}[theorem]{Corollary}
\newtheorem{proposition}[theorem]{Proposition}

\usepackage{needspace}
\newtheorem{remark}[theorem]{Remark}
\newtheorem{definition}[theorem]{Definition}

\newtheorem{example}[theorem]{Example}

\title{Linear Attention Has Superlinear Capacity}

\author{Hao Guo \qquad Sudhaunshu Hardikar \qquad Simon Dennis \qquad Rivaan Patil \qquad Kevin Shabahang\\[10pt]
i14}
\date{}

\makeatletter
\renewcommand{\@maketitle}{%
  \newpage\null\vskip 0.3in
  \begin{center}
    {\LARGE \@title \par}\vskip 1.6em
    {\large \lineskip .5em \begin{tabular}[t]{c}\@author\end{tabular}\par}
  \end{center}\par\vskip 1.2em}
\makeatother
\renewenvironment{abstract}{%
  \begin{center}\bfseries\large Abstract\end{center}\vspace{-0.6em}
  \list{}{\leftmargin=0.55in\rightmargin=0.55in\parsep=4pt}\item\relax\parindent=1.5em}%
  {\endlist\vskip 1.5em}

\begin{document}
\maketitle
\renewcommand{\thefootnote}{}\footnotetext{Correspondence to: \texttt{\{simon.dennis,\,hao.guo,\,rivaan.patil,\,kevin.shabahang\}@i14.ai}, \texttt{sudhaunshu.hardikar@gmail.com}.}\renewcommand{\thefootnote}{\arabic{footnote}}

\begin{abstract}
An attention head can be viewed as an associative memory in which queries retrieve stored key-value associations. This raises the question of capacity: how many associations can it reliably store and retrieve? Capacity is often studied using randomly sampled keys and values. While this models typical-case retrieval under a specified distribution, it does not reveal how many associations the memory mechanism itself can support when the representations are well chosen.

We study the capacity question under a different assumption: that the key and value representations can be flexibly chosen, but must remain fixed while supporting successful retrieval under every assignment of values to keys. We call the resulting notion of capacity \emph{permutation-independent capacity}, and study its bounds for the simplest form of linear attention, namely \emph{Hebbian linear attention}, whose state is a plain sum of outer products of keys and values.

To make this precise, we formulate two types of criteria for successful retrieval. The first is \emph{reconstruction}, which requires that the vector retrieved from a key be equal to the correct value, or lie within a prescribed tolerance that excludes every other candidate. The second is \emph{identification}, which requires that the retrieved vector be closer to the correct value than to any other candidate value.

When the key and value dimensions are both $d$, we show that while a Hebbian linear attention head has capacity $d$ for exact reconstruction, its capacity for approximate reconstruction, as well as for identification, is superlinear. More precisely, we give explicit constructions achieving $\Omega(d^{5/4})$ associations for approximate reconstruction and $\Omega(d^{3/2})$ for identification. For approximate reconstruction, we also establish a stronger probabilistic lower bound of $\Omega(d^{4/3}/(\log d)^{1/3})$. Additionally, we establish an $O(d^2)$ upper bound valid for more general linear reads, under either approximate reconstruction or identification.

Taken together, our results show that the capacity of linear attention is substantially greater than previously suggested by analyses with randomly sampled representations. Viewed as an associative memory, even under the requirement of permutation independence, linear attention can reliably retrieve superlinearly many associations in the key and value dimensions, while remaining subject to a quadratic upper bound.
\end{abstract}

\section*{Introduction}
An associative memory retains associations between objects, such as words or concepts, so that presenting one object allows the memory to retrieve its associate. When these associations are represented by key-value vector pairs, we can ask how many associations a given memory mechanism, in particular an attention head, can reliably retrieve.

Capacity analyses often model keys and values as random samples \citep{zhong2025associative,xiao2025capacity,barnfield2026sharp}. Such models describe typical-case retrieval under a specified distribution, but leave open how many associations the memory mechanism itself can support when the representations are well chosen.

We therefore ask how many associations can be retrieved when the key and value vectors may be chosen to favour retrieval, rather than drawn at random. Choosing the representations in this way measures the storage capacity of the memory mechanism itself, rather than that of a model optimised for other tasks. However, this can lead to degenerate cases in which capacity becomes infinite for trivial reasons (see Section~\ref{sec:framework}). Since a memory should be able to hold any associations between its keys and values, we require one fixed choice of key-value representations to support retrieval under every assignment of values to keys. We call the capacity for retrieval under this condition \emph{permutation-independent}.

This notion of capacity applies to a broad class of memory mechanisms, of which attention mechanisms such as softmax and linear attention can be viewed as examples. Our focus here is on the simplest form of linear attention, namely Hebbian linear attention, in which associations between keys and values are compressed into a single matrix $W=\sum_i v_i k_i^\top$, whose size is independent of the number of associations $N$ \citep{katharopoulos2020transformers,schlag2021fastweight}. A query then retrieves a weighted sum of the stored values, weighted by its similarity to each key. By \emph{Hebbian} we mean that the state is this plain sum of outer products, without the gating, decay or delta-rule updates of models such as Gated Linear Attention \citep{yang2024gla}, Mamba-2 \citep{dao2024mamba2} or DeltaNet \citep{yang2024deltanet} and its variants \citep{yang2025gateddelta}. Our upper bound of order $d_kd_v$ for identification and approximate reconstruction, however, holds for any state that is read linearly at the stored keys, including the states of such models.

We distinguish between two broad types of successful retrieval. The first is \emph{reconstruction}, in which the output must reproduce the correct value, either exactly or approximately. The second is \emph{identification}, in which the output need only be closer to the correct value than to any other candidate. We give precise definitions of these criteria in Section~\ref{sec:capacities}.

%Allowing a prescribed reconstruction error might seem to interpolate between these requirements, but an error bound alone is too weak. By clustering distinct values sufficiently closely, one can achieve arbitrarily small error for arbitrarily many associations in fixed dimensions, under every assignment (Example~\ref{ex:clustered-reconstruction}). We therefore consider \emph{approximate reconstruction}: the target, and only the target, must lie within a prescribed radius of the output, with the same radius for all reads. This is stronger than identification, which requires only the correct ranking on each read.

We investigate the capacity of Hebbian linear attention as a function of the key and value dimensions $d_k$ and $d_v$, for each notion of retrieval, with the corresponding capacities denoted by $N_{\rm exact}$, $N_{\rm approx}$ and $N_{\rm ident}$. We find that Hebbian linear attention has superlinear capacity for approximate reconstruction and identification, whereas its exact reconstruction capacity is only linear. In the balanced case $d_k=d_v=d$, we can summarise our findings as follows:
\par\noindent\begin{minipage}{\linewidth}
\captionsetup{hypcap=false}
\captionof{table}{Permutation-independent capacity bounds for Hebbian linear attention. The lower bounds are achieved by explicit constructions; the tolerance $\varepsilon>0$ is fixed independently of $d$, and the exponents in the bounds do not depend on it. A more complete version of this table, which distinguishes the key and value dimensions and includes the probabilistic bound, is Table~\ref{tab:general-capacities} in Section~\ref{sec:discussion}.}\label{tab:principal-capacities}
\centering
\renewcommand{\arraystretch}{1.2}
\begin{tabular}{llccl}
\toprule
Retrieval criterion & Capacity & Lower bound & Upper bound & Proved in\\
\midrule
Exact reconstruction & $N_{\rm exact}(d)$ & $d$ & $d$ & Theorem~\ref{thm:content}\\
Approximate reconstruction & $N_{\rm approx}(d;\varepsilon)$ & $\Omega(d^{5/4})$ & $O(d^2)$ & Theorems~\ref{thm:unamb}, \ref{thm:count}\\
Identification & $N_{\rm ident}(d)$ & $\Omega(d^{3/2})$ & $O(d^2)$ & Theorems~\ref{thm:root}, \ref{thm:count}\\
\bottomrule
\end{tabular}
\par\medskip
\end{minipage}

For approximate reconstruction, we also establish the stronger probabilistic lower bound $N_{\rm approx}(d;\varepsilon)=\Omega(d^{4/3}/(\log d)^{1/3})$ for every fixed $\varepsilon>0$ (Appendix~\ref{app:randomunamb}).

The common quadratic upper bound, proved in Theorem \ref{thm:count}, applies more generally to any linear read. %Table~\ref{tab:general-capacities} in Section~\ref{sec:discussion} summarises the bounds when the key and value dimensions need not be equal.

%The progression of these bounds reflects what the head must control about the interference. For exact reconstruction the interference must cancel on every read. For reconstruction with a common radius, the error may be appreciable if its length varies little enough for one radius to separate all targets from all competitors. By choosing the values at random we obtain the stronger existence bound $N_{\rm approx}(d,d;\varepsilon)=\Omega(d^{\frac{4}{3}}/(\log d)^{\frac{1}{3}})$ for every fixed $\varepsilon>0$ (Appendix~\ref{app:randomunamb}). For identification, only the projection of the error onto the difference between two candidates affects their ranking. This permits larger blocks of interacting keys in our explicit construction. The optimal exponents for common-radius reconstruction and identification remain open.
%
%The role of randomness here also distinguishes our question from a related one about identification. Given randomly sampled associations, one can ask with what probability there exists a linear map that ranks every sampled target first \citep{barnfield2026sharp,giorlandino2026factual}. In our probabilistic construction we draw the value vectors only once. The resulting sets of keys and values must then support all $N!$ assignments, with the state for each assignment determined by the Hebbian write. Associative-recall benchmarks address the empirical performance of trained sequence models \citep{arora2024zoology,arora2024based}. Appendix~\ref{sec:related} discusses both comparisons.

\Needspace{6\baselineskip}
\par\medskip\noindent\textbf{Structure of the paper.}\par
Part~\ref{part:framework} sets up a general framework for capacity. Section~\ref{sec:model} introduces associative memories, with Hebbian linear attention, the least-squares memory and softmax attention as examples. Section~\ref{sec:framework} defines criteria for successful retrieval (exact reconstruction, approximate reconstruction, and identification), as well as permutation-independent capacity. In Section~\ref{sec:criteria}, we develop sufficient conditions for successful retrieval and bounds on interference, and then prove a universal identification upper bound for linear reads.

Part~\ref{part:bounds} develops detailed capacity bounds for Hebbian linear attention. Section~\ref{sec:geometry} introduces root blocks and mutually unbiased bases, the geometric ingredients of our superlinear bounds. Sections~\ref{sec:content}, \ref{sec:upper} and~\ref{sec:approx} deal with capacity bounds for exact reconstruction, identification and approximate reconstruction, respectively. In Section~\ref{sec:discussion}, we discuss the results and open questions. 

The appendices fall into two groups: Appendices~\ref{app:proofs}--\ref{app:randomunamb} contain proofs and supporting results for the main text, and Appendices~\ref{app:intermediate}--\ref{app:context} contain further results and a review of related work. Table~\ref{tab:appendices} at the start of the appendices lists their contents. 

%Appendix~\ref{app:separated} gives supporting bounds on reconstruction error when the values have a fixed positive separation.

\Needspace{10\baselineskip}
\part{A General Framework for Memory Capacity}\label{part:framework}
\section{Associative memory and attention}
\label{sec:model}\label{sec:two}
Suppose we wish to store a collection of associations between abstract objects, such as words or concepts,
\[
a_1\rightsquigarrow b_1,\qquad a_2\rightsquigarrow b_2,\qquad\ldots,\qquad a_N\rightsquigarrow b_N.
\]
An associative memory should allow us to retrieve the object $b_i$ when presented with a cue $a_i$. We assume that the $a_i$ are distinct, as are the $b_i$.\footnote{One might also wish to store repeated associates, as in $a_1\rightsquigarrow b$ and $a_2\rightsquigarrow b$, but this would only make retrieval easier.}

To formulate this task mathematically, we represent the objects by elements of a \emph{key space} $\mathcal K$ and a \emph{value space} $\mathcal V$. In general these could be any metric spaces; throughout this paper we take them to be Euclidean, $\mathcal K=\mathbb R^{d_k}$ and $\mathcal V=\mathbb R^{d_v}$, equipped with their standard inner products. We represent the $a_i$ by distinct keys $k_i\in\mathcal K$ and the $b_i$ by distinct values $v_i\in\mathcal V$.

\begin{definition}[Associative memory mechanism]\label{def:memory-mechanism}
Let $\mathcal C$ be the collection of nonempty finite sets of associations
\[
B=\{(k_1,v_1),\ldots,(k_N,v_N)\}\subseteq\mathcal K\times\mathcal V
\]
with distinct keys. A \emph{memory mechanism} consists of a \emph{state space} $\mathcal S$ and two maps,
\[
\operatorname{Write}\colon\mathcal C\longrightarrow\mathcal S,
\qquad
\operatorname{Read}\colon\mathcal S\times\mathcal K\longrightarrow\mathcal V.
\]
Writing produces a state $s=\operatorname{Write}(B)$ from a given set of associations, while reading takes this state, together with a query $q\in\mathcal K$, and returns an output $y(q)=\operatorname{Read}(s,q)$. In most of what follows, we confine ourselves to the case where the query is equal to one of the stored keys, i.e. \(q=k_i\) for some $i$. This corresponds to retrieval with \emph{exact cues}. We do not treat inexact cues; requiring retrieval from perturbed cues as well can only lower the capacity, so our upper bounds also apply there, and our identification lower bounds tolerate small perturbations of the cues (Section~\ref{sec:capacities}). 

%In this case,
%\[
%y_i=\operatorname{Read}(\operatorname{Write}(B),k_i).
%\]
\end{definition}

To illustrate, here are three examples that fit into this framework: Hebbian linear attention, the least-squares memory and softmax attention. The remainder of the paper is almost entirely concerned with the first.

%Denote by \(K\in\mathbb R^{N\times d_k}\) and \(V\in\mathbb R^{N\times d_v}\) the matrices whose \(j\)-th rows are \(k_j^\top\) and \(v_j^\top\). Given a query \(q\in\mathcal K\), an attention head returns the read
%\[
%y(q)=\sum_{j=1}^N a_j(q;K)v_j,
%\]
%where the \emph{attention weights} \(a_j(q;K)\) may depend on all the keys.

\subsection{Example: Hebbian linear attention}\label{sec:hebbian}
In Hebbian linear attention, the fixed-size state is a matrix $W\in\mathcal S=\mathbb R^{d_v\times d_k}$, representing a linear map $W\colon\mathcal K\to\mathcal V$. The write operation compresses the associations into this matrix by summing the outer products of the keys and values:
\[
\operatorname{Write}(B)=W=\sum_{j=1}^N v_jk_j^\top.
\]
The simplest way to query this state is the (unnormalised) \emph{Hebbian read},
\[
y_{\mathrm{Hebb}}(q)=\operatorname{Read}(W,q)=Wq
=\sum_{j=1}^N\langle q,k_j\rangle v_j.
\]
%Since the dimensions of $W$ are independent of $N$, successful retrieval depends sensitively on interference from the other associations.

There are several ways to modify the Hebbian read through normalisation. One is to divide the output by the sum of the attention weights $\langle q,k_j\rangle$, which may be positive or negative, giving the \emph{row-normalised read}
\[
y_{\mathrm{row}}(q)=\frac{Wq}{\sum_j\langle q,k_j\rangle}.
\]
Another is to normalise the output vector itself, giving the \emph{output-normalised read}
\[
y_{\mathrm{unit}}(q)=\frac{Wq}{\|Wq\|}.
\]
Both formulas require nonzero denominators. To regard them as well-defined read maps in the sense introduced above, we adopt the convention that the output is zero whenever the denominator vanishes. For row normalisation the state is $(W,z)$, where writing also retains $z=\sum_j k_j$, and the denominator is $\langle q,z\rangle$. These variants have different reconstruction properties, as illustrated by the simplex example in Section~\ref{sec:simplex-read}.

In the rest of the paper, we use the unnormalised read as our baseline, since it allows for a clearer analysis of interference.

\subsection{Example: least-squares memory}\label{sec:ls-example}
The least-squares memory has the same state space and read as Hebbian linear attention, but a different write. Let $K\in\mathbb R^{N\times d_k}$ and $V\in\mathbb R^{N\times d_v}$ be the matrices whose $j$th rows are $k_j^\top$ and $v_j^\top$. Instead of summing outer products, writing stores a matrix that minimises the total squared error of the reads at the keys,
\[
\|WK^\top-V^\top\|_F^2=\sum_{j=1}^N\|Wk_j-v_j\|^2 ,
\]
where $\|\cdot\|_F$ denotes the Frobenius norm. We take
\[
\operatorname{Write}(B)=W=V^\top(K^+)^\top,
\]
where $K^+$ is the Moore--Penrose pseudoinverse of $K$.\footnote{Other minimisers exist when the keys do not span $\mathcal K$, but they give the same reads at the keys.} The read is again $\operatorname{Read}(W,q)=Wq$, which we call the \emph{least-squares read}. It is a weighted sum of the stored values,
\[
y_{\mathrm{LS}}(q)=Wq=\sum_{j=1}^N\big((K^+)^\top q\big)_j\,v_j .
\]
At $q=k_i$ the weights are $\big((K^+)^\top k_i\big)_j=\Pi_{ij}$, where $\Pi=KK^+$ is the orthogonal projector onto the column space of $K$. 
%In particular, if the keys are linearly independent, then $\Pi=I$ and every read at a key is exact. 

Started from zero, the \emph{delta rule} \citep{widrow1960adaptive} approaches this state $W$. Its update $W\leftarrow W+\beta\,(v_j-Wk_j)k_j^\top$, used in fast weight programmers and DeltaNet \citep{schlag2021fastweight,yang2024deltanet}, is a gradient step of size $\beta>0$ on $\frac12\|Wk_j-v_j\|^2$. Repeated passes over the associations, with suitably decreasing step sizes, converge to a minimiser.

\subsection{Example: softmax attention}
In contrast to the above two examples, softmax attention retains the key-value associations explicitly: writing consists of storing the keys and values in a key-value (KV) cache, without loss of information. The state is the association set itself, so we may take $\mathcal S=\mathcal C$ with write operation $\operatorname{Write}(B)=B$. For a fixed \emph{inverse temperature} $\beta>0$, the read is
\[
y_{\mathrm{softmax}}(q)=\operatorname{Read}(B,q)=\sum_{j=1}^N
\frac{\exp(\beta\langle q,k_j\rangle)}
{\sum_{\ell=1}^N\exp(\beta\langle q,k_\ell\rangle)}v_j.
\]
%The softmax coefficients in this sum are its attention weights; they are positive and sum to one, so the read is a weighted average of the values and need not reproduce the target exactly. However, if one key is uniquely best matched to the query, increasing $\beta$ concentrates the weight on that key, and the output approaches its assigned value. Thus, in the large-$\beta$ limit, softmax attention retrieves a stored association through similarity-based, ``winner-takes-all'' selection.

In Section~\ref{sec:framework}, we develop precise criteria for successful retrieval. In Part~\ref{part:bounds} we analyse the capacity of the unnormalised Hebbian read under these criteria.

\paragraph{Relation to associative memory models.}
Matrix memories that store associations as a sum of outer products go back to \citet{anderson1970} and \citet{kohonen1972}, and were later compared with convolution-based and other global-matching models of human memory \citep{pike1984,humphreys1989}. The interpretation of attention as associative memory builds on several lines of work. Dense associative memories replace the quadratic interactions of the classical Hopfield network with higher-order or exponential ones. This raises the number of storable patterns from linear in the dimension to polynomial \citep{krotov2016dense} and exponential \citep{demircigil2017}. \citet{ramsauer2021hopfield} show that the update of a continuous modern Hopfield network is softmax attention, and that such networks can store exponentially many well-separated patterns. \citet{bricken2021sdm} show that attention approximates the read of sparse distributed memory. For linear attention, \citet{schlag2021fastweight} identify the state with a fast-weight memory built by additive outer-product updates. They note that retrieval without interference requires orthogonal keys, so this memory holds at most $d_k$ associations, and they introduce the delta rule to overwrite old ones. These views attach capacity claims to attention, which raises the question of how many associations a fixed-size linear state can actually support. We show that the answer depends on the retrieval criterion: the limit $d_k$ is sharp for exact reconstruction (Section~\ref{sec:content}), but weaker criteria allow superlinearly many associations (Sections~\ref{sec:upper} and~\ref{sec:approx}).

Capacity statements in these models depend on the retrieval rule and the assumptions on stored patterns and cues. In particular, exponential storage results for modern Hopfield networks concern nonlinear retrieval with access to the stored patterns and their own separation and noise assumptions. Their capacity guarantees must therefore be distinguished from those for a fixed-dimensional linear state with read $Wq$. Appendix~\ref{app:context} compares our results with these and other capacity analyses, and Appendix~\ref{thy:T3} analyses the least-squares read, the converged state of the delta rule.

\section{Definitions of memory capacity}
\label{sec:framework}

The retrieval behaviour of an attention head depends both on the geometry of the representations and on the read and write rules. Thus to measure memory capacity, we must specify how the key and value representations are chosen.

\subsection{How are key and value representations chosen?}\label{sec:representations}

With notation as in Section~\ref{sec:model}, let the $a_i$ and $b_i$ be represented by distinct unit keys $k_i\in\mathcal K=\mathbb R^{d_k}$ and distinct unit values $v_i\in\mathcal V=\mathbb R^{d_v}$. The role of the unit normalisation is discussed in Remark~\ref{rem:unit-norms}.

From this we obtain a Hebbian state
\[
W=\sum_{i=1}^N v_i k_i^\top.
\]
Ideally, successful retrieval would mean that
\[
Wk_i=v_i,\qquad i=1,\ldots,N.
\]
A first definition of capacity would be the supremum of the numbers $N$ for which such representations exist in the given dimensions. However, as the following example shows, this allows representations to be chosen to encode the associations directly, giving unbounded capacity whenever $d_k\geq 3$ and $d_v\geq 2$.

\begin{example}[Unbounded capacity with assignment-dependent representations]\label{ex:polygon-capacity}
We construct keys and values as vertices of a regular polygon. First consider the case of $d_k=3$ and $d_v=2$. Take any $N\ge3$, and consider the regular unit $N$-gon in $\mathbb R^2$ with vertices
\begin{equation}\label{eq:unit-polygon}
x_j=\left(\cos\left(\frac{2\pi j}{N}\right),\sin\left(\frac{2\pi j}{N}\right)\right)^\top,
\qquad j=1,\ldots,N.
\end{equation}
Write $P_N=\{x_1,\ldots,x_N\}$; we also use the same notation for any isometric copy of $P_N$ in either $\mathcal K$ or $\mathcal V$. One verifies  directly (or see Lemma~\ref{lem:polygon-identities} in Appendix~\ref{app:intermediate}) that
\begin{equation}\label{eq:polygon-identities-example}
\sum_{j=1}^N x_j=0,
\qquad
\sum_{j=1}^N x_jx_j^\top=\frac N2 I_2,
\end{equation}
where $I_2$ is the $2\times 2$ identity matrix. Define the values and keys by $v_j=x_j$ and
\[
k_j=\left(
\sqrt{\frac{2}{N}}\cos\left(\frac{2\pi j}{N}\right),
\sqrt{\frac{2}{N}}\sin\left(\frac{2\pi j}{N}\right),
\sqrt{1-\frac{2}{N}}
\right)^\top.
\]
Then both $k_j$ and $v_j$ have unit norm, and it follows from Eq.~\eqref{eq:polygon-identities-example} that
\[
W=\sum_{j=1}^N v_jk_j^\top
=\left[\sqrt{\tfrac N2}\,I_2\ \ 0\right].
\]
Thus $Wk_j=v_j$ for every $j$, with $N$ arbitrary. For any $d_k\geq 3$ and $d_v\geq 2$, we may embed a copy of this construction into $\mathcal{K}$ and $\mathcal{V}$ by setting all other coordinates equal to zero, to obtain unbounded capacity in those dimensions. Figure~\ref{fig:fixed-polygon} illustrates the construction for $N=6$.

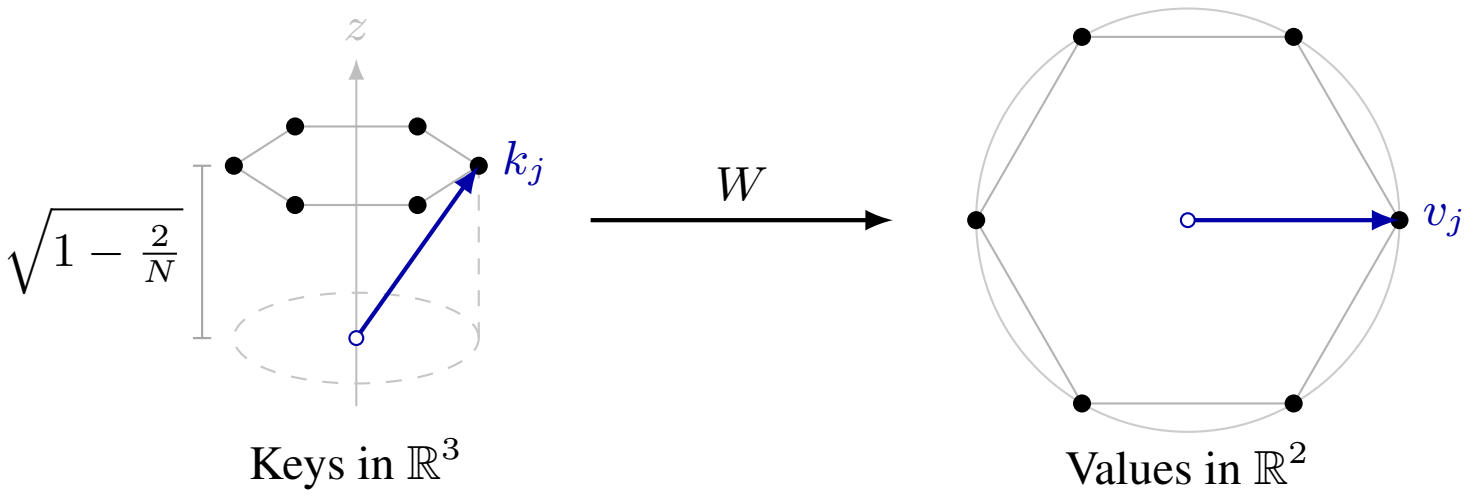
\begin{figure}[htbp]
\centering
\begin{tikzpicture}[>=latex,font=\small]
  % The oblique view preserves height and foreshortens the second horizontal axis.
  \begin{scope}[xshift=-2.5cm]
    \draw[gray!50,->] (0,-.45)--(0,1.85) node[above] {$z$};
    \draw[gray!45,dashed] (0,0) ellipse (.81 and .30);
    \draw[gray!45,dashed] (.81,0)--(.81,1.14);
    \draw[gray!60] (.81,1.14) \foreach \i in {1,...,6}
      {--({.81*cos(60*\i)},{1.14+.30*sin(60*\i)})};
    \foreach \i in {0,...,5}
      \fill ({.81*cos(60*\i)},{1.14+.30*sin(60*\i)}) circle (1.7pt);
    \draw[thick,blue!65!black,->] (0,0)--(.81,1.14);
    \node[right,blue!65!black] at (.84,1.16) {$k_j$};
    \draw[blue!65!black,fill=white] (0,0) circle (1.3pt);
    \draw[gray!70] (-1.02,0)--(-1.02,1.14);
    \foreach \h in {0,1.14} \draw[gray!70] (-1.08,\h)--(-.96,\h);
    \node[left] at (-1.02,.58) {$\sqrt{1-\tfrac{2}{N}}$};
    \node at (0,-.83) {Keys in $\mathbb R^3$};
  \end{scope}
  \draw[thick,->] (-.95,.78)--(1.05,.78) node[midway,above] {$W$};
  \begin{scope}[shift={(3,.78)}]
    \draw[gray!40] (0,0) circle (1.4);
    \draw[gray!60] (0:1.4) \foreach \i in {1,...,6} {--(60*\i:1.4)};
    \foreach \i in {0,...,5} \fill (60*\i:1.4) circle (1.7pt);
    \draw[thick,blue!65!black,->] (0,0)--(0:1.4);
    \node[right,blue!65!black] at (1.43,0) {$v_j$};
    \draw[blue!65!black,fill=white] (0,0) circle (1.3pt);
    \node at (0,-1.61) {Values in $\mathbb R^2$};
  \end{scope}
\end{tikzpicture}
\caption{Exact retrieval for a fixed key-value assignment using a regular hexagon.}
\label{fig:fixed-polygon}
\end{figure}
\end{example}
This example shows that unbounded capacity can be achieved if associations can be embedded into key-value representations, whereupon choosing a set of highly symmetrical keys allows the Hebbian read to recover values exactly.

This motivates a natural requirement for associative memory: the chosen representations should support arbitrary assignments of values to keys, rather than being tailored to a particular assignment.

\subsection{Permutation-independent retrieval}\label{sec:perm-retrieval}
Let $a_i$ and $b_i$, $1\leq i\leq N$ be as in Section~\ref{sec:model}. Let $S_N$ be the permutation group on $N$ elements. Each permutation $\pi\in S_N$ then defines an association memory problem
\[
a_1\rightsquigarrow b_{\pi(1)},\qquad a_2\rightsquigarrow b_{\pi(2)},\qquad\ldots,\qquad a_N\rightsquigarrow b_{\pi(N)}.
\]
Let us fix key-value representations $k_i$ and $v_i$. Then each $\pi\in S_N$ defines a \emph{binding}
\[
B_\pi=\{(k_i,v_{\pi(i)}):1\le i\le N\},
\]
with corresponding write and read
\[
s_\pi=\operatorname{Write}(B_\pi),\qquad y_i^\pi=\operatorname{Read}(s_\pi,k_i).
\]
We will simply refer to $\pi$ as the binding when convenient. By \emph{permutation-independent retrieval}, we mean that retrieval succeeds for every binding $\pi$ and every query $k_i$. 

Let us spell this out in the Hebbian case. Here, the state corresponding to $\pi$ is
\[
s_\pi=W_\pi=\sum_{j=1}^N v_{\pi(j)}k_j^\top.
\]

Write $K\in\mathbb R^{N\times d_k}$ and $V\in\mathbb R^{N\times d_v}$ for the matrices whose $j$-th rows are $k_j^\top$ and $v_j^\top$. For convenience later, we introduce the key and value \emph{Gram matrices}
\[
G_K=KK^\top,\qquad G_V=VV^\top
\]
whose entries are $(G_K)_{ij}=\langle k_i,k_j\rangle$ and $(G_V)_{ab}=\langle v_a,v_b\rangle$. Then at the query $q=k_i$, the read is
\begin{equation}
y_i=W_\pi k_i=v_{\pi(i)}+\sum_{j\ne i}(G_K)_{ij}v_{\pi(j)}.
\label{eq:read}
\end{equation}
Then ideally, permutation-independent retrieval means that for every $i$ and every binding $\pi\in S_N$ we have
\[
W_\pi k_i=v_{\pi(i)}.
\]

However, exact retrieval is an unnecessarily restrictive criterion in practice. For example, we may wish to allow for some error $\varepsilon $ in the retrieved value, or require only that the correct value can be identified from a list of possibilities. The next section develops several distinct criteria for retrieval based on these possibilities.
\Needspace{7\baselineskip}
\subsection{What defines successful retrieval?}\label{sec:retrieval}
Let us fix a binding $\pi\in S_N$ and let $y_i=y_i^\pi=\operatorname{Read}(s_\pi,k_i)$. We give three distinct notions of successful retrieval as follows. The first formalises the notion of exact retrieval:

\begin{definition}[Exact reconstruction]\label{def:reconstruction}
We say that \emph{exact reconstruction} is achieved if $y_i=v_{\pi(i)}$ for every $i$.
\end{definition}

Next, we consider formulating a notion of approximate retrieval. We would like to require that $\|y_i-v_{\pi(i)}\|\le\varepsilon$ for every $i$. However, this alone permits arbitrarily many associations, even under the permutation-independent condition.

\begin{example}[Degenerate case]\label{ex:clustered-reconstruction}
The idea is to place all the values so close together that a read can be near its target without having to distinguish it from the other candidates. To see how this can happen, suppose first that every value equals the same unit vector $v_0$. The read at $k_i$ is then $W_\pi k_i=\bigl(\sum_j\langle k_i,k_j\rangle\bigr)v_0$. Thus, if $\sum_j\langle k_i,k_j\rangle=1$ for every $i$, every read returns $v_0$ irrespective of $\pi$. We choose keys with this property and distinct values close to $v_0$.

Concretely, fix $\varepsilon>0$ and any $N\ge3$, and choose $0<\eta<\min\{1,\varepsilon/(N+1)\}$. Set
\[
 k_j=\left(\frac1{\sqrt N},
 \sqrt{1-\frac1N}\cos\left(\frac{2\pi j}{N}\right),
 \sqrt{1-\frac1N}\sin\left(\frac{2\pi j}{N}\right)\right)^\top\in\mathbb R^3,
\]
\[
 v_j=\left(\cos\left(\frac{j\eta}{N}\right),
 \sin\left(\frac{j\eta}{N}\right)\right)^\top\in\mathbb R^2,
 \qquad j=1,\ldots,N.
\]
The keys are distinct unit vectors, as are the values. Writing $v_0=(1,0)^\top$, we have
\[
 \|v_j-v_0\|=2\sin\left(\frac{j\eta}{2N}\right)\le\frac{j\eta}{N}\le\eta.
\]
The polygon coordinates in the keys sum to zero, so
\[
 \sum_{j=1}^N k_j=(\sqrt N,0,0)^\top,
 \qquad
 \sum_{j=1}^N(G_K)_{ij}
 =\left\langle k_i,\sum_{j=1}^N k_j\right\rangle=1.
\]
For every query $i$ and binding $\pi$,  we have $W_\pi k_i-v_{\pi(i)}
 =\sum_j (G_K)_{ij}(v_{\pi(j)}-v_0)-(v_{\pi(i)}-v_0)$, hence
\begin{align*}
 \|W_\pi k_i-v_{\pi(i)}\|
 &\le\eta\left(1+\sum_j|(G_K)_{ij}|\right)
 \le\eta(N+1)<\varepsilon.
\end{align*}
Since $N$ was arbitrary, this gives unbounded capacity for $d_k=3$ and $d_v=2$. Adding zero coordinates preserves the construction, so the same holds for all $d_k\ge3$ and $d_v\ge2$.
\end{example}

To remedy this degeneracy, we require that the output be $\varepsilon$-close to its target value and to no other candidate value. This leads to:
\begin{definition}[$\varepsilon$-approximate reconstruction]\label{def:unambiguous}
For $\varepsilon\geq 0$, we say that \emph{$\varepsilon$-approximate reconstruction} is achieved if
\[
\|y_i-v_{\pi(i)}\|\le\varepsilon<\|y_i-v_b\|
\]
for every $i$ and every $b\ne\pi(i)$, with the same prescribed $\varepsilon$ for all reads.
\end{definition}
We call $\varepsilon$ the \emph{tolerance}. Geometrically, the ball of radius $\varepsilon$ about each read contains the target and no other candidate, and the same radius serves every read.

Finally, a third possible criterion for successful retrieval is to require that the output be closer to the target value than to any other candidate:

\begin{definition}[Identification]\label{def:identification}
We say that \emph{identification} is achieved if
\[
\|y_i-v_{\pi(i)}\|<\|y_i-v_b\|
\]
for every $i$ and every $b\ne\pi(i)$.
\end{definition}
%Since the values have unit norm, the squared distance to candidate $v_b$ is $\|y_i\|^2+1-2y_i^\top v_b$. The nearest neighbour is therefore the candidate with the highest inner product (or equivalently, the highest cosine similarity when $y_i\ne0$). 

Note that identification generally requires access to the full list of candidate values, not just the memory state itself. In a language model, for example, the candidates are the output embeddings of the vocabulary, which are stored in the weights rather than in the state.

For a finite set of distinct values, the above three criteria are related as follows:
\[
\text{exact reconstruction}\ \Longrightarrow
\text{approximate reconstruction at \emph{some} $\varepsilon$}\ \Longrightarrow
\text{identification}.
\]

Additionally, we say that \emph{permutation-independent} retrieval is achieved, under any of the above criteria, if the relevant condition holds for every binding $\pi\in S_N$. From here on, we will be primarily concerned with permutation-independent retrieval.

\Needspace{8\baselineskip}
\subsection{Permutation-independent capacity}\label{sec:capacities}
We can now formulate the notion of capacity under each of the above retrieval criteria, for a general memory mechanism.

%For a proposed number of associations, we ask whether there is a single choice of key and value vectors for which the criterion holds under every assignment. Capacity is the largest feasible number of associations, or $+\infty$ if there is no finite bound.
\begin{definition}[Permutation-independent capacity]\label{def:capacity}
Given a memory mechanism $(\operatorname{Write},\operatorname{Read})$ and a retrieval criterion, the corresponding \emph{capacity} is the supremum of integers $N$ for which there exist $N$ distinct unit keys $k_1,\ldots,k_N\in\mathbb R^{d_k}$ and $N$ distinct unit values $v_1,\ldots,v_N\in\mathbb R^{d_v}$ such that the criterion holds for every binding $\pi\in S_N$ and every query $k_i$.
\end{definition}
%For normalised Hebbian reads, we retain the zero-output convention of Section~\ref{sec:hebbian}. A zero output cannot reconstruct a unit target exactly; for $N\ge2$, it is equally distant from every candidate and hence satisfies neither identification nor approximate reconstruction. Thus the convention does not turn a vanishing denominator into successful retrieval under these criteria. For $N=1$, both normalisation denominators at the stored unit key are nonzero.
A single association is always retrieved exactly by the reads considered here (for instance $Wk_1=v_1$ for the Hebbian read), so every capacity is at least one. From now on we therefore assume $N\ge2$, so that every query has at least one incorrect candidate.

For a fixed memory mechanism and representation matrices $K,V$, put $y_i^\pi=\operatorname{Read}(\operatorname{Write}(B_\pi),k_i)$ and define
%Unless another protocol is explicitly specified, the capacities below refer to the unnormalised Hebbian read $y_i=W_\pi k_i$ in Eq.~\eqref{eq:read}. For a given pair of embeddings, three quantities express the requirement that every binding succeed. The largest target distance determines how large a radius must be to accept every target; the smallest incorrect distance determines how small it must be to reject every competitor. The minimum score advantage determines whether the target always wins. These quantities are
\[
E(K,V)=\max_{\substack{\pi\in S_N\\ 1\le i\le N}}\|y_i^\pi-v_{\pi(i)}\|,\qquad
D(K,V)=\min_{\substack{\pi\in S_N\\ 1\le i\le N\\ b\ne\pi(i)}}\|y_i^\pi-v_b\|,\qquad
\graw(K,V)=\min_{\substack{\pi\in S_N\\ 1\le i\le N\\ b\ne\pi(i)}}(y_i^\pi)^\top(v_{\pi(i)}-v_b).
\]
In other words, $E(K,V)$ is the largest distance from any read to its correct value, and $D(K,V)$ is the smallest distance from a read to an incorrect value, over all bindings and queries; $\graw$ is the smallest difference between the inner-product score of the correct value and that of an incorrect value, over all bindings and queries. 

Perhaps more intuitively, each binding has a ``score gap" given by the advantage of the correct value over its strongest competitor on the least favourable read. Then $\graw$ is this gap for the ``worst binding". Since the values have unit norm, $\graw>0$ precisely when every read identifies its target. For the Hebbian read, a positive score gap also tolerates small errors in the cue. Indeed, at the query $k_i+\delta$, each score difference changes by $\delta^\top W_\pi^\top(v_{\pi(i)}-v_b)$, which has absolute value at most $2\|W_\pi\|\,\|\delta\|$, where $\|W_\pi\|$ is the operator norm. Since $W_\pi$ is the product of $V^\top$, a permutation matrix and $K$, we have $\|W_\pi\|\le\|K\|\,\|V\|$ for every $\pi$. Thus every read, under every binding, still identifies its target whenever $\|\delta\|<\graw/(2\|K\|\,\|V\|)$.

We can then write the permutation-independent capacity for each of the three notions of retrieval in Section~\ref{sec:retrieval} as:
\begin{align*}
N_{\rm exact}(d_k,d_v)&=\sup\{N:\exists K,V,\ E(K,V)=0\},\\
N_{\rm approx}(d_k,d_v;\varepsilon)&=\sup\{N:\exists K,V,\ E(K,V)\le\varepsilon<D(K,V)\},\\
\Nmax(d_k,d_v)&=\sup\{N:\exists K,V,\ \graw(K,V)>0\}.
\end{align*}

The dependence on the memory mechanism is suppressed in this notation. Unless stated otherwise, the capacities in the remainder of the paper refer to the unnormalised Hebbian read $y_i^\pi=W_\pi k_i$.

Clearly we have $N_{\rm exact}(d_k,d_v)=N_{\rm approx}(d_k,d_v;0)$. In the case that $d_k=d_v=d$, we abbreviate the above notation to $N_{\rm exact}(d)$, $N_{\rm approx}(d;\varepsilon)$, and $N_{\rm ident}(d)$, and do the same for any other capacity variants introduced later.

\begin{remark}[Unit norms]\label{rem:unit-norms}
Throughout, we have assumed that keys and values have unit length. Relaxing this would not change our asymptotic bounds: the lower bounds remain valid, since unit vectors are still allowed, and the upper bound $N\le\max\{83,3d_kd_v\}$ of Theorem~\ref{thm:count} still holds. It would, however, change two of our exact statements: the exact reconstruction capacity would rise from $d_k$ to $d_k+1$, and for every $\varepsilon>0$, $N_{\rm approx}(d_k,d_v;\varepsilon)$ would no longer depend on $\varepsilon$, becoming a capacity with a freely chosen radius as in Remark~\ref{rem:existential-radius}, but over configurations of arbitrary norms. We justify these statements in Remark~\ref{rem:unit-norms-why}, once the capacities have been computed.
\end{remark}

%A positive margin is required for each configuration, but need not be bounded away from zero as dimension grows. A prescribed \emph{margin floor} $\gamma_0>0$ gives the separate quantity $\Nmax(\dk,\dv;\gamma_0)$ obtained by requiring $\graw\ge\gamma_0$. Appendix~\ref{thy:T9} discusses this distinction.

\section{General conditions for capacity}\label{sec:criteria}\label{sec:uniform-interference}
In this section, we derive algebraic conditions for successful retrieval by a Hebbian read, together with a universal upper bound on (permutation-independent) identification capacity that applies to any linear read. The conditions are designed to be easy to check for a given configuration of keys and values. In Part~\ref{part:bounds} we construct geometric configurations that satisfy them, to obtain capacity bounds.

Throughout this section we consider $N\ge2$ distinct unit keys $k_1,\dots,k_N\in\mathbb R^{d_k}$ and distinct unit values $v_1,\dots,v_N\in\mathbb R^{d_v}$, with Gram matrices $G_K$ and $G_V$ (Section~\ref{sec:perm-retrieval}). For $\pi\in S_N$, the read at the query $k_i$ is $y_i=W_\pi k_i$, given by Eq.~\eqref{eq:read}. We call $v_{\pi(i)}$ its target and any $v_b$ with $b\ne\pi(i)$ a competitor. We also use the quantities $E(K,V)$, $D(K,V)$ and $\graw(K,V)$ from Section~\ref{sec:capacities}.

The conditions are stated in terms of the following geometric parameters:
\[
 \rho=\max_{i\ne j}(G_K)_{ij},\qquad
 L=\max_i\sum_{j\ne i}|(G_K)_{ij}|,\qquad
 \mathcal E_i=\sum_{j\ne i}(G_K)_{ij}^2,\qquad
 \mu=\max_{a\ne b}|(G_V)_{ab}|.
\]
In words:
\begin{itemize}
	\item $\rho$, the \emph{key overlap}, is the largest inner product between distinct keys;
	\item $L$, the \emph{absolute row sum}, bounds the total absolute weight of the incorrect values in any read;
	\item $\mathcal E_i$, the \emph{row energy}, measures interference at query $i$ (for orthonormal values, it is exactly the squared reconstruction error); and
	\item $\mu$, the \emph{value coherence}, is the largest absolute inner product between distinct values.
\end{itemize}

%Together, these quantities allow us to obtain retrieval guarantees from properties of the two fixed sets, without examining every assignment separately.

The following table summarises the results we prove in this section.
\par\noindent\begin{minipage}{\linewidth}
\captionsetup{hypcap=false}
\captionof{table}{Conditions for retrieval, with unit $k_i,v_i$. Each sufficient condition guarantees retrieval for every binding and every exact query.}\label{tab:criteria}
\small
\setlength{\tabcolsep}{4pt}
\renewcommand{\arraystretch}{1.2}
\begin{tabular}{@{}>{\raggedright\arraybackslash}p{.17\linewidth}>{\raggedright\arraybackslash}p{.30\linewidth}>{\raggedright\arraybackslash}p{.255\linewidth}>{\raggedright\arraybackslash}p{.15\linewidth}>{\raggedright\arraybackslash}p{.06\linewidth}@{}}
\toprule
Retrieval criterion & Condition & Type & Follows from & Used in\\
\midrule
Exact reconstruction & $G_K=I_N$ & Necessary and sufficient & Lemma~\ref{lem:coefficient-rigidity}, \S\ref{sec:exact-rigidity} & \S\ref{sec:content}\\
\addlinespace[6pt]
Approximate reconstruction & $\sum_ik_i=0$;\ $\sum_c(G_V)_{bc}$ constant;\ $\mathcal E_i=\mathcal E$;\ $(1-\rho)(1-\mu)>\mu(L^2-\mathcal E+4L)$ & Sufficient in dimensions $d_k+1$, $d_v+1$, for $\varepsilon^2\le \mathcal E/4-1$ & Proposition~\ref{prop:lifted-approx}, \S\ref{sec:uniform-gap} & \S\ref{sec:explicit-reconstruction}\\
\addlinespace[6pt]
Identification & $(1-\rho)(1-\mu)>2\mu L$ & Sufficient & Lemma~\ref{lem:suff}, \S\ref{sec:suff-ident} & \S\ref{sec:upper}\\
\midrule
All & $N\le\max\{83,3d_kd_v\}$ & Upper bound & Theorem~\ref{thm:count}, \S\ref{sec:universal-linear-bound} & \S\ref{sec:discussion}\\
\bottomrule
\end{tabular}
\end{minipage}

Not every bound we prove relies on these criteria: the simplex and cross-polytope constructions in Sections~\ref{sec:simplex-read} and~\ref{sec:ident} are verified by direct calculation, and the probabilistic construction in Appendix~\ref{app:randomunamb} uses a concentration argument.

%The uniform-gap condition guarantees a common radius, but not a prescribed one; Section~\ref{sec:explicit-reconstruction} uses the spherical-cap lift to place the gap around the requested radius.

\subsection{A necessary and sufficient condition for exact reconstruction}\label{sec:exact-rigidity}
We begin by establishing a rigidity result that implies the result in the first row of Table \ref{tab:criteria}.
% what conditions exact reconstruction imposes on the attention weight matrix. If every assignment is reconstructed exactly, then exchanging two values must preserve the required outputs. This forces a simple form for the coefficient matrix.
\begin{lemma}[Coefficient rigidity]\label{lem:coefficient-rigidity}
Let $v_1,\ldots,v_N$ be distinct vectors and $C$ an $N\times N$ matrix. Then
\[
 \sum_j C_{ij}v_{\pi(j)}=v_{\pi(i)}
 \quad\text{for every }i\text{ and every }\pi\in S_N
\]
if and only if either:
\begin{itemize}
	\item $C=I$; or
	\item $\sum_bv_b=0$ and $C=I+t\mathbf1^\top$ for some $t\in\mathbb R^N$,
\end{itemize}
where $\mathbf1$ is the all-ones vector. In particular, $\operatorname{rank}C\ge N-1$, and $C=I$ whenever $C$ has unit diagonal.
\end{lemma}
\begin{proof}
Let $A=C-I$. Since $\sum_\ell I_{i\ell}v_{\pi(\ell)}=v_{\pi(i)}$, the condition in the lemma is equivalent to
\begin{equation}
 \sum_\ell A_{i\ell}v_{\pi(\ell)}=0\quad\text{for every }i\text{ and every }\pi\in S_N.
 \label{eq:rigidity-reduced}
\end{equation}
Suppose that this holds and that $C\ne I$. We show that the second alternative holds, i.e. that $\sum_b v_b=0$ and that every row of $A$ is constant. Consider the $i$th row of $A$. We claim that $A_{ij}=A_{ik}$ for any $j\ne k$. To see this, take any $\pi\in S_N$, and let $\pi'$ be the permutation that agrees with $\pi$ except that $\pi'(j)=\pi(k)$ and $\pi'(k)=\pi(j)$. Applying Eq.~\eqref{eq:rigidity-reduced} to $\pi$ and $\pi'$, then subtracting, gives
\[
 (A_{ij}-A_{ik})\big(v_{\pi(j)}-v_{\pi(k)}\big)=0 .
\]
Since the values are distinct, it follows $A_{ij}=A_{ik}$. Hence each row of $A$ is constant, that is, $A=t\mathbf1^\top$ for some $t\in\mathbb R^N$. Since by assumption $C\neq I$, we have $t\ne0$. Taking any $i$ with $t_i\ne0$, Eq.~\eqref{eq:rigidity-reduced} reads $t_i\sum_bv_b=0$, hence $\sum_bv_b=0$.

Next we prove the converse. Clearly, $C=I$ satisfies the condition. If instead $\sum_bv_b=0$ and $C=I+t\mathbf1^\top$, then for every $i$ and $\pi$, we have
\begin{align*}
 \sum_\ell C_{i\ell}v_{\pi(\ell)}&=v_{\pi(i)}+t_i\sum_\ell v_{\pi(\ell)}=v_{\pi(i)}+t_i\sum_bv_b=v_{\pi(i)}.
\end{align*}
Finally, in either case $C$ differs from $I$ by a matrix of rank at most one, so $\operatorname{rank}C\ge N-1$; and $C_{ii}=1+t_i$, so a unit diagonal forces $t=0$, that is, $C=I$.
\end{proof}

\subsection{A sufficient condition for identification}\label{sec:suff-ident}
Next, we establish the condition in the third row of Table \ref{tab:criteria}. Recalling the discussion in Section~\ref{sec:capacities}, successful identification under every binding means that $\graw(K,V)$, the score gap of the worst binding, is positive. The worst binding can be evaluated exactly by sorting (Appendix~\ref{thy:T1}), but it is often more convenient to have a sufficient condition expressed in terms of a few geometric parameters. The following is such a condition, expressed using the key overlap $\rho$, value coherence $\mu$, and absolute row sum $L$ defined above.
\begin{lemma}[Uniform identification criterion]
\label{lem:suff}
For every binding $\pi$, query $i$ and competitor $b\ne\pi(i)$,
\begin{equation}
\langle y_i,v_{\pi(i)}-v_b\rangle\ge(1-\rho)(1-\mu)-2\mu L .
\label{eq:suffid-bound}
\end{equation}
In particular, if
\begin{equation}
(1-\rho)(1-\mu)>2\mu L,
\label{eq:suffid}
\end{equation}
then $\graw\ge(1-\rho)(1-\mu)-2\mu L>0$ and permutation-independent identification succeeds.
\end{lemma}
\begin{proof}
Fix any binding $\pi$, query $i$, target $a=\pi(i)$, and competitor $b=\pi(j)$, $j\ne i$. By Eq.~\eqref{eq:read}, the score difference is
\[
 y_i^\top(v_a-v_b)=\sum_{\ell=1}^N(G_K)_{i\ell}\big((G_V)_{\pi(\ell),a}-(G_V)_{\pi(\ell),b}\big).
\]
The terms $\ell=i$ and $\ell=j$ sum to $(1-(G_K)_{ij})(1-(G_V)_{ab})\ge(1-\rho)(1-\mu)$. For each remaining $\ell\ne i,j$, the index $x=\pi(\ell)$ differs from $a$ and $b$. By definition of $\mu$, we have $|(G_V)_{xa}|\le\mu$ and $|(G_V)_{xb}|\le\mu$, so by the triangle inequality $|(G_V)_{xa}-(G_V)_{xb}|\le2\mu$. Hence the $\ell$-th term of the sum, $(G_K)_{i\ell}\big((G_V)_{xa}-(G_V)_{xb}\big)$, is at least $-2\mu|(G_K)_{i\ell}|$. Summing over $\ell$ gives $y_i^\top(v_a-v_b)\ge(1-\rho)(1-\mu)-2\mu L$, uniformly over all bindings, queries and competitors.
\end{proof}

%We use this criterion for the identification constructions in Section~\ref{sec:upper}. For fixed key separation the test permits more total key overlap as the coherence decreases. Conversely, small coherence alone does little if a competing key is nearly indistinguishable from the query. The left-hand side measures the advantage that must remain after both effects have been accounted for. Summing absolute values sacrifices cancellations in the read, so a configuration that fails this test can still have $\graw>0$.

\subsection{A sufficient condition for approximate reconstruction}\label{sec:uniform-gap}
Next, we strengthen the identification criterion of the previous section to obtain conditions for approximate reconstruction. Identification compares the target with one competitor on a single read. A common radius must also control the size of the reconstruction error, which varies across reads. The following estimates control both.

\begin{lemma}[Error estimates]\label{lem:gap}
For every binding $\pi$ and query $i$, with target $a=\pi(i)$ and error $e=y_i-v_a$,
\[
\big|\,\|e\|^2-\mathcal E_i\,\big|\le\mu(L^2-\mathcal E_i)
\qquad\text{and}\qquad
|\langle v_a,e\rangle|\le\mu L .
\]
It follows that if $\mathcal E_i$ equals a constant $\mathcal E$ for every $i$, and $\varepsilon>0$ satisfies
\begin{equation}
\mathcal E+\mu(L^2-\mathcal E)\;\le\;\varepsilon^2\;<\;\mathcal E-\mu(L^2-\mathcal E)+2(1-\rho)(1-\mu)-4\mu L ,
\label{eq:window}
\end{equation}
then $E(K,V)\le\varepsilon<D(K,V)$, so $\varepsilon$-approximate reconstruction holds.
\end{lemma}
\begin{proof}
By Eq.~\eqref{eq:read}, $e=\sum_{j\ne i}(G_K)_{ij}v_{\pi(j)}$, so
\[
\|e\|^2=\mathcal E_i+\sum_{\substack{j\ne k\\ j,k\ne i}}(G_K)_{ij}(G_K)_{ik}\langle v_{\pi(j)},v_{\pi(k)}\rangle .
\]
The cross terms have absolute value at most $\mu\sum_{j\ne k}|(G_K)_{ij}||(G_K)_{ik}|=\mu\big((\sum_{j\ne i}|(G_K)_{ij}|)^2-\mathcal E_i\big)\le\mu(L^2-\mathcal E_i)$, which gives the first estimate. For the second estimate, every value appearing in $e$ is distinct from $v_a$, so $|\langle v_a,e\rangle|\le\mu\sum_{j\ne i}|(G_K)_{ij}|\le\mu L$.

For the last claim, the first estimate bounds every correct squared distance by $\mathcal E+\mu(L^2-\mathcal E)$. For a competitor $b\ne a$, since the values have unit norm,
\[
\|y_i-v_b\|^2=\|y_i-v_a\|^2+2\langle y_i,v_a-v_b\rangle\ge \mathcal E-\mu(L^2-\mathcal E)+2(1-\rho)(1-\mu)-4\mu L
\]
by the first estimate and Eq.~\eqref{eq:suffid-bound}. These bounds do not depend on $\pi$ or $i$, so taking the maximum over correct distances and the minimum over incorrect ones, Eq.~\eqref{eq:window} gives $E(K,V)^2\le\varepsilon^2<D(K,V)^2$.
\end{proof}

The interval in Eq.~\eqref{eq:window} is non-empty exactly when $(1-\rho)(1-\mu)>\mu(L^2-\mathcal E+2L)$. It is centred near $\varepsilon^2=\mathcal E$, however, and for $N>d_k$ unit keys the row energy cannot be small, since $\max_i\mathcal E_i\ge(N-d_k)/d_k$ by the frame potential bound (Lemma~\ref{lem:L1}). Thus Eq.~\eqref{eq:window} alone cannot give approximate reconstruction at a small prescribed tolerance for superlinearly many associations, which we are interested in establishing later. To remedy this requires a ``lifting'' of the keys and values to one higher dimension, which allows all distances to be rescaled by a common factor. Geometrically, the lift places all the values on a common latitude of the unit sphere in $\mathbb R^{d_v+1}$, and every read lies at the same height as the values. Hence every distance from a read to a value is proportional to the radius of this latitude, which can then be chosen to meet a prescribed tolerance (see Figure~\ref{fig:cap-lift}).

To do this, put $g=1-\frac1N$. For $0<\tau\le1$, define ``lifted'' keys and values by
\[
\tilde k_i=\big(N^{-1/2},\,\sqrt g\,k_i\big)\in\mathbb R^{d_k+1},\qquad
\tilde v_b=\big(\sqrt{1-\tau^2},\,\tau v_b\big)\in\mathbb R^{d_v+1}.
\]
These are again unit vectors, the $\tilde v_b$ lie on the latitude of radius $\tau$, and they are distinct since $\tau>0$.

\begin{lemma}[Lifting keys and values]\label{lem:cap-lift}
Let the lifted keys and values be as above, suppose that $\sum_ik_i=0$, and write $\bar v=\frac1N\sum_bv_b$. Then for every binding $\pi$, query $i$ and candidate $b$, the read $\tilde y_i$ of the lifted configuration at $\tilde k_i$ satisfies
\begin{equation}
\|\tilde y_i-\tilde v_b\|^2=\tau^2\,\|\bar v+g\,y_i-v_b\|^2 .
\label{eq:capdistance}
\end{equation}
If moreover $G_V$ has constant row sums, $\sum_c(G_V)_{bc}=R$ for every $b$, then $\|\bar v+g\,y_i-v_b\|^2=\|g\,y_i-v_b\|^2-\frac RN$.

Consequently, if some $T>0$ satisfies $\|\bar v+g\,y_i-v_{\pi(i)}\|^2\le T<\|\bar v+g\,y_i-v_b\|^2$ for all bindings, queries and $b\ne\pi(i)$, then for every $0<\varepsilon\le\sqrt T$ the choice $\tau=\varepsilon/\sqrt T$ gives $E(\tilde K,\tilde V)\le\varepsilon<D(\tilde K,\tilde V)$, so that the lifted configuration achieves $\varepsilon$-approximate reconstruction.
\end{lemma}
\begin{proof}
The lifted Gram entries are $\frac1N+g(G_K)_{ij}$. Since $\sum_jk_j=0$, every row of $G_K$ sums to zero, so every row of the lifted Gram matrix sums to one. Hence the first coordinate of $\tilde y_i=\sum_j\big(\frac1N+g(G_K)_{ij}\big)\tilde v_{\pi(j)}$ equals $\sqrt{1-\tau^2}$, the common first coordinate of every value, and its remaining coordinates are $\tau(\bar v+g\,y_i)$. This gives Eq.~\eqref{eq:capdistance}. If the row sums of $G_V$ equal $R$, then $\langle\bar v,v_b\rangle=\frac RN=\|\bar v\|^2$ for every $b$, and $\langle\bar v,y_i\rangle=\sum_j(G_K)_{ij}\frac RN=0$, so
\[
\|\bar v+g\,y_i-v_b\|^2
=\|g\,y_i-v_b\|^2+2\langle\bar v,g\,y_i-v_b\rangle+\|\bar v\|^2
=\|g\,y_i-v_b\|^2-\frac RN .
\]
Finally, Eq.~\eqref{eq:capdistance} maps every correct squared distance to at most $\tau^2T=\varepsilon^2$ and every incorrect one to more than $\varepsilon^2$.
\end{proof}

Combining the lifting procedure with the error estimates above gives the criterion in the second row of Table~\ref{tab:criteria}.
\begin{proposition}[Approximate reconstruction after a lift]\label{prop:lifted-approx}
Suppose that
\begin{enumerate}
\item[(i)] $\sum_ik_i=0$;
\item[(ii)] $\sum_c(G_V)_{bc}$ is the same for every $b$;
\item[(iii)] $\mathcal E_i=\mathcal E$ for every $i$; and
\item[(iv)] $(1-\rho)(1-\mu)>\mu(L^2-\mathcal E+4L)$.
\end{enumerate}
Then for every $\varepsilon$ with $0<\varepsilon^2\le\frac{\mathcal E}4-1$, the lifted configuration of Lemma~\ref{lem:cap-lift}, for a suitable $\tau$, satisfies $E(\tilde K,\tilde V)\le\varepsilon<D(\tilde K,\tilde V)$. In particular, $N_{\rm approx}(d_k+1,d_v+1;\varepsilon)\ge N$ for all such $\varepsilon$.
\end{proposition}
\begin{proof}
Let $g=1-\frac1N$, and fix a binding $\pi$ and a query $k_i$ with target $a=\pi(i)$ and error $e=y_i-v_a$. We first estimate $\|g\,y_i-v_a\|^2$. Since $g\,y_i-v_a=(g-1)v_a+g\,e$,
\[
\|g\,y_i-v_a\|^2=(1-g)^2+g^2\|e\|^2-2g(1-g)\langle v_a,e\rangle .
\]
By Lemma~\ref{lem:gap} and (iii), this lies within $h=g^2\mu(L^2-\mathcal E)+2g(1-g)\mu L$ of $H=(1-g)^2+g^2\mathcal E$. Put $T=H+h$. For a competitor $b\ne a$, since the values have unit norm,
\[
\|g\,y_i-v_b\|^2=\|g\,y_i-v_a\|^2+2g\langle y_i,v_a-v_b\rangle\ge H-h+2g\big((1-\rho)(1-\mu)-2\mu L\big)
\]
by Eq.~\eqref{eq:suffid-bound}. This exceeds $T$ by at least
\[
2g\big[(1-\rho)(1-\mu)-2\mu L-g\mu(L^2-\mathcal E)-2(1-g)\mu L\big]\ \ge\ 2g\big[(1-\rho)(1-\mu)-\mu(L^2-\mathcal E+4L)\big]\ >\ 0,
\]
using $0<g\le1$ and (iv). By (ii) and the second part of Lemma~\ref{lem:cap-lift}, $\|\bar v+g\,y_i-v_b\|^2=\|g\,y_i-v_b\|^2-\frac RN$, so $T-\frac RN$ separates correct from incorrect values of this quantity. Finally, $T\ge g^2\mathcal E\ge\frac{\mathcal E}4$ since $N\ge2$, and $R=\sum_c(G_V)_{bc}\le N$, so $T-\frac RN\ge\frac{\mathcal E}4-1\ge\varepsilon^2$, and Lemma~\ref{lem:cap-lift} applies with threshold $T-\frac RN$.
\end{proof}

\subsection{A universal upper bound for capacity of linear memories}\label{sec:universal-linear-bound}
Finally, we prove the upper bound in the last row of Table~\ref{tab:criteria}. This bound applies to a more general class of reads, where for each binding $\pi$ we are allowed to pick a suitable matrix $W_\pi\in\mathbb R^{d_v\times d_k}$. This includes the Hebbian read as a special case.

Note that any bound on identification capacity also applies to approximate reconstruction, since by the discussion in Section~\ref{sec:framework},
\[
 N_{\rm approx}(d_k,d_v;\varepsilon)\le N_{\rm ident}(d_k,d_v).
\]

\begin{theorem}[Counting identification patterns]\label{thm:count}
For exact nonzero queries $k_i$ and distinct unit values, any memory whose read at $k_i$ is $W_\pi k_i$, with a matrix $W_\pi\in\mathbb R^{d_v\times d_k}$ for each binding, that identifies every binding satisfies $N\le\max\{83,3d_kd_v\}$.
\end{theorem}
\begin{proof}
Throughout, we regard a matrix $W\in\mathbb R^{d_v\times d_k}$ as a point of $\mathbb R^h$, where $h=d_kd_v$.

Suppose that $N$ associations can be identified under every binding. That is, there are distinct nonzero keys $k_1,\dots,k_N$ and distinct unit values $v_1,\dots,v_N$ such that for every $\pi\in S_N$, there exists a matrix $W_\pi$ such that $v_{\pi(i)}$ is the closest value to $W_\pi k_i$ for every $i$. We first show that there is an injective map from $S_N$ into a certain collection of open regions of $\R^h$, then count these regions to derive a bound on $N$.

\emph{Comparisons as hyperplanes.}
To define the regions in question, let $W\in\mathbb R^h$ be arbitrary. Since the values have unit norm, $\|Wk_i-v_a\|^2=\|Wk_i\|^2+1-2\langle Wk_i,v_a\rangle$. Thus $v_a$ is closer to $Wk_i$ than $v_b$ if and only if $\langle Wk_i,v_a\rangle>\langle Wk_i,v_b\rangle$, and the two are tied exactly when
\[
 \langle Wk_i,v_a-v_b\rangle=0,
\]
i.e. when $W$ is orthogonal to $(v_a-v_b)k_i^\top$, viewing both as vectors in $\R^h$. This is a single homogeneous linear equation in the entries of $W$. Since $(v_a-v_b)k_i^\top\neq 0$, the set of $W$ satisfying this equation forms a hyperplane in $\mathbb R^h$. As $k_i$ ranges over all $N$ keys and $v_a,v_b$ range over all distinct pairs of values, we see that comparisons of this type induce at most
\[
 M=N\binom N2=\frac{N^2(N-1)}2
\]
hyperplanes. Denote by $H_{iab}$ the hyperplane $\{W:\langle Wk_i,v_a-v_b\rangle=0\}$. We shall call each connected component of the complement $\mathbb R^h\setminus\bigcup H_{iab}$ a \emph{region}.

\emph{Different bindings are identified by different regions.}
 We now construct an injection $\Phi$ from $S_N$ into the set of regions.

Let $\pi\in S_N$. By assumption there is a matrix $W_\pi$ that identifies $\pi$, that is, $\langle W_\pi k_i,v_{\pi(i)}-v_b\rangle>0$ for every $1\le i\le N$ and $b\ne\pi(i)$. If $W_\pi$ lies in a region, let $\Phi(\pi)$ be that region. Otherwise $W_\pi$ lies on some $H_{iab}$, which can occur when two incorrect values tie. In this case, note that there are only finitely many strict inequalities of the same form as the previous one, and these define an open set $U_\pi\subseteq\mathbb R^h$ consisting of all matrices that identify $\pi$. A finite union of hyperplanes has empty interior, so $U_\pi$ contains a matrix $W'_\pi$ lying on none of the $H_{iab}$. Thus in this case we define $\Phi(\pi)$ to be the region containing $W'_\pi$. In either case $\Phi(\pi)$ is a region containing a matrix that identifies $\pi$.

To see that $\Phi$ is injective, note that each function $W\mapsto\langle Wk_i,v_a-v_b\rangle$ is continuous and does not vanish on a region, so by connectedness it has constant sign there. In other words, for any fixed query $k_i$, every $W$ within a given region ranks the values in the same way according to their distance to $Wk_i$. In particular, the value closest to $Wk_i$ is the same for all $W$ in the region. Now suppose $\Phi(\pi)=\Phi(\sigma)$. This region contains a matrix identifying $\pi$ and a matrix identifying $\sigma$, so for every $i$ the common closest value to the read at $k_i$ is both $v_{\pi(i)}$ and $v_{\sigma(i)}$. Since the values are distinct, $\pi(i)=\sigma(i)$ for all $i$, and so $\pi=\sigma$. 

\emph{Counting the regions.}
It follows that
\[
 |S_N|=N!\le\text{number of regions}.
\]

By a classical result, the number $R(M,h)$ of regions formed by an arrangement of at most $M$ hyperplanes\footnote{We say ``at most'' because the hyperplanes $H_{iab}$ need not be distinct: for instance, if $k_j=-k_i$ then $(v_a-v_b)k_j^\top=-(v_a-v_b)k_i^\top$, so $H_{jab}=H_{iab}$.} in $\mathbb R^h$ is bounded above by $\sum_{j=0}^h\binom Mj$, where $\binom Mj=0$ for $j>M$. Thus
%\emph{Comparing with the number of bindings.}
%The number of bindings grows factorially with $N$, whereas, for fixed $h$, the region bound grows at most on the order of $M^h=O_h(N^{3h})$, where the implied constant may depend on $h$. Comparing this rough growth with the factorial scale $(N/e)^N$ suggests that $N$ cannot be much larger than $h=d_kd_v$. The following estimates make this intuition precise while retaining the dependence on $h$.
\[
 N!\le R(M,h)\le\sum_{j=0}^h\binom Mj.
\]
Substituting $M=\frac{N^2(N-1)}{2}$, this reads
\begin{equation}
 N!\le\sum_{j=0}^{h}\binom{N^2(N-1)/2}{j} .
 \label{eq:count-ineq}
\end{equation}
We claim this forces $N\le\max\{83,3h\}$. Indeed, suppose to the contrary that $N>3h$ and $N>83$. We have the elementary estimates
\[
 \left(\frac Ne\right)^N\leq N!,
 \qquad
 \sum_{j=0}^h\binom nj\le\left(\frac{en}{h}\right)^h
 \quad\text{for integers }1\le h\le n .
\]
Applying the second with $n=\frac{N^2(N-1)}{2}\le\frac{N^3}{2}$, which is at least $h$, bounds the right-hand side of Eq.~\eqref{eq:count-ineq} by $\big(\frac{eN^3}{2h}\big)^h$. Since $t\mapsto\big(\frac{eN^3}{2t}\big)^t$ is increasing for $0<t\le\frac{N^3}{2}$ and $h<\frac N3$, we may replace $h$ by $\frac N3$, to obtain
\[
 \left(\frac Ne\right)^N\leq N!\le\left(\frac{eN^3}{2h}\right)^h
 \le\left(\frac{3e}{2}N^2\right)^{N/3}.
\]
Raising both sides to the power $\frac3N$ gives
\[
 \frac{N^3}{e^3}\le\frac{3e}{2}N^2,
\]
that is, $N\le\frac{3e^4}{2}<83$. This contradicts $N>83$. It follows that $N\le\max\{83,3d_kd_v\}$.
\end{proof}

\Needspace{12\baselineskip}
\part{Capacity Bounds and Constructions}\label{part:bounds}
Part~\ref{part:framework} provided criteria for successful retrieval. We now turn to geometric constructions satisfying these criteria and compute the resulting Hebbian capacity bounds. We begin by collecting the geometric ingredients needed for our superlinear results (Section~\ref{sec:geometry}), and then treat exact reconstruction, identification and approximate reconstruction in turn (Sections~\ref{sec:content}--\ref{sec:approx}).
%Exact reconstruction requires the interference to vanish, which limits its capacity to $d_k$ (Section~\ref{sec:content}). Identification tolerates interference, and root blocks with mutually unbiased value bases (Section~\ref{sec:geometry}) give superlinear identification capacity (Section~\ref{sec:upper}). Approximate reconstruction is more demanding, since a single tolerance must serve every query and binding. The same geometry, with tighter control of the interference and a lift, still gives superlinear capacity, and random sign values improve the exponent (Section~\ref{sec:approx}).

\section{Geometric constructions for superlinear capacity}\label{sec:geometry}
%The sufficient conditions of Section~\ref{sec:criteria} for identification (Lemma~\ref{lem:suff}) and for approximate reconstruction (Proposition~\ref{prop:lifted-approx}) are stated in terms of a few geometric parameters of the keys and values (see Table~\ref{tab:criteria}). 
Recall the sufficient conditions for identification and approximate reconstruction from Lemma~\ref{lem:suff} and Proposition~\ref{prop:lifted-approx}. With notation as there, the explicit superlinear bounds we prove use two main geometric constructions:
\begin{itemize}
	\item keys arranged in \emph{root blocks} (Section~\ref{sec:root-blocks}), which sum to zero, have largest overlap $\rho=\frac12$ and equal row energies $\mathcal E_i$; and
	\item values arranged in \emph{mutually unbiased bases} (Section~\ref{sec:mub}), which have small coherence $\mu$ and constant Gram row sums.
\end{itemize}
The probabilistic bound for approximate reconstruction also uses random sign vectors (Section~\ref{sec:sign-vectors}). Table~\ref{tab:geometry-roadmap} summarises the constructions behind our principal bounds. Each of the configurations below may be placed into either $\mathcal K$ or $\mathcal V$ via a linear isometry. We write $e_i$ for a coordinate unit vector.

\par\medskip\noindent\begin{minipage}{\linewidth}
\captionsetup{hypcap=false}
\captionof{table}{Ingredients of the principal lower bounds in balanced dimensions $d_k=d_v=d$.}\label{tab:geometry-roadmap}
\small
\setlength{\tabcolsep}{4pt}
\renewcommand{\arraystretch}{1.15}
\begin{tabular}{@{}>{\raggedright\arraybackslash}p{.24\linewidth}>{\raggedright\arraybackslash}p{.17\linewidth}>{\raggedright\arraybackslash}p{.24\linewidth}>{\raggedright\arraybackslash}p{.19\linewidth}>{\raggedright\arraybackslash}p{.08\linewidth}@{}}
\toprule
Retrieval criterion & Keys & Values & Bound & Proved in\\
\midrule
Exact reconstruction & Orthogonal & Arbitrary distinct unit values & $N_{\rm exact}=d$ & \S\ref{sec:orthogonal-read}\\[3pt]
Identification & Root blocks & Mutually unbiased bases & $\Omega(d^{3/2})$ & \S\ref{sec:root-identification}\\[3pt]
Approximate reconstruction & Root blocks, lifted & Mutually unbiased bases, lifted & $\Omega(d^{5/4})$ & \S\ref{sec:explicit-reconstruction}\\[3pt]
Approximate reconstruction & Root blocks, lifted & Random sign vectors, lifted & $\Omega\bigl(d^{4/3}/(\log d)^{1/3}\bigr)$ & \S\ref{sec:random-reconstruction}\\
\bottomrule
\end{tabular}
\par\smallskip\footnotesize
The exact count is sharp (Theorem~\ref{thm:content}). Both approximate-reconstruction bounds hold for every prescribed tolerance $\varepsilon>0$; the lift of Lemma~\ref{lem:cap-lift} adds one dimension to the keys and to the values.
\end{minipage}
\par\medskip
A number of simpler configurations, such as orthogonal, simplex and cross-polytope keys, are introduced where they are used.

\subsection{Root blocks}\label{sec:root-blocks}
%Differences of coordinate vectors give a family of keys whose inner products can be counted directly.
A root block is the vertex set of a highly symmetric polytope, formed by the normalised differences of coordinate vectors. Every vertex sees the same pattern of inner products with the others, and the largest of these stays at $\frac12$ however many vertices there are.
\begin{definition}[Unit root block]\label{def:root-block}
For $r\ge2$, let $e_1,\ldots,e_r$ be the standard basis vectors of $\mathbb R^r$. Set
\[
 R_r=\left\{\frac{e_a-e_b}{\sqrt2}:1\le a\ne b\le r\right\}\subseteq\mathbb R^r,
 \qquad p_{ab}=\frac{e_a-e_b}{\sqrt2},
\]
and define the \emph{zero-sum hyperplane}
\[
 H_r=\left\{x=(x_1,\ldots,x_r)\in\mathbb R^r:\sum_{i=1}^r x_i=0\right\}.
\]
We call $R_r$ a \emph{unit root block of type $A_{r-1}$}, as well as any isometric copy in the key or value space. (Its elements are the roots of the root system $A_{r-1}$, normalised to unit length; we use only the elementary identities of Lemma~\ref{lem:root-identities}.) Since each difference has coordinate sum zero, $R_r\subseteq H_r$.
\end{definition}
\begin{lemma}[Root-block identities]\label{lem:root-identities}
For $r\ge2$, the set $R_r$ has $r(r-1)$ distinct unit vectors, spans $H_r$, and has zero sum. Its intrinsic dimension is $r-1$. For each $p_{ab}\in R_r$, the other roots $p_{cd}\in R_r\setminus\{p_{ab}\}$ have the following inner products with $p_{ab}$:
\[
 \begin{array}{c|rrrr}
 \langle p_{ab},p_{cd}\rangle&-1&\tfrac{1}{2}&-\tfrac{1}{2}&0\\ \hline
 \text{number}&1&2(r-2)&2(r-2)&(r-2)(r-3).
 \end{array}
\]
Thus each row of the Gram matrix of $R_r$ has absolute off-diagonal sum $2r-3$ and sum of squared off-diagonal entries $r-1$, and all inner products between distinct roots are at most $\frac{1}{2}$.
\end{lemma}
\begin{proof}
The positive and negative coordinates of a root determine its ordered pair of indices, giving $r(r-1)$ distinct roots. Each has unit norm, and pairing $p_{ab}$ with $p_{ba}=-p_{ab}$ proves zero sum. The $r-1$ roots $p_{ar}$, $a<r$, are linearly independent and span $H_r$: for $x\in H_r$, write $x=\sum_{a<r}x_a(e_a-e_r)$. For the overlaps, expand
\[
 \langle p_{ab},p_{cd}\rangle
 =\tfrac12(\mathbf1_{a=c}-\mathbf1_{a=d}-\mathbf1_{b=c}+\mathbf1_{b=d}).
\]
The reversed pair gives $-1$. Sharing just the first or just the second index gives $\frac{1}{2}$, with $r-2$ choices in each case. Sharing an index in opposite positions gives $-\frac{1}{2}$, again in two sets of $r-2$ choices. Disjoint ordered pairs give zero. Hence each row has absolute off-diagonal sum $1+4(r-2)\cdot\frac12=2r-3$ and sum of squared off-diagonal entries $1+4(r-2)\cdot\frac14=r-1$.
\end{proof}

We will arrange keys in mutually orthogonal copies of a root block. The following proposition records the relevant geometric parameters of such a configuration.
\begin{proposition}[Orthogonal root blocks]\label{prop:root-parameters}
Let $r\ge2$ and $n\ge1$ with $n(r-1)\le m$. Place an isometric copy of $R_r$ in each of $n$ mutually orthogonal $(r-1)$-dimensional subspaces of $\mathbb R^m$. The resulting $N=nr(r-1)$ unit keys are distinct and sum to zero. Each row of their Gram matrix $G_K$ has exactly $4r-6$ nonzero entries, and
\[
 \rho=\max_{i\ne j}(G_K)_{ij}\le\frac12,\qquad
 L=\max_i\sum_{j\ne i}|(G_K)_{ij}|=2r-3,\qquad
 \mathcal E_i=\mathcal E=\sum_{j\ne i}(G_K)_{ij}^2=r-1\ \text{ for every }i,
\]
with $\rho=\frac12$ when $r\ge3$. In particular, if $r-1$ divides $m$, then $n=m/(r-1)$ gives $N=mr$.
\end{proposition}
\begin{proof}
Keys in different subspaces are orthogonal and contribute zero entries to $G_K$. Each row of $G_K$ therefore vanishes outside one block, and within that block it is a row of the Gram matrix of $R_r$. By Lemma~\ref{lem:root-identities}, such a row has diagonal entry $1$, one entry $-1$, $4(r-2)$ entries $\pm\frac12$, and zeros elsewhere. This gives $1+1+4(r-2)=4r-6$ nonzero entries, absolute off-diagonal sum $2r-3$, and sum of squared off-diagonal entries $r-1$. The largest off-diagonal entry is $\frac12$ when $r\ge3$; when $r=2$, the off-diagonal entries are $-1$ and $0$, so $\rho\le0$. Finally, each copy of $R_r$ sums to zero by Lemma~\ref{lem:root-identities}, so the keys do too.
\end{proof}

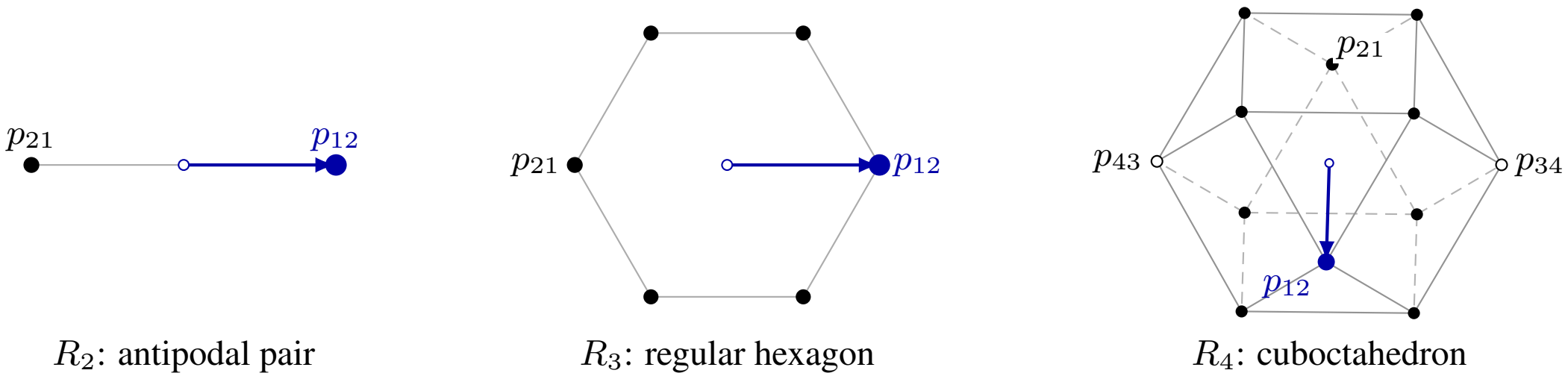
\begin{figure}[htbp]
\centering
\begin{tikzpicture}[font=\small,>=latex,baseline=(lab.base)]
  \draw[gray!65] (-1.35,0)--(1.35,0);
  \draw[blue!65!black,->,thick] (0,0)--(1.35,0);
  \draw[blue!65!black,fill=white] (0,0) circle (1.3pt);
  \fill[blue!65!black] (1.35,0) circle (2.7pt) node[above] {$p_{12}$};
  \fill (-1.35,0) circle (2pt) node[above] {$p_{21}$};
  \node (lab) at (0,-1.7) {$R_2$: antipodal pair};
\end{tikzpicture}\hspace{1.1cm}%
\begin{tikzpicture}[font=\small,>=latex,baseline=(lab.base)]
  \draw[gray!65] (0:1.35) \foreach \a in {60,120,...,360} {--(\a:1.35)};
  \foreach \a in {60,120,240,300} \fill (\a:1.35) circle (1.9pt);
  \draw[blue!65!black,->,thick] (0,0)--(0:1.35);
  \draw[blue!65!black,fill=white] (0,0) circle (1.3pt);
  \fill[blue!65!black] (0:1.35) circle (2.7pt) node[right] {$p_{12}$};
  \fill (180:1.35) circle (2pt) node[left] {$p_{21}$};
  \node (lab) at (0,-1.7) {$R_3$: regular hexagon};
\end{tikzpicture}\hspace{1.1cm}%
\begin{tikzpicture}[font=\small,>=latex,baseline=(lab.base)]
  % The twelve points are half-differences of the vertices of a regular tetrahedron.
  \begin{scope}[scale=.8,x={(-0.9711cm,-0.5379cm)},y={(0.9378cm,-0.5570cm)},z={(0.0000cm,1.1059cm)}]
    \coordinate (r12) at (1,1,0);
    \coordinate (r13) at (1,0,1);
    \coordinate (r14) at (0,1,1);
    \coordinate (r21) at (-1,-1,0);
    \coordinate (r23) at (0,-1,1);
    \coordinate (r24) at (-1,0,1);
    \coordinate (r31) at (-1,0,-1);
    \coordinate (r32) at (0,1,-1);
    \coordinate (r34) at (-1,1,0);
    \coordinate (r41) at (0,-1,-1);
    \coordinate (r42) at (1,0,-1);
    \coordinate (r43) at (1,-1,0);
    \draw[gray!60,densely dashed] (r21)--(r23) (r21)--(r24) (r21)--(r31) (r21)--(r41) (r31)--(r32) (r31)--(r34) (r31)--(r41) (r41)--(r42) (r41)--(r43);
    \draw[gray!85] (r12)--(r13) (r12)--(r14) (r12)--(r32) (r12)--(r42) (r13)--(r14) (r13)--(r23) (r13)--(r43) (r14)--(r24) (r14)--(r34) (r23)--(r24) (r23)--(r43) (r24)--(r34) (r32)--(r34) (r32)--(r42) (r42)--(r43);
    \foreach \i in {13,14,32,42,23,24,31,41}
      \fill (r\i) circle (1.9pt);
    \draw[blue!65!black,->,thick] (0,0,0)--(r12);
    \draw[blue!65!black,fill=white] (0,0,0) circle (1.3pt);
    \draw[fill=white] (r34) circle (1.75pt) node[right] {$p_{34}$};
    \draw[fill=white] (r43) circle (1.75pt) node[left] {$p_{43}$};
    \fill[blue!65!black] (r12) circle (2.7pt) node[below left] {$p_{12}$};
    \fill (r21) circle (2pt) node[above right,fill=white,inner sep=1pt] {$p_{21}$};
  \end{scope}
  \node (lab) at (0,-1.7) {$R_4$: cuboctahedron};
\end{tikzpicture}
\caption{Three root blocks in their intrinsic dimensions. The marked root $p_{12}$ has antipode $p_{21}$. In $R_4$, the edges join roots with overlap $\frac12$: the four edge neighbours of $p_{12}$ have overlap $\frac12$, their antipodes have overlap $-\frac12$, and the open circles $p_{34}$ and $p_{43}$ are orthogonal to $p_{12}$.}
\label{fig:cuboctahedron}
\end{figure}

\begin{example}[Small root blocks]\label{ex:small-root-blocks}
The smallest root block $R_2$ is an antipodal pair. The six points of $R_3$ form a regular hexagon in the plane $H_3$; this block is isometric to $P_6$ from Example~\ref{ex:polygon-capacity}. The twelve points of $R_4$ form a cuboctahedron in the three-dimensional space $H_4$ (Figure~\ref{fig:cuboctahedron}). For larger $r$ the root block $R_r$ is the vertex set of a higher-dimensional polytope.
\end{example}

\paragraph{Intuition.} Unlike the regular polygons $P_n$ of Example~\ref{ex:polygon-capacity}, whose vertices crowd together as $n$ grows, root blocks keep the key overlap at $\rho=\frac12$ however large they are. Since $R_r$ has $r(r-1)$ keys in $r-1$ dimensions, larger blocks pack more keys per dimension. The price for this is more interference: each key overlaps with more of the others, so $L$ grows with $r$. Section~\ref{sec:mub} supplies values with small coherence $\mu$ to offset this.

\subsection{Mutually unbiased bases}\label{sec:mub}
%Several orthonormal bases of the same space give many values with small inner products.
\begin{definition}[Mutually unbiased bases]\label{def:mub}
Let $\mathcal B_1,\ldots,\mathcal B_b$ be orthonormal bases of $\mathbb R^m$. We call these bases \emph{mutually unbiased} if
\[
 |\langle x,y\rangle|=\frac1{\sqrt m}
 \quad\text{for all }x\in\mathcal B_i,\ y\in\mathcal B_j,\ i\ne j.
\]
\end{definition}
\begin{lemma}[Mutually unbiased bases with a common sum]\label{lem:value-bases}
Let $s$ be a positive integer, $q=2^s$ and $m=q^2$. Then there exist $q$ orthonormal bases $\mathcal B_1,\ldots,\mathcal B_q$ of $\mathbb R^m$ that are mutually unbiased and have the same vector sum,
\[
 \sum_{x\in\mathcal B_1}x=\cdots=\sum_{x\in\mathcal B_q}x .
\]
\end{lemma}
\begin{proof}
See Appendix~\ref{app:root}.
\end{proof}

We will construct our values to be unions of several of these bases. The following proposition records the relevant geometric parameters of such a configuration.
\begin{proposition}[Unions of mutually unbiased bases]\label{prop:mub-parameters}
Let $s$ be a positive integer, let $q=2^s$ and $m=q^2$, and let $\mathcal B_1,\ldots,\mathcal B_b$ be $b$ of the bases in Lemma~\ref{lem:value-bases}, where $2\le b\le q$. Then their union consists of $N=bm$ distinct unit values whose Gram matrix $G_V$ satisfies
\[
 \mu=\max_{a\ne c}|(G_V)_{ac}|=m^{-\frac12},\qquad
 \sum_c(G_V)_{ac}=b\ \text{ for every }a.
\]
\end{proposition}
\begin{proof}
Within each basis distinct vectors are orthogonal, and across bases their inner products have absolute value $m^{-\frac12}<1$. Hence the $bm$ vectors are distinct, and $\mu=m^{-\frac12}$ since $b\ge2$. It remains to compute the Gram row sums. By Lemma~\ref{lem:value-bases}, the bases $\mathcal B_1,\ldots,\mathcal B_b$ have a common sum $w$, so the union sums to $bw$. If $v_a\in\mathcal B_j$, orthonormality of $\mathcal B_j$ gives $\langle v_a,w\rangle=\langle v_a,\sum_{x\in\mathcal B_j}x\rangle=1$, and hence $\sum_c(G_V)_{ac}=\langle v_a,bw\rangle=b$.
\end{proof}
%The constant row sums are condition (ii) of Proposition~\ref{prop:lifted-approx}, which Section~\ref{sec:approx} uses together with the low coherence.

\begin{example}[Two mutually unbiased bases in $\mathbb R^4$]\label{ex:small-value-bases}
For $q=2$, $m=4$, consider the two orthonormal bases
\[
 \mathcal B_1=\Big\{\tfrac12(1,\epsilon_1,\epsilon_2,\epsilon_1\epsilon_2):\epsilon_1,\epsilon_2\in\{\pm1\}\Big\},\qquad
 \mathcal B_2=\Big\{\tfrac12(1,\epsilon_1,\epsilon_2,-\epsilon_1\epsilon_2):\epsilon_1,\epsilon_2\in\{\pm1\}\Big\}.
\]
Every inner product between elements of the two bases is $\pm\frac12=m^{-\frac12}$. Both bases sum to $(2,0,0,0)$, and every row of the Gram matrix of their union sums to $2$. The construction of Appendix~\ref{app:root} generalises this example.
\end{example}

\paragraph{Intuition.} Orthonormal values would require as many dimensions as associations, which leads us to combine several bases. Filling $\mathcal K=\mathbb R^m$ with $m/(r-1)$ orthogonal copies of $R_r$ gives $N=\frac{m}{r-1}\cdot r(r-1)=mr$ keys (Proposition~\ref{prop:root-parameters}). Taking $b=r$ bases of $\mathcal V=\mathbb R^m$ supplies one value for each key, at the cost of coherence $\mu=m^{-\frac12}$. This coherence is small enough to offset the growth of $L$ in Section~\ref{sec:root-blocks}. The common sum of the bases is what makes the Gram row sums constant.

\subsection{Random sign vectors}\label{sec:sign-vectors}
%Random sign vectors give many values in few dimensions without an explicit construction.
\begin{definition}[Random sign matrix]\label{def:sign-matrix}
For integers $m,N\ge1$, a \emph{unit sign vector} in $\mathbb R^m$ has the form $m^{-1/2}(\epsilon_1,\ldots,\epsilon_m)^\top$ with $\epsilon_j\in\{\pm1\}$. A \emph{random sign matrix} $F\in\mathbb R^{m\times N}$ has independent entries, each equal to $m^{-1/2}$ or $-m^{-1/2}$ with probability $\frac12$; its columns $Fe_1,\ldots,Fe_N$ are unit sign vectors.
\end{definition}
\begin{lemma}[Norm concentration]\label{lem:sign-concentration}
Let $F\in\mathbb R^{m\times N}$ be a random sign matrix. For every fixed $x\in\mathbb R^N$ and $0<t<1$,
\[
 \Pr\Big(\big|\|Fx\|^2-\|x\|^2\big|>t\|x\|^2\Big)
 \le 2e^{-m(t^2/4-t^3/6)}\le 2e^{-mt^2/12}.
\]
\end{lemma}
\begin{proof}
See \citet[Sec.~4, Eqs.~(4.3) and (4.5)]{baraniuk2008rip}.
\end{proof}
We will take our values to be the columns of one fixed realisation of $F$, chosen so that the conclusion of Lemma~\ref{lem:sign-concentration} holds simultaneously for every vector $x$ that we need. A union bound shows that such a realisation exists (Appendix~\ref{app:randomunamb}).

%\paragraph{Intuition.} For comparison with Section~\ref{sec:mub}, applying Lemma~\ref{lem:sign-concentration} to the vectors $e_a\pm e_c$ and taking a union bound shows that, with high probability, the columns have coherence $\mu$ of order $\sqrt{\log N/m}$; Lemma~\ref{lem:signvalues} in Appendix~\ref{app:intermediate} gives a deterministic construction of the same order. For approximate reconstruction, however, Lemma~\ref{lem:gap} controls all value pairs at once through $\mu$. In a root block each read involves only $O(r)$ values, so Appendix~\ref{app:randomunamb} instead applies Lemma~\ref{lem:sign-concentration} directly to the polynomially many squared retrieval distances. Section~\ref{sec:random-reconstruction} explains the resulting improvement in the reconstruction bound.

\section{Exact reconstruction capacity}\label{sec:examples}\label{sec:content}
In this section we determine the exact reconstruction capacity $N_{\rm exact}(d_k,d_v)$ of the unnormalised Hebbian read for $d_k,d_v\ge2$. For comparison, we also determine the exact reconstruction capacity of the least-squares memory discussed in Section~\ref{sec:ls-example}.
\subsection{The unnormalised Hebbian read}\label{sec:orthogonal-read}
\begin{theorem}[Exact reconstruction for the Hebbian read]\label{thm:content}
For $d_k,d_v\ge2$, the exact reconstruction capacity of the unnormalised Hebbian read is $N_{\rm exact}(d_k,d_v)=d_k$.
\end{theorem}
\begin{proof}
By the first row of Table~\ref{tab:criteria}, which is Lemma~\ref{lem:coefficient-rigidity} with $C=G_K$, the Hebbian read reconstructs every binding exactly if and only if $G_K=I_N$, that is, if and only if the keys are orthonormal. Orthonormal keys in $\mathbb R^{d_k}$, such as the coordinate unit vectors $e_1,\ldots,e_N$, exist precisely when $N\le d_k$, and then any $N$ distinct unit values work.
\end{proof}

\begin{remark}[The roles of the key and value dimensions]\label{rem:key-value-dimensions}
The orthogonal keys in this proof already show that the dimensions of $\mathcal K$ and $\mathcal V$ play different roles. Orthogonal keys provide independent directions in $\mathcal K$ for querying the stored associations, so this construction supports up to $\dim\mathcal K=d_k$ associations. The map $W$ sends these directions to their assigned values in $\mathcal V$, which may be linearly dependent. We therefore impose no requirement that $d_v\ge d_k$. For example, $d_k$ orthogonal keys can be assigned any $d_k$ distinct points on a unit circle in the value space.
\end{remark}

\subsection{The least-squares read}\label{sec:ls-memory}\label{sec:simplex-read}
Under a binding $\pi$, the least-squares read (Section~\ref{sec:ls-example}) at $k_i$ is $\sum_j\Pi_{ij}v_{\pi(j)}$, where $\Pi=KK^+$; like the Hebbian read, it is linear in the values, with a coefficient matrix that does not depend on the binding.

\begin{theorem}[Exact reconstruction for the least-squares read]\label{thm:ls-exact}
For $d_k,d_v\ge2$, the exact reconstruction capacity of the least-squares memory is $d_k+1$.
\end{theorem}
For the lower bound, we arrange the keys as the vertices of a regular simplex, as follows.
%Thus the least-squares read reconstructs one more association than the Hebbian read, so the count in Theorem~\ref{thm:content} is specific to the unnormalised Hebbian read. For the lower bound we need $d_k+1$ keys, which forces some overlap. However, the interference is particularly simple when all off-diagonal overlaps are equal. A simplex does exactly this: it permits one more vector than its intrinsic dimension, with the same negative overlap between every distinct pair.
\begin{definition}[Centred unit regular simplex]\label{def:unit-simplex}
For $r\ge1$, set
\[
 x_i=\sqrt{\tfrac{r+1}{r}}\left(e_i-\frac{\mathbf1}{r+1}\right),
 \qquad i=1,\ldots,r+1.
\]
We call the set $\Sigma_r=\{x_1,\ldots,x_{r+1}\}$ a \emph{centred unit regular $r$-simplex}, as well as any isometric copy of this set in $\mathcal K$ or $\mathcal V$.
\end{definition}
For example, $\Sigma_2$ is an equilateral triangle and $\Sigma_3$ a regular tetrahedron.
\begin{lemma}[Simplex identities]\label{lem:simplex-identities}
For $r\ge1$, the points $x_i\in\Sigma_r$, $1\le i\le r+1$, have zero sum. The Gram matrix of $\Sigma_r$ is
\[
 G=\frac{r+1}{r}I_{r+1}-\frac1r J_{r+1},
 \qquad J_{r+1}=\mathbf1\mathbf1^\top,
\]
where $J_{r+1}$ is the $(r+1)\times(r+1)$ all-ones matrix. Thus every vertex has unit norm, and every pair of distinct vertices has inner product $-\frac1r$ and squared distance $\frac{2(r+1)}r$. The vertices are therefore equally separated about their common centroid at the origin.
The set $\Sigma_r$ spans the $r$-dimensional space $\mathbf1^\perp\subset\mathbb R^{r+1}$.
\end{lemma}
\begin{proof}
Taking inner products in Definition~\ref{def:unit-simplex} gives $G$ and the stated identities. Each $x_i$ is orthogonal to $\mathbf1$, so $\mathrm{span}(\Sigma_r)\subseteq\mathbf1^\perp$. The matrix $J_{r+1}$ acts as zero on $\mathbf1^\perp$ and as multiplication by $r+1$ on $\mathrm{span}\{\mathbf1\}$. Thus $G$ has eigenvalue $\frac{r+1}{r}$ with multiplicity $r$ and eigenvalue zero with multiplicity one. Since $\operatorname{rank}G=r$, we have $\mathrm{span}(\Sigma_r)=\mathbf1^\perp$.
\end{proof}

\begin{proof}[Proof of Theorem~\ref{thm:ls-exact}]
For the lower bound, let $N=d_k+1$, take the keys to be an isometric copy of $\Sigma_{d_k}$ in $\mathcal K=\mathbb R^{d_k}$, which exists since $\Sigma_{d_k}$ spans a $d_k$-dimensional space (Lemma~\ref{lem:simplex-identities}). Take distinct unit values with \emph{zero mean}, $\sum_bv_b=0$; such values exist in every $d_v\ge2$, for example as the vertices of a regular polygon. By Lemma~\ref{lem:simplex-identities}, $G_K$ is a positive multiple of $I-\frac1NJ$, with $J$ the all-ones matrix, so the column space of $K$ is $\mathbf1^\perp$ and $\Pi=I-\frac1NJ$. The least-squares read is then $v_{\pi(i)}-\frac1N\sum_bv_b=v_{\pi(i)}$ for every $\pi$. For the upper bound, $C=\Pi=KK^+$ has rank at most $d_k$, and Lemma~\ref{lem:coefficient-rigidity} gives $N\le d_k+1$.
\end{proof}

The following example shows that output normalisation can increase the capacity in Theorem~\ref{thm:content}.
 
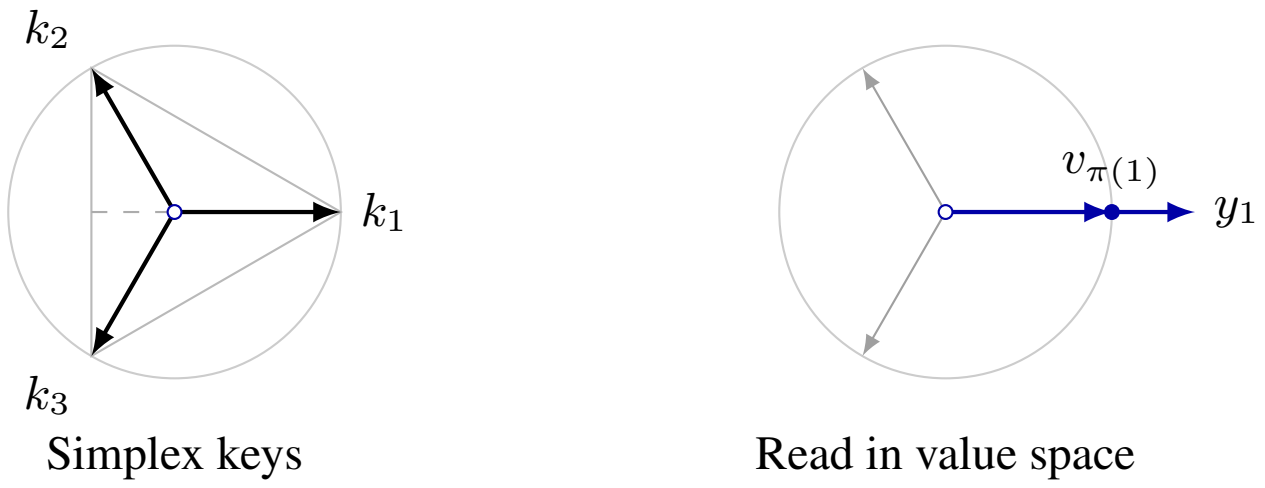
\begin{figure}[htbp]
\centering
\begin{tikzpicture}[>=latex,font=\small]
  \begin{scope}[xshift=-2.6cm]
    \draw[gray!40] (0,0) circle (1.1);
    \draw[gray!55] (0:1.1)--(120:1.1)--(240:1.1)--cycle;
    \draw[gray!65,dashed] (-.55,0)--(0,0);
    \foreach \ang/\lbl/\pos in {0/1/right,120/2/above left,240/3/below left}
      \draw[->,thick] (0,0)--(\ang:1.1) node[\pos] {$k_{\lbl}$};
    \draw[blue!65!black,fill=white] (0,0) circle (1.3pt);
    \node at (0,-1.63) {Simplex keys};
  \end{scope}
  \begin{scope}[xshift=2.5cm]
    \draw[gray!40] (0,0) circle (1.1);
    \foreach \ang in {120,240} \draw[gray!75,->] (0,0)--(\ang:1.1);
    \draw[thick,blue!65!black,->] (0,0)--(1.1,0);
    \draw[thick,blue!65!black,->] (1.1,0)--(1.65,0);
    \fill[blue!65!black] (1.1,0) circle (1.5pt);
    \node[above] at (1.10,.03) {$v_{\pi(1)}$};
    \node[right] at (1.65,0) {$y_1$};
    \draw[blue!65!black,fill=white] (0,0) circle (1.3pt);
    \node at (0,-1.63) {Read in value space};
  \end{scope}
\end{tikzpicture}
\caption{Reading the first of three simplex keys. Both other keys have projection $-\frac{1}{2}$ onto $k_1$ (left). The two remaining values sum to $-v_{\pi(1)}$, so their weighted contribution extends the target vector (right). Output normalisation brings the read back to the marked unit target.}
\label{fig:simplex-read}
\end{figure}

\begin{example}[The Hebbian read on simplex keys]\label{ex:simplex-hebbian}
With the simplex keys and zero-mean values from the proof of Theorem~\ref{thm:ls-exact}, Lemma~\ref{lem:simplex-identities} gives $(G_K)_{ij}=-\frac{1}{\dk}$ for $i\ne j$, so the unnormalised Hebbian read is
\[
 y_i=v_{\pi(i)}-\frac1\dk\sum_{j\ne i}v_{\pi(j)}.
\]
Every binding uses each value exactly once, so $\sum_{j\ne i}v_{\pi(j)}=-v_{\pi(i)}$ and hence $y_i=(1+1/d_k)\,v_{\pi(i)}$. The read identifies the target, but does not reconstruct it exactly, in line with Theorem~\ref{thm:content}. Output normalisation recovers the target, since the scalar $1+1/d_k$ is positive and the target is a unit vector. Row normalisation, however, returns zero under our convention: each simplex Gram row sums to $1+d_k(-1/d_k)=0$. See Figure~\ref{fig:simplex-read} for an illustration when $d_k=2$.
\end{example}

See Appendices~\ref{thy:T3} and~\ref{app:tolerance} for further results on the least-squares read and on reconstruction within a tolerance.

\section{Identification capacity}
\label{sec:upper}
Next, we give lower bounds on the identification capacity $N_{\rm ident}(d_k,d_v)$ of the unnormalised Hebbian read. We begin with cross-polytope keys, which show how correct ranking can survive reconstruction error; for these we check identification directly (Section~\ref{sec:ident}). We then obtain superlinear growth by combining the root blocks and mutually unbiased bases of Section~\ref{sec:geometry} (Section~\ref{sec:root-identification}). For these we use the third row of Table~\ref{tab:criteria}: identification holds whenever $(1-\rho)(1-\mu)>2\mu L$, so it suffices to compute the key overlap $\rho$, the absolute row sum $L$ and the value coherence $\mu$.

\subsection{Cross-polytope keys: identification through acute angles}
\label{sec:ident}
\begin{figure}[htbp]
\centering
\begin{tikzpicture}[scale=1.05,>=latex,baseline=-0.6cm]
  \draw[gray!25] (0,0) circle (1);
  \foreach \a in {0,90,180,270}{\draw[->,thick,gray!55] (0,0)--(\a:1);}
  \draw[->,very thick] (0,0)--(0:1) node[right]{$e_1$};
  \draw[->,very thick,red!70!black] (0,0)--(180:1) node[left]{$-e_1$};
  \node at (90:1)[above]{$e_2$}; \node at (270:1)[below]{$-e_2$};
  \draw[blue!65!black,fill=white] (0,0) circle (1.3pt);
  \node[align=center,font=\small] at (0,-1.65){query $e_1\Rightarrow$ only $e_1,-e_1$ active\\[-2pt]$y_i=v_a-v_c$};
\end{tikzpicture}
\hspace{0.8cm}
\begin{tikzpicture}[scale=1.05,>=latex,baseline=-0.6cm]
  \draw[gray!25] (0,0) circle (1);
  \coordinate (vx) at (35:1); \coordinate (vy) at (150:1); \coordinate (vz) at (283:1);
  \draw[thick] (vx)--(vy)--(vz)--cycle;
  \draw[->,blue,very thick] (vz)--(vx) node[midway,right,font=\small]{$y_i$};
  \pic[draw=orange!85!black,thick,angle radius=8mm,"$\theta$"{font=\small,orange!60!black}]{angle=vy--vx--vz};
  \foreach \p in {vx,vy,vz}{\fill (\p) circle (1.2pt);}
  \node at (vx)[above right]{$v_a$}; \node at (vy)[above left]{$v_b$}; \node at (vz)[below]{$v_c$};
  \node[align=center,font=\small] at (0,-1.65){win $\iff\theta<90^\circ$\\[-2pt]$(v_a{-}v_b)^\top(v_a{-}v_c)>0$};
\end{tikzpicture}
\hspace{0.8cm}
\begin{tikzpicture}[scale=1.05,>=latex,baseline=-0.6cm]
  \draw[gray!25] (0,0) circle (1);
  \coordinate (e1) at (0:1);\coordinate (e2) at (90:1);\coordinate (me2) at (270:1);\coordinate (me1) at (180:1);
  \foreach \p in {e1,e2,me1,me2}{\draw[->,thick,gray!55] (0,0)--(\p); \fill (\p) circle (1.2pt);}
  \draw[red!75!black,thick] (e2)--(e1)--(me2);
  \pic[draw=red!75!black,thick,angle radius=6mm]{angle=e2--e1--me2};
  \draw[blue!65!black,fill=white] (0,0) circle (1.3pt);
  \node[align=center,font=\small,red!70!black] at (0,-1.65){$N=4$ in $\mathbb R^2$: a right angle,\\[-2pt]so $\Asph(2)=3$};
\end{tikzpicture}
\caption{With cross-polytope keys the read is a difference of two values (left); the target beats a
competitor exactly when the apex angle at the target is acute (middle); four unit vectors in the plane
always contain a right or obtuse apex angle (right).}
\label{fig:acute}\label{fig:asph}
\end{figure}
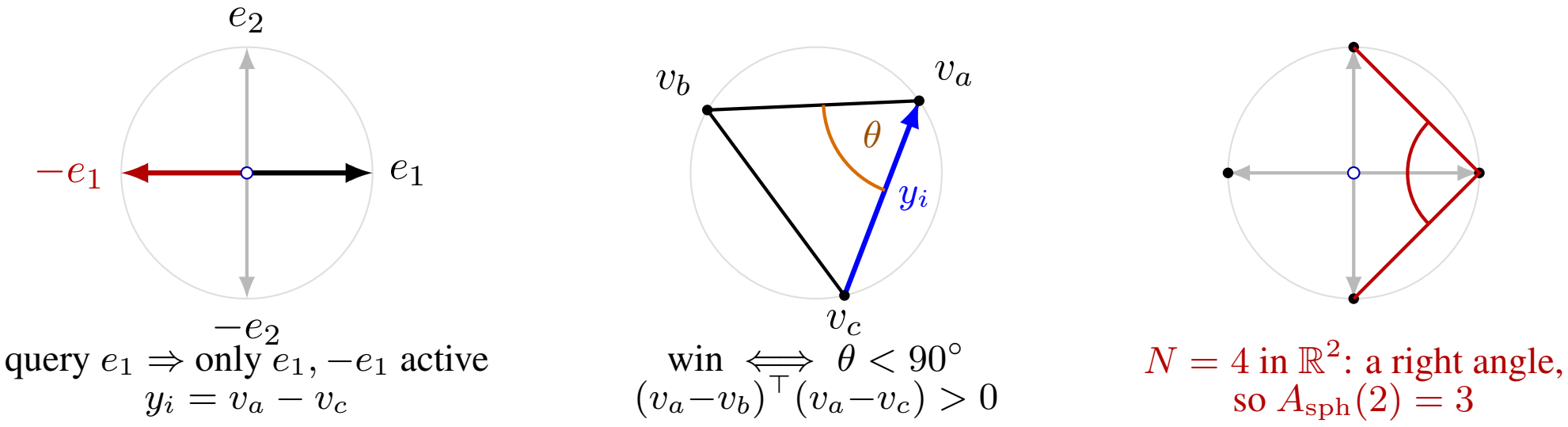

The simplex keys of Section~\ref{sec:simplex-read} already identify $d_k+1$ associations, since the read $y_i=(1+1/d_k)v_{\pi(i)}$ has larger inner product with the target than with every distinct unit competitor. Starting instead from the $d_k$ orthogonal keys of Section~\ref{sec:orthogonal-read}, we can double their number by including the antipode of each key. To do this, let us take the $2\dk$ keys to be the vertices of the \emph{cross-polytope} $C_{d_k}=\{\pm e_1,\ldots,\pm e_{\dk}\}$, which consists of orthogonal copies of the root block $R_2$ (Example~\ref{ex:small-root-blocks}). Each key is orthogonal to every other key except its antipode, with which it has inner product $-1$. Thus Eq.~\eqref{eq:read} gives
\[
y_i=v_a-v_c ,
\]
where $v_a$ is the target, assigned to the query, and $v_c$ is the value assigned to its antipode (Fig.~\ref{fig:acute}, left). The reconstruction error is $\|v_c\|=1$ under every binding, so the question is only whether the read identifies its target. This depends on the shape of a triangle.

To see this, observe that the read $y_i=v_a-v_c$ is the edge from $v_c$ to $v_a$. Since the values are unit vectors, the score difference against a competitor $v_b$ is
\begin{equation}
y_i^\top v_a-y_i^\top v_b=(v_a-v_b)^\top(v_a-v_c),
\label{eq:acute}
\end{equation}
the inner product of the two triangle edges that meet at $v_a$. It is positive exactly when the angle at $v_a$ is acute (Fig.~\ref{fig:acute}, middle). When the competitor is $v_c$ itself, the score difference is $\|v_a-v_c\|^2>0$. For every other competitor, permutation independence allows any three distinct values to occupy the roles of $v_a$, $v_b$ and $v_c$. Consequently identification succeeds under every binding exactly when every triangle formed by three of the values is acute at each vertex. We call a set of unit vectors with this property a \emph{spherical acute set}.

Let $\Asph(d)$ denote the largest size of a spherical acute set in $\mathbb R^d$. In the plane an equilateral triangle works. On the other hand, four points in circular order form a cyclic quadrilateral whose opposite angles sum to $\pi$, so at least one angle is right or obtuse. Thus $\Asph(2)=3$ (Fig.~\ref{fig:asph}, right).

In higher dimensions there is enough room for all $2d$ values. An acute set in Euclidean space can be shrunk into a small patch of a sphere in one additional dimension, preserving its finitely many strict angles. Appendix~\ref{thy:T2} uses this to construct spherical acute sets of at least $2d$ unit vectors in $\mathbb R^d$ for every $d\ge6$, and gives a twelve-point configuration for $d=5$. Thus the cross-polytope identifies $2d$ associations in equal key and value dimension for every $d\ge5$ (Corollary~\ref{cor:diag}).

The factor of two has a geometric explanation: each of the $d$ coordinate directions serves two keys because a query can tolerate the contribution from its antipode. We show that $2d$ is the largest possible count if each key has at most one interfering neighbour (Lemma~\ref{lem:L2}). To exceed this bound, we therefore need a configuration in which some queries tolerate interference from several neighbours under every binding.

\subsection{Superlinear identification with root blocks}\label{sec:root-identification}
The root blocks of Section~\ref{sec:root-blocks}, with the mutually unbiased bases of Section~\ref{sec:mub}, provide such configurations and allow us to reach order $d^{\frac{3}{2}}$ for identification. Recall that the cross-polytope consists of orthogonal copies of the smallest root block $R_2$. In larger blocks each query has several interfering neighbours, while $1-\rho\ge\frac12$ for every block size, so the blocks can grow without bringing a competitor arbitrarily close to the query. Let us calculate the allowable block size.

\begin{theorem}[Root-block construction]
\label{thm:root}
For $m=4^s$ with $s\ge3$ an integer, there are explicit unit keys and distinct unit values in $\mathbb R^m$ with
\[
N=\frac18m^{\frac{3}{2}}+m,\qquad \graw\ge\frac{3}{2\sqrt m}>0.
\]
Consequently, for every integer $d\ge64$,
\[
\Nmax(d)\ge\frac1{64}d^{\frac{3}{2}}.
\]
\end{theorem}
\begin{proof}
Write $q=\sqrt m=2^s$ and $r=\frac q8+1$, so that $r-1$ divides $m$. For the keys, place an isometric copy of $R_r$ in each of $m/(r-1)$ mutually orthogonal subspaces of dimension $r-1$. This gives $N=mr$ keys, and by Proposition~\ref{prop:root-parameters}, $\rho\le\frac12$ and $L=2r-3=\frac q4-1$. For the values, take $r\le q$ of the bases of Lemma~\ref{lem:value-bases}; by Proposition~\ref{prop:mub-parameters}, their union consists of $N=mr$ distinct unit values with $\mu=\frac1q$. Then
\[
 (1-\rho)(1-\mu)-2\mu L\ \ge\ \frac12\left(1-\frac1q\right)-\frac2q\left(\frac q4-1\right)=\frac{3}{2q},
\]
so Lemma~\ref{lem:suff} gives $\graw\ge\frac{3}{2q}=\frac{3}{2\sqrt m}$, with $N=mr=\frac18m^{3/2}+m$.

For any $d\ge64$, let $m$ be the largest power of four not exceeding $d$, so that $m\ge64$ and $\frac d4<m\le d$. Appending zero coordinates to all keys and values preserves inner products, and hence the score gap, so $\Nmax(d)\ge\frac18m^{3/2}>\frac18\big(\frac d4\big)^{3/2}=\frac1{64}d^{3/2}$.
\end{proof}

Superlinear identification can also be obtained from blocks whose key separation shrinks as they grow. Appendix~\ref{app:intermediate} gives two such constructions: regular polygons in orthogonal planes with deterministic sign values, giving $\Omega(d^{\frac{13}{12}})$ (Theorem~\ref{thm:superlinear}), and separated points on spheres of a fixed dimension with random values, giving $\Omega(d^{\frac32-\varepsilon})$ for every $\varepsilon>0$ (Theorem~\ref{thm:blockwise}).

\begin{remark}[Identification and output normalisation]\label{rem:unit-identification}
Identification is unaffected by normalising the output, so all bounds in this section also hold for the output-normalised read. Indeed, for unit candidates $v_a,v_b$ and a nonzero read $y$,
\[
 \left\|\frac{y}{\|y\|}-v_a\right\|^2
 -\left\|\frac{y}{\|y\|}-v_b\right\|^2
 =\frac1{\|y\|}\left(\|y-v_a\|^2-\|y-v_b\|^2\right).
\]
The positive factor preserves every comparison. A zero read ties all unit candidates and cannot strictly identify its target. Thus a configuration identifies every binding under the unnormalised Hebbian read if and only if it does so under the output-normalised read, which leaves zero outputs at zero. Writing $N_{\rm ident}^{\rm unit}$ for the capacity under output normalisation, we therefore have
\[
 N_{\rm ident}^{\rm unit}(d_k,d_v)=\Nmax(d_k,d_v).
\]
%The equality concerns identification, not reconstruction errors or the size of the score gap, and does not assert equivalence with row normalisation.
\end{remark}

\section{Approximate reconstruction capacity}\label{sec:approx}
We now give lower bounds on the approximate reconstruction capacity $N_{\rm approx}(d_k,d_v;\varepsilon)$ of the unnormalised Hebbian read. Recall from the second row of Table~\ref{tab:criteria} that, after a lift to dimensions $d_k+1$ and $d_v+1$, approximate reconstruction holds whenever the keys sum to zero, the value Gram matrix has constant row sums, every key has the same row energy $\mathcal E$, and $(1-\rho)(1-\mu)>\mu(L^2-\mathcal E+4L)$, for every tolerance $\varepsilon$ with $0<\varepsilon^2\le\mathcal E/4-1$. For the explicit construction of Section~\ref{sec:explicit-reconstruction} we therefore check the three symmetry conditions and compute $\rho$, $L$, $\mathcal E$ and $\mu$; the probabilistic construction of Section~\ref{sec:random-reconstruction} replaces the last inequality by a concentration argument. 
%Recall from Section~\ref{sec:retrieval} that an error bound alone admits arbitrarily many associations by clustering the values (Example~\ref{ex:clustered-reconstruction}), which is why approximate reconstruction (Definition~\ref{def:unambiguous}) also requires the tolerance to exclude every incorrect candidate. Moreover, a single tolerance must serve every query and binding. 
Section~\ref{sec:upper} showed that root blocks with mutually unbiased bases identify order $d^{\frac32}$ associations. The same geometry still permits superlinear approximate reconstruction, but with smaller blocks, and the configuration must be lifted to meet a prescribed tolerance. Random sign values are then used to improve the exponent.

To see what the stronger criterion demands, let us compare it with identification. While identification requires only that the target be closer than its competitors on each individual read, approximate reconstruction requires a single radius to separate correct and incorrect values across all queries and bindings, so the largest target distance must be smaller than the smallest competitor distance, even for different reads. We therefore seek configurations in which the target distances vary little and each competitor remains farther away (constant target distances are useful but not necessary). To do this, observe that orthonormal values make every target distance depend only on the query. Indeed, when $N\le d_v$ we may take the values to be orthonormal, so that $G_V=I_N$. It follows from Eq.~\eqref{eq:read} that
\begin{equation}
 \|y_i-v_{\pi(i)}\|^2=\sum_{j\ne i}(G_K)_{ij}^2=\mathcal E_i
 \label{eq:orthonormal-energy}
\end{equation}
for every binding $\pi$. The right-hand side depends on the query $i$ but not on $\pi$.

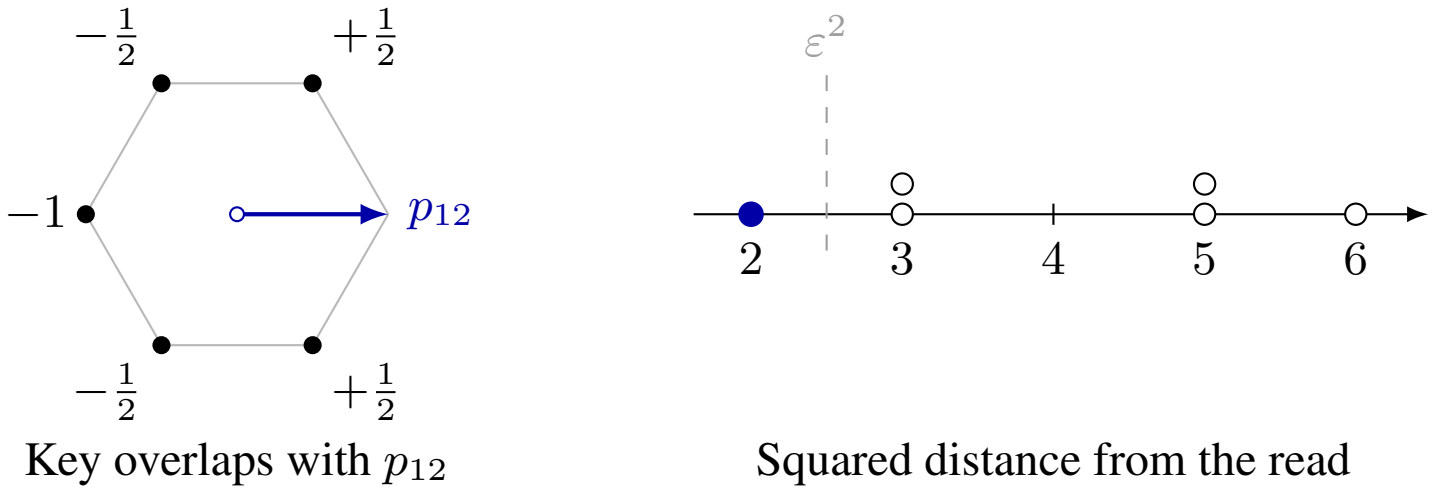
\begin{figure}[htbp]
\centering
\begin{tikzpicture}[>=latex,font=\small]
  \begin{scope}[xshift=-3.2cm]
    \draw[gray!55] (0:1) \foreach \a in {60,120,...,360} {--(\a:1)};
    \foreach \a/\w/\pos in {60/{+\tfrac12}/above right,120/{-\tfrac12}/above left,180/{-1}/left,240/{-\tfrac12}/below left,300/{+\tfrac12}/below right} {
      \fill (\a:1) circle (1.7pt) node[\pos] {$\w$};
    }
    \draw[blue!65!black,thick,->] (0,0)--(0:1) node[right] {$p_{12}$};
    \draw[blue!65!black,fill=white] (0,0) circle (1.3pt);
    \node at (0,-1.65) {Key overlaps with $p_{12}$};
  \end{scope}
  \begin{scope}[xshift=.2cm]
    \draw[->] (-.38,0)--(4.48,0);
    \foreach \x/\n in {0/2,1/3,2/4,3/5,4/6} {
      \draw (\x,.07)--(\x,-.07) node[below] {$\n$};
    }
    \fill[blue!65!black] (0,0) circle (2.4pt);
    \foreach \x/\h in {1/0,1/.20,3/0,3/.20,4/0}
      \draw[fill=white] (\x,\h) circle (2pt);
    \draw[gray!75,dashed] (.5,-.24)--(.5,.92) node[above] {$\varepsilon^2$};
    \node at (2,-1.65) {Squared distance from the read};
  \end{scope}
\end{tikzpicture}
\caption{A six-key root block with orthonormal values. The roots $p_{ab}=\frac{e_a-e_b}{\sqrt2}$ for $a,b\in\{1,2,3\}$, $a\ne b$, form a regular hexagon in the zero-sum plane. Each label around the query gives its neighbour's coefficient in the read. On the right, each dot represents one candidate value. The target lies at squared distance two and the nearest competitors at three, so the same threshold works at every vertex under every binding.}
\label{fig:root-distances}
\end{figure}

\begin{example}[A common threshold on the hexagon]\label{ex:hexagon-threshold}
Let $d_k=2$ and $d_v=6$. Let us take the $N=6$ keys to be an isometric copy of the root block $R_3$, a regular hexagon in $\mathcal K=\mathbb R^2$ (Section~\ref{sec:root-blocks}), and the six values to be orthonormal. By Eq.~\eqref{eq:orthonormal-energy}, the squared target distance at query $i$ is its row energy $\mathcal E_i$, whatever the binding. Looking around the hexagon from any vertex, the five interfering coefficients are $\frac{1}{2},-\frac{1}{2},-1,-\frac{1}{2},\frac{1}{2}$, and their squares sum to two. Hence the correct squared distance is exactly two for every query and binding. A competitor on another key with coefficient $p$ has squared distance larger by $2(1-p)\ge1$. So every competitor is at squared distance at least three, and any tolerance $\varepsilon$ with $\sqrt2\le\varepsilon<\sqrt3$ works for every query and binding. A common tolerance is thus possible despite the large error, because that error is the same for every read. Figure~\ref{fig:root-distances} shows how the overlaps of the six roots determine the distances to all six candidates.
\end{example}

In Example~\ref{ex:hexagon-threshold}, orthonormality of the values meant that $N\le d_v$. To go beyond this, as in Section~\ref{sec:root-identification}, we use the mutually unbiased bases of Section~\ref{sec:mub}. The squared error then varies slightly around the row energy $\mathcal E_i$, and we must bound that variation over every binding by condition (iv) of Proposition~\ref{prop:lifted-approx}. Example~\ref{ex:hexagon-threshold} also explains the choice of keys: in a root block every query has the same pattern of interfering neighbours, and hence the same row energy (Lemma~\ref{lem:root-identities}), as condition (iii) requires.

\subsection{Explicit superlinear reconstruction}\label{sec:explicit-reconstruction}
\begin{theorem}[Explicit approximate reconstruction]\label{thm:unamb}
There exists $c>0$ such that, for the unnormalised Hebbian read, $N_{\rm approx}(d;\varepsilon)\ge c\,d^{\frac{5}{4}}$ for every $\varepsilon>0$ and $d\ge d_0(\varepsilon)$.
\end{theorem}
\paragraph{Idea of the proof.}
Proposition~\ref{prop:lifted-approx} reduces the theorem to constructing, in dimension $m=d-1$, a configuration that satisfies its four conditions with $N\ge cd^{\frac54}$ and $\mathcal E\to\infty$; the proposition then lifts it to dimension $d$. Let us take the same keys and values as in Theorem~\ref{thm:root}: mutually orthogonal copies of the root block $R_r$ (Proposition~\ref{prop:root-parameters}) and $r$ mutually unbiased bases (Proposition~\ref{prop:mub-parameters}). These satisfy conditions (i)--(iii) for every $r$, so it remains to choose the block parameter $r$ so that condition (iv) holds. In dimension $m$, the blocks supply $N=mr$ keys with $L=O(r)$, and the values have coherence $\mu=m^{-\frac12}$. The identification criterion controls a target and a competitor on the same read, and involves the interference linearly through $L$. Here we must also control the variation in target distances across different reads; condition~(iv), $(1-\rho)(1-\mu)>\mu(L^2-\mathcal E+4L)$, involves $L^2$, and this stronger requirement determines the allowable root-block size. Schematically, the two criteria require
\[
\begin{aligned}
\text{identification:}&\quad \mu L=O\Big(\frac{r}{\sqrt m}\Big)=O(1),\\
\text{approximate reconstruction:}&\quad \mu L^2=O\Big(\frac{r^2}{\sqrt m}\Big)=O(1).
\end{aligned}
\]
Since the key overlap gap remains fixed, the first allows $r$ proportional to $\sqrt m$ with a sufficiently small constant, giving $N=\Theta(m^{\frac32})$ in Theorem~\ref{thm:root}. The second suggests $r=\Theta(m^{\frac14})$ and hence $N=\Theta(m^{\frac54})$. This accounts for the difference between the explicit lower bounds and leaves open how much larger a configuration could be under either criterion.

If the designer may choose the radius, any $\varepsilon$ with $E(K,V)\le\varepsilon<D(K,V)$ suffices, and Lemma~\ref{lem:gap} provides such an $\varepsilon$ whenever its interval is non-empty; Remark~\ref{rem:existential-radius} collects the capacity bounds for this case. By contrast, here $\varepsilon$ is prescribed in advance, while the correct distances before lifting grow as $\sqrt{\mathcal E}$, and the lift of Lemma~\ref{lem:cap-lift} contracts them by the factor $\tau$.

\begin{proof}
Let $s$ be a positive integer, $q=2^s$ and $m=q^2$, and take $r-1$ to be the largest power of two at most $\frac{\sqrt q}{8}$. For sufficiently large $q$, $r\ge3$ and $r-1$ divides $m$. In each of $m/(r-1)$ orthogonal subspaces place an isometric copy of $R_r$. By Proposition~\ref{prop:root-parameters}, the resulting $N=mr$ keys sum to zero and have
\[
\rho=\frac{1}{2},\qquad L=2r-3,\qquad \mathcal E=r-1 .
\]
Take $r$ bases from Lemma~\ref{lem:value-bases}. By Proposition~\ref{prop:mub-parameters}, their union supplies $N=mr$ distinct unit values with $\mu=\frac1q$ and constant value-Gram row sum $R=r$.

We verify the conditions of Proposition~\ref{prop:lifted-approx}. The keys sum to zero and the values have constant Gram row sums by construction, giving (i) and (ii), and every key has the same row energy $\mathcal E=r-1$, giving (iii). For (iv), the term that limits the block size is $\mu L^2$, the accumulated uncertainty in the squared error. Here $L^2-\mathcal E+4L=4(r-1)^2+3(r-1)-3\le7(r-1)^2$, so
\[
(1-\rho)(1-\mu)-\mu(L^2-\mathcal E+4L)\ \ge\ \frac{1-1/q}{2}-\frac{7}{64}\ >\ 0 .
\]
Hence, for every $\varepsilon$ with $\varepsilon^2\le\frac{r-1}{4}-1$, the proposition gives $N=mr$ unit keys and distinct unit values in $\mathbb R^{m+1}$ with $E(K,V)\le\varepsilon<D(K,V)$.

For arbitrary $d$, take the largest power of four $m\le d-1$ and append zero coordinates. Then $m\ge \frac{d}{8}$ for $d\ge2$, and $r-1> m^{\frac{1}{4}}/16$. We may take $c=8^{-\frac{5}{4}}/16$, with $d_0(\varepsilon)$ large enough that $r\ge3$ and $\frac{r-1}{4}-1\ge\varepsilon^2$.
\end{proof}

\begin{figure}[htbp]
\centering
\begin{tikzpicture}[>=latex,font=\small]
  \begin{scope}[xshift=-2.7cm]
    \draw[gray!60] (-1.5,0) arc[start angle=180,end angle=0,radius=1.5];
    \draw[gray!60] (-1.62,0)--(1.62,0);
    \draw[gray!70,->] (0,-.12)--(0,1.75);
    \draw[gray!60,dashed] (-.9,1.2)--(.9,1.2);
    \draw[thick,blue!65!black] (0,1.2)--(.9,1.2) node[midway,below] {$\tau$};
    \fill[blue!65!black] (.9,1.2) circle (2pt) node[right] {$v_b$};
    \node[left] at (0,.53) {$\sqrt{1-\tau^2}$};
    \node at (0,-.53) {Meridian section};
  \end{scope}
  \begin{scope}[xshift=2.55cm,yshift=.72cm]
    \draw[gray!60] (0,0) circle (.91);
    \coordinate (target) at (25:.91);
    \coordinate (other) at (150:.91);
    \coordinate (read) at (1.34,.02);
    \draw[gray!75,dashed] (other)--(read);
    \draw[thick,blue!65!black] (target)--(read);
    \fill (other) circle (2pt) node[above left] {$v_b$};
    \fill[blue!65!black] (target) circle (2pt) node[above right] {$v_a$};
    \draw[thick,fill=white] (read) circle (2.4pt) node[right] {$y_i^\pi$};
    \node at (0,-1.25) {View along the polar axis};
  \end{scope}
\end{tikzpicture}
\caption{The lift of Lemma~\ref{lem:cap-lift}, which places the values on a spherical cap, illustrated with two transverse dimensions. The values lie on a latitude of radius $\tau$ (left). The lifted key coefficients sum to one, so the read has the same height as every candidate. The two segments in the view from above (right) therefore give the full Euclidean distances to those candidates. Varying $\tau$ scales both segments in the same proportion.}
\label{fig:cap-lift}
\end{figure}
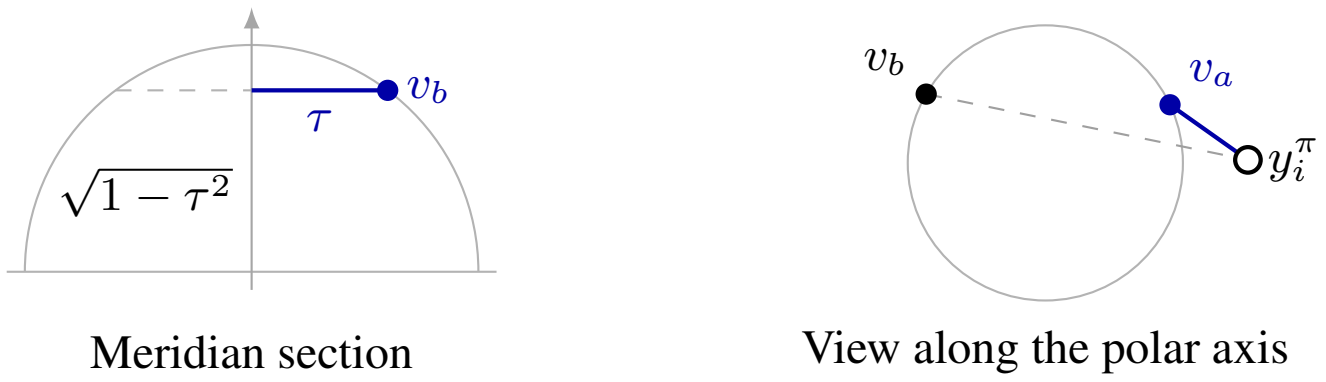

Figure~\ref{fig:cap-lift} shows why the common polar coordinate drops out of every distance comparison in the lift of Lemma~\ref{lem:cap-lift}.

The lift places all values on a spherical cap. Their pairwise distances are multiplied by $\tau=\Theta(\varepsilon/\sqrt{\mathcal E})$, so their separation tends to zero. This freedom to shrink all distances by a common factor explains how an arbitrarily small fixed tolerance can coexist with superlinear storage.

\subsection{A probabilistic improvement}\label{sec:random-reconstruction}
\begin{theorem}[Probabilistic approximate reconstruction]\label{thm:random-unamb}
For the unnormalised Hebbian read and every fixed $\varepsilon>0$, we have $N_{\rm approx}(d;\varepsilon)=\Omega\big(d^{\frac{4}{3}}/(\log d)^{\frac{1}{3}}\big)$ as $d\to\infty$.
\end{theorem}
\begin{proof}
See Appendix~\ref{app:randomunamb}.
\end{proof}
To explain the improvement, recall that Lemma~\ref{lem:gap} bounds the combined effect of all value pairs by their largest absolute correlation $\mu$. With random values, concentration controls the squared retrieval distances directly, and more sharply. Although the guarantee covers all $N!$ bindings, a query in a root block has only $O(r)$ nonzero interfering positions. The nonconstant part of its coefficient row therefore depends on only $O(r)$ assigned values. The lift adds a component common to every coefficient, which is unchanged by a permutation. Including all queries and candidate comparisons leaves at most $N^{O(r)}$ distinct vectors, whose norms are the retrieval distances, to control.

Concentration for independent sign coordinates preserves the squared norm of each such vector. A union bound over this smaller family can then keep every correct distance below every incorrect distance. To preserve a fixed positive gap between squared distances of order $r$, the proof uses relative error of order $\frac1r$. In dimension $m$, the exponent in Lemma~\ref{lem:sign-concentration} is then of order $\frac{m}{r^2}$, while the logarithm of the family size is $O(r\log N)$. This permits $r=\Theta\big((m/\log m)^{\frac13}\big)$ and hence $N=\Theta\big(m^{4/3}/(\log m)^{1/3}\big)$. The lift of Lemma~\ref{lem:cap-lift} then places the gap around any prescribed positive tolerance.

\begin{remark}[A freely chosen radius]\label{rem:existential-radius}
Suppose instead that the radius may be chosen after the keys and values, so that it may depend on the configuration, but a single choice must serve every query and every binding. Such a positive radius exists precisely when $E(K,V)<D(K,V)$, since any radius $\varepsilon$ with $E(K,V)\le\varepsilon<D(K,V)$ suffices. The resulting capacity is therefore
\[
 N_{\rm approx}^{\exists}(d_k,d_v)
 =\sup_{\varepsilon>0}N_{\rm approx}(d_k,d_v;\varepsilon)
 =\sup\{N:\exists K,V,\ E(K,V)<D(K,V)\}.
\]
Taking $\varepsilon=1$ in Theorems~\ref{thm:unamb} and~\ref{thm:random-unamb} shows that, in balanced dimension $d$, explicit configurations give $N_{\rm approx}^{\exists}(d)=\Omega(d^{\frac54})$ and random values give $N_{\rm approx}^{\exists}(d)\ge c\,d^{\frac43}/(\log d)^{\frac13}$ for an absolute $c>0$ and all sufficiently large $d$. In the explicit construction the lift is not even needed: the configuration in the proof of Theorem~\ref{thm:unamb} satisfies condition~(iv) of Proposition~\ref{prop:lifted-approx}, hence $(1-\rho)(1-\mu)>\mu(L^2-\mathcal E+2L)$, so the interval in Eq.~\eqref{eq:window} is non-empty and Lemma~\ref{lem:gap} gives $E(K,V)<D(K,V)$ directly. In the other direction, $N_{\rm approx}^{\exists}(d)\le N_{\rm ident}(d)\le\max\{83,3d^2\}$ by Section~\ref{sec:universal-linear-bound} and Theorem~\ref{thm:count}. Whether the freedom to choose the radius improves the achievable exponent remains open. In particular, the $\Omega(d^{\frac{3}{2}})$ identification construction of Theorem~\ref{thm:root} does not settle the question: it compares a target and a competitor on the same read, whereas a common radius would also have to separate the target on one read from the competitor on another.
\end{remark}

\section{Discussion and open questions}\label{sec:discussion}
Part~\ref{part:framework} established the universal limitation for linear reads; the constructions in Part~\ref{part:bounds} show what the Hebbian write can achieve within it. Exact reconstruction has capacity $d$ in balanced dimensions, while imposing only a positive bound on reconstruction error permits arbitrarily many associations once $d_k\ge3$ and $d_v\ge2$. For identification and approximate reconstruction, the superlinear lower bounds remain below the common $O(d^2)$ upper bound of Theorem~\ref{thm:count}. Table~\ref{tab:general-capacities} summarises the bounds for dimensions $d_k,d_v\ge2$, which need not be equal. To pass from balanced to general dimensions, write $d_*=\min\{d_k,d_v\}$. A construction in balanced dimension $d_*$ embeds into these spaces by adding zero coordinates, preserving unit norms, distinctness, and every retrieval distance. Thus the balanced constructions also give the lower bounds shown below; they need not be optimal for unequal dimensions.

By Remark~\ref{rem:unit-identification}, this upper bound also holds for output-normalised Hebbian identification. Approximate reconstruction under that read implies identification and hence obeys the same bound, without requiring reconstruction errors to be invariant under normalisation.

\par\medskip\noindent\begin{minipage}{\linewidth}
\begingroup\captionsetup{hypcap=false}
\centering
\captionof{table}{Permutation-independent capacity bounds for the unnormalised Hebbian read in general key and value dimensions.}\label{tab:general-capacities}
\setlength{\tabcolsep}{5pt}
\begin{tabular}{lllll}
\toprule
Retrieval criterion & Capacity & Lower bound & Upper bound & Proved in\\
\midrule
Exact reconstruction & $N_{\rm exact}(d_k,d_v)$ & $d_k$ & $d_k$ & Theorem~\ref{thm:content}\\
Identification & $N_{\rm ident}(d_k,d_v)$ & $\Omega(d_*^{3/2})$ & $O(d_kd_v)$ & Theorems~\ref{thm:root}, \ref{thm:count}\\
Approximate reconstruction (explicit) & $N_{\rm approx}(d_k,d_v;\varepsilon)$ & $\Omega(d_*^{5/4})$ & $O(d_kd_v)$ & Theorems~\ref{thm:unamb}, \ref{thm:count}\\
Approximate reconstruction (probabilistic) & $N_{\rm approx}(d_k,d_v;\varepsilon)$ & $\Omega(d_*^{4/3}/(\log d_*)^{1/3})$ & $O(d_kd_v)$ & Theorems~\ref{thm:random-unamb}, \ref{thm:count}\\
\bottomrule
\end{tabular}
\par\smallskip{\footnotesize The superlinear lower bounds hold as $d_*\to\infty$. The reconstruction lower bounds hold for every $\varepsilon>0$. The upper bound holds for any linear read (Theorem~\ref{thm:count}).\par}
\endgroup\medskip

Even in balanced dimensions, the bounds in this table leave open whether common-radius reconstruction and identification have different optimal exponents. \par\end{minipage}

The root-block construction gives an achievable size, not an upper bound on capacity. A separate limitation comes from the coherence-based sufficient test itself, regardless of which configurations are used. Indeed, on the diagonal, if $N\ge2d$, the Welch bound gives $\mu^2\ge(N-d)/(d(N-1))\ge1/(2d)$. The frame potential bound (Lemma~\ref{lem:L1}) and $|(G_K)_{ij}|\ge (G_K)_{ij}^2$ give $L\ge(N-d)/d$. Since $(1-\rho)(1-\mu)\le2$, condition~\eqref{eq:suffid} forces
\[
\frac{N-d}{d}\le L<\frac1\mu\le\sqrt{2d}.
\]
Thus this particular test can establish only $N=O(d^{\frac{3}{2}})$. Failure of the test does not imply retrieval failure: the exact score gap retains signs and correlations discarded by the coherence bound. The genuine $O(d^2)$ capacity upper bound comes instead from counting identification patterns in Theorem~\ref{thm:count}. Further necessary conditions and the limitations of a closest-pair approach are recorded in Appendix~\ref{thy:T8}.

\begin{remark}[See also Remark~\ref{rem:unit-norms}]\label{rem:unit-norms-why}
Multiplying every key by $c>0$ multiplies every read by $c^2$. This preserves identification, but it allows simplex keys with zero-mean values to reconstruct $d_k+1$ associations exactly (Section~\ref{sec:simplex-read}). Conversely, whatever the key norms, Lemma~\ref{lem:coefficient-rigidity} with $C=G_K$ gives $N-1\le\operatorname{rank}G_K\le d_k$, so no more than $d_k+1$ associations can be reconstructed exactly. Multiplying every value by $\lambda>0$ scales every distance by $\lambda$, so any configuration with $E(K,V)<D(K,V)$ meets every prescribed tolerance. Finally, with values of unequal norms, each comparison in the proof of Theorem~\ref{thm:count} becomes an affine rather than a linear inequality in the state, and the counting argument still applies.
\end{remark}

For identification and approximate reconstruction, it remains open whether the order $d_kd_v$ of our universal upper bound can be achieved, even when $d_k=d_v$. It is also open how additional requirements, such as a prescribed minimum score gap, affect the capacity. Appendix~\ref{sec:sparse} treats exact reconstruction with sparse states and multiple attention heads.

Another direction is to investigate reconstruction capacity under alternative read rules. In particular, the exact and approximate reconstruction capacities of output-normalised Hebbian attention remain unknown. The simplex construction in Section~\ref{sec:simplex-read} shows that exact reconstruction of $d_k+1$ associations is possible when $d_k,d_v\geq 2$, but it is unclear whether more associations are possible. Although output normalisation preserves identification, as observed in Remark~\ref{rem:unit-identification}, it can change reconstruction capacity, so our identification results do not resolve these questions.

\bibliography{references}
\bibliographystyle{plainnat}
\clearpage
\appendix
\part*{Appendices}
\phantomsection\addcontentsline{toc}{part}{Appendices}
Appendices~\ref{app:proofs}--\ref{app:randomunamb} contain proofs and supporting results for the main text, in the order in which they are used in the main text. Appendices~\ref{app:intermediate}--\ref{app:context} contain further results, on which the main text does not rely, as well as a review of related work.

\par\medskip\noindent\begin{minipage}{\linewidth}
\captionsetup{hypcap=false}
\captionof{table}{Contents of the appendices.}\label{tab:appendices}
\small
\setlength{\tabcolsep}{4pt}
\renewcommand{\arraystretch}{1.15}
\begin{tabular}{@{}>{\raggedright\arraybackslash}p{.05\linewidth}>{\raggedright\arraybackslash}p{.30\linewidth}>{\raggedright\arraybackslash}p{.61\linewidth}@{}}
\toprule
& Contents & Description\\
\midrule
\multicolumn{3}{@{}l}{\emph{Proofs and supporting results for the main text}}\\
\ref{app:proofs} & Two lemmas for Part~\ref{part:framework} & An exact formula for the score gap (\S\ref{sec:suff-ident}); a lower bound on row energies (\S\ref{sec:uniform-gap}, \S\ref{sec:discussion})\\
\ref{app:root} & Mutually unbiased bases & Construction of the bases in Lemma~\ref{lem:value-bases} (\S\ref{sec:mub})\\
\ref{thy:T3} & The least-squares read & Exact reconstruction at $N=d_k+1$ and identification lower bounds for this read (\S\ref{sec:ls-memory})\\
\ref{app:cross} & Cross-polytope keys & Values with which cross-polytope keys identify $2d$ associations (\S\ref{sec:ident})\\
\ref{app:randomunamb} & Random sign values & Proof of Theorem~\ref{thm:random-unamb} (\S\ref{sec:random-reconstruction})\\
\midrule
\multicolumn{3}{@{}l}{\emph{Further results}}\\
\ref{app:intermediate} & Other superlinear constructions & Identification with polygon and higher-dimensional blocks (\S\ref{sec:root-identification})\\
\ref{app:further-ident} & Open questions on identification & Small dimensions, a minimum score gap, and obstacles to a sharper upper bound\\
\ref{app:tolerance} & Reconstruction within a tolerance & Relaxed version of approximate reconstruction (\S\ref{sec:content})\\
\ref{sec:sparse} & Sparse states and multiple heads & Whether sparsity or several heads can increase the exact reconstruction capacity\\
\ref{app:context} & Related work & Comparison with other capacity analyses\\
\bottomrule
\end{tabular}
\end{minipage}
\par\medskip

\section{Proofs for Part I}
\label{app:proofs}
This appendix contains two results used in Part~\ref{part:framework}: an exact computation of the score gap, mentioned in Section~\ref{sec:suff-ident}, and the frame potential bound, used in Sections~\ref{sec:uniform-gap} and~\ref{sec:discussion} and in Appendices~\ref{app:cross} and~\ref{app:tolerance}.
% T1: the rearrangement oracle
\subsection{The worst binding is an anti-sorted pairing}
\label{thy:T1}

We use the notation of Section~\ref{sec:criteria}, and show how to compute the score gap $\graw(K,V)$ of a given configuration without examining all $N!$ bindings. Fix a binding $\pi$, a query $i$ with target $a=\pi(i)$, and a competitor $b\ne a$. By Eq.~\eqref{eq:read}, the score difference of Lemma~\ref{lem:suff} is
\begin{equation}
\Delta_\pi(i,b)=y_i^\top(v_a-v_b)=1-(G_V)_{ab}+\sum_{j\ne i}(G_K)_{ij}\,\delta_{\pi(j)},
\qquad\text{where }\delta_x=(G_V)_{xa}-(G_V)_{xb}.
\label{eq:score-difference}
\end{equation}
By definition, $\graw(K,V)$ is the minimum of $\Delta_\pi(i,b)$ over all bindings $\pi$, queries $i$ and competitors $b\ne\pi(i)$.

For fixed $i$, $a$ and $b$, binding a value $v_x$, $x\ne a$, to a key $k_j$, $j\ne i$, contributes the product $(G_K)_{ij}\delta_x$. The first factor is the weight of $k_j$ in the read, and the second is the advantage that $v_x$ gives the target over the competitor. The sum is therefore smallest when the largest weights meet the smallest advantages. This is the rearrangement inequality \citep[Thm.~368]{hardy1952inequalities}, which we prove in the form needed.

\begin{lemma}[Rearrangement inequality]
\label{lem:rearr}
Let $w_1\ge\dots\ge w_n$ and $\delta_1\le\dots\le\delta_n$ be real numbers. Then $\sum_tw_t\delta_{\sigma(t)}\ge\sum_tw_t\delta_t$ for every $\sigma\in S_n$.
\end{lemma}
\begin{proof}
If $\sigma$ is not the identity, then $\sigma(s)>\sigma(s+1)$ for some $s$. Exchanging the values of $\sigma$ at $s$ and $s+1$ changes the sum by $(w_s-w_{s+1})(\delta_{\sigma(s+1)}-\delta_{\sigma(s)})\le0$, and reduces the number of pairs $s<t$ with $\sigma(s)>\sigma(t)$ by exactly one. After finitely many such exchanges we reach the identity, and the sum has not increased.
\end{proof}

\begin{theorem}[Rearrangement oracle]
\label{thm:rearr}
Fix a query $i$, a target $a$ and a competitor $b\ne a$. Let $w_{(1)}\ge\dots\ge w_{(N-1)}$ be the entries $(G_K)_{ij}$, $j\ne i$, in decreasing order, and let $\delta^{(1)}\le\dots\le\delta^{(N-1)}$ be the advantages $\delta_x$, $x\ne a$, in increasing order. Then
\[
\min_{\pi:\,\pi(i)=a}\Delta_\pi(i,b)=1-(G_V)_{ab}+\sum_{t=1}^{N-1}w_{(t)}\delta^{(t)},
\]
and the minimum is attained by binding the value with the $t$-th smallest advantage to the key with the $t$-th largest weight. Consequently, $\graw(K,V)$ is the minimum of the right-hand side over the $N^2(N-1)$ triples $(i,a,b)$, and can be computed in $O(N^4)$ operations. If the right-hand side is nonpositive for some triple, the sorting rule gives an explicit binding for which identification fails.
\end{theorem}
\begin{proof}
For bindings with $\pi(i)=a$, the restriction of $\pi$ to $\{j:j\ne i\}$ ranges over all bijections onto $\{x:x\ne a\}$. By Eq.~\eqref{eq:score-difference}, the first claim is therefore Lemma~\ref{lem:rearr}, applied to the weights and advantages listed in the stated orders. For the operation count, sort each row of $G_K$ once and the advantages once for each pair $(a,b)$; each triple then costs one sum of $N-1$ products.
\end{proof}

\begin{remark}[Variants]\label{rem:oracle-variants}\hfill\par
(i) Theorem~\ref{thm:rearr} holds for any read $y_i=\sum_jC_{ij}v_{\pi(j)}$ whose coefficient matrix $C$ does not depend on the binding, with $(G_K)_{ij}$ replaced by $C_{ij}$ and the first term by $C_{ii}(1-(G_V)_{ab})$. The matrix $C$ need not be symmetric. For the least-squares read of Appendix~\ref{thy:T3}, $C$ is the projector $\Pi$. By Remark~\ref{rem:unit-identification}, the oracle also decides identification for the output-normalised read.

(ii) For a block (sparse or multi-head) read, the read restricted to the $h$-th value block is $\sum_j(G_K^{(h)})_{ij}v^{(h)}_{\pi(j)}$. Binding $v_x$ to $k_j$ then contributes $\sum_h(G_K^{(h)})_{ij}\big((G_V^{(h)})_{xa}-(G_V^{(h)})_{xb}\big)$, which is not a product of a key term and a value term, so Lemma~\ref{lem:rearr} does not apply. The minimum over bindings is instead a linear assignment problem, which the Hungarian algorithm solves in $O(N^3)$ operations per triple.

(iii) For cross-polytope keys, suppose that the antipode of $k_i$ is stored. Its only nonzero weight is $-1$, which meets the largest advantage, so the theorem gives the minimum $\min_{c\ne a}(v_a-v_b)^\top(v_a-v_c)$. This is the acute-angle condition of Section~\ref{sec:ident}. If the antipode is not stored, then $y_i=v_a$ and the score difference is $1-(G_V)_{ab}>0$.
\end{remark}

\subsection{The frame potential bound}
\label{app:frame-potential}
A \emph{unit-norm tight frame} \citep{benedetto2003frames} is a set of unit keys with $K^\top K=\sum_ik_ik_i^\top=\frac N{d_k}I$. For every $N\ge d_k\ge2$ there is one consisting of $N$ distinct vectors, for instance an orthonormal basis when $N=d_k$ and a harmonic frame when $N>d_k$. The simplest harmonic frame is the regular polygon $P_N$ of Example~\ref{ex:polygon-capacity}, for $d_k=2$: by Eq.~\eqref{eq:polygon-identities-example}, $\sum_jx_jx_j^\top=\frac N2I_2$. Its Gram matrix, with entries $\langle x_i,x_j\rangle=\cos\frac{2\pi(i-j)}{N}$, is \emph{circulant}: each row is the previous row shifted cyclically by one place, reflecting the fact that every vertex sees the same pattern of inner products. Equiangular tight frames, in which all $|(G_K)_{ij}|$ with $i\ne j$ are moreover equal, exist only for special values of $N$ and are not needed here.

\begin{lemma}[Frame potential bound]
\label{lem:L1}
For $N$ unit keys in $\mathbb R^{d_k}$,
\[
\sum_{i\ne j}(G_K)_{ij}^2\ \ge\ \frac{N(N-d_k)}{d_k},
\qquad\text{and hence}\qquad
\max_i\mathcal E_i\ \ge\ \frac{N-d_k}{d_k},
\]
with equality in the first inequality if and only if the keys form a unit-norm tight frame.
\end{lemma}
\begin{proof}
The eigenvalues $\lambda_1,\dots,\lambda_{d_k}$ of $K^\top K$ sum to $\operatorname{tr}K^\top K=N$. By the Cauchy--Schwarz inequality,
\[
\sum_{i,j}(G_K)_{ij}^2=\operatorname{tr}(G_K^2)=\operatorname{tr}\big((K^\top K)^2\big)=\sum_t\lambda_t^2\ \ge\ \frac{N^2}{d_k},
\]
with equality if and only if all $\lambda_t$ are equal, that is, $K^\top K=\frac N{d_k}I$. Subtracting the $N$ diagonal entries gives the first inequality, and for the second, the largest of the $N$ row energies is at least their average.
\end{proof}

\section{Mutually unbiased bases}
\label{app:root}
This appendix proves Lemma~\ref{lem:value-bases}, which supplies the mutually unbiased bases of Section~\ref{sec:mub}. Let $s$ be a positive integer and $q=2^s$, let $\mathbb F_q$ be the field with $q$ elements, and let $\operatorname{Tr}(z)=z+z^2+\cdots+z^{2^{s-1}}\in\mathbb F_2$ be its \emph{trace}. Label the $m=q^2$ real coordinates by pairs $(x_1,x_2)\in\mathbb F_q^2$, and for $\lambda,\xi,\eta\in\mathbb F_q$ define
\[
v_{\lambda;\xi,\eta}(x_1,x_2)=\frac1q(-1)^{\operatorname{Tr}(\lambda x_1x_2+\xi x_1+\eta x_2)} .
\]
Every such vector has $m$ coordinates of absolute value $\frac1q$, and hence unit length. We show that for each fixed $\lambda$ the $m$ vectors with $\xi,\eta\in\mathbb F_q$ form an orthonormal basis, and that different values of $\lambda$ give mutually unbiased bases.

To compute the inner products, write $\chi(z)=(-1)^{\operatorname{Tr}(z)}$. Since squaring is additive in characteristic two, the trace is additive, so $\chi(z+w)=\chi(z)\chi(w)$. The trace is not identically zero, since its defining polynomial is nonzero of degree $2^{s-1}<q$. Hence, for $t\ne0$, the sum $\sum_{z\in\mathbb F_q}\chi(tz)$ changes sign under the translation $z\mapsto z+w$ for any $w$ with $\chi(tw)=-1$, so it vanishes; for $t=0$ it equals $q$.

For equal $\lambda$, multiplicativity of $\chi$ and $2\lambda x_1x_2=0$ give
\[
\langle v_{\lambda;\xi,\eta},v_{\lambda;\xi',\eta'}\rangle
=q^{-2}\sum_{x_1,x_2}\chi\bigl((\xi+\xi')x_1+(\eta+\eta')x_2\bigr),
\]
which is one if $(\xi,\eta)=(\xi',\eta')$ and zero otherwise. For $\lambda\ne\lambda'$, put $\Lambda=\lambda+\lambda'\ne0$, $\Xi=\xi+\xi'$ and $\Psi=\eta+\eta'$. Summing first over $x_2$ leaves only the term $x_1=\Psi/\Lambda$, giving
\[
\langle v_{\lambda;\xi,\eta},v_{\lambda';\xi',\eta'}\rangle
=q^{-2}\sum_{x_1,x_2}\chi(\Lambda x_1x_2+\Xi x_1+\Psi x_2)
=q^{-1}\chi(\Xi\Psi/\Lambda).
\]
Thus different bases have pairwise inner products of absolute value $\frac1q=\frac1{\sqrt m}$, so the $q$ bases are mutually unbiased, and vectors in different bases are distinct.

Finally, to compare the sums of the bases, let $e_0$ be the coordinate vector at $(x_1,x_2)=(0,0)$; every vector has coordinate $\frac1q$ there. Summing a fixed basis over $\xi,\eta$ gives, by the character-sum identity in each variable, $q$ at $(0,0)$ and zero elsewhere, that is $qe_0$. Thus all $q$ bases have the same sum.

% T3: the least-squares (delta-rule) read
\section{The least-squares read}
\label{thy:T3}

This appendix supports Section~\ref{sec:ls-memory}. It describes the least-squares read, characterises exact least-squares reconstruction at $N=d_k+1$, and records its identification lower bounds.

Let $V_\pi\in\mathbb R^{N\times d_v}$ be the matrix whose $j$-th row is $v_{\pi(j)}^\top$, so that the Hebbian state is $W_\pi=V_\pi^\top K$. The \emph{least-squares} memory instead stores a matrix $W$ minimising $\|WK^\top-V_\pi^\top\|_F$; this is the state to which the delta rule converges. One minimiser is $W=V_\pi^\top(K^+)^\top$, where $K^+$ is the pseudoinverse of $K$, and all minimisers agree on the span of the keys. The reads at the keys are therefore the rows of
\[
KW^\top=\Pi V_\pi,\qquad\Pi=KK^+,
\]
that is, the \emph{least-squares read} is $y_i=\sum_j\Pi_{ij}v_{\pi(j)}$. Here $\Pi$ is the orthogonal projector of $\mathbb R^N$ onto the column space of $K$, so $\Pi^2=\Pi=\Pi^\top$ and $\operatorname{tr}\Pi=\operatorname{rank}K\le d_k$. Like the Hebbian read, the least-squares read is linear in the values with a coefficient matrix that does not depend on the binding, so Theorem~\ref{thm:rearr} applies to it with $G_K$ replaced by $\Pi$ (Remark~\ref{rem:oracle-variants}). If the keys are linearly independent, then $\Pi=I$ and every read is exact. These statements concern the converged state: after a single pass of the online delta rule, the coefficients can depend on the order in which non-orthogonal keys were written.

\begin{remark}[Exact least-squares reconstruction]\label{rem:ls-exact}
By Theorem~\ref{thm:ls-exact}, the least-squares read reconstructs at most $d_k+1$ associations exactly under every binding. When $N=d_k+1$, it does so if and only if the keys span $\mathbb R^{d_k}$ and sum to zero, and the values sum to zero. Indeed, since $\operatorname{rank}\Pi<N$, Lemma~\ref{lem:coefficient-rigidity} gives $\sum_bv_b=0$ and $\Pi=I+t\mathbf1^\top$. Symmetry of $\Pi$ makes $t$ a multiple of $\mathbf1$, and the only projector of the form $I+sJ$ with rank less than $N$ is $I-\frac1NJ$. Thus the column space of $K$ is $\mathbf1^\perp$, which is the stated condition on the keys. Conversely, these conditions give $y_i=v_{\pi(i)}-\frac1N\sum_bv_b=v_{\pi(i)}$.
\end{remark}

\paragraph{Identification.} Write $N^{\rm LS}_{\rm ident}(d_k,d_v)$ for the identification capacity of the least-squares read. The lower bounds of Theorem~\ref{thm:lb} hold for it as well: for $d_k,d_v\ge2$,
\[
N^{\rm LS}_{\rm ident}(d_k,d_v)\ \ge\ \max\big(d_k+1,\ d_v+1,\ \min(2d_k,\Asph(d_v))\big).
\]
Indeed, each construction in the proof of Theorem~\ref{thm:lb} has a simple projector. For keys among $\pm e_1,\dots,\pm e_{d_k}$, $\Pi$ equals $\frac12G_K$ on each stored antipodal pair and has $\Pi_{ii}=1$ for a key whose antipode is not stored, so every score difference is a positive multiple of the Hebbian one. For simplex keys, $\Pi=I-\frac1NJ$, so with zero-mean values every read is exact. For the branch $N=d_v+1$, take the keys to be a regular $N$-gon in a plane of $\mathbb R^{d_k}$. Then $\Pi=\frac2NG_K$ by Lemma~\ref{lem:polygon-identities}, so $\Pi_{ii}>\Pi_{ij}$ for $j\ne i$, and with regular simplex values the score difference against the value bound to $k_j$ is $(1+\frac1{d_v})(\Pi_{ii}-\Pi_{ij})>0$.

\section{Identification with cross-polytope keys}
\label{app:cross}
This appendix proves the two statements about cross-polytope keys in Section~\ref{sec:ident}: that they identify $2d$ associations for every $d\ge5$ (Appendix~\ref{thy:T2}), and that $2d$ is the largest possible count when each key has at most one interfering neighbour (Appendix~\ref{app:one-neighbour}). Recall that, for cross-polytope keys, the read at a query whose antipode is stored is $y_i=v_a-v_c$, where $v_a$ is the target and $v_c$ the value on the antipodal key. The target beats a competitor $v_b$ exactly when the triangle with vertices $v_a,v_b,v_c$ is acute at $v_a$.
% T2: identification lower bound as a theorem; corrected acute-set constants
\subsection{Spherical acute sets}
\label{thy:T2}

Recall from Section~\ref{sec:ident} that a spherical acute set is a set of unit vectors in which every triangle is acute, and that $\Asph(d)$ is the largest size of such a set in $\mathbb R^d$. Removing the condition of unit norm gives the following classical notion.

\begin{definition}[Acute sets]\label{def:acute-sets}
A finite set $S\subset\mathbb R^n$ is an \emph{acute set} if $(s-t)^\top(s-u)>0$ for all distinct $s,t,u\in S$. Let $f(n)$ be the largest size of an acute set in $\mathbb R^n$.
\end{definition}
Every spherical acute set is an acute set, so $\Asph(d)\le f(d)$. By a theorem of \citet{danzer1962}, a set in $\mathbb R^d$ with no obtuse angle has at most $2^d$ points, with equality only for the vertices of a box, which have right angles. Hence $f(d)\le2^d-1$ for $d\ge2$.

A finite acute set remains acute when shrunk and lifted onto a sufficiently small patch of a sphere, since locally the lift changes every chord by almost the same scaled isometry.
\begin{lemma}[Lifting]
\label{thy:lem:lift}\label{lem:lift}
Let $S\subset\mathbb R^{d-1}$ be an acute set and let $\phi\colon\mathbb R^{d-1}\to\mathbb R^d$ be any
$C^2$ map into the unit sphere whose differential at $0$ is $\lambda$ times a linear isometry
($\lambda>0$). Then for all sufficiently small $\delta>0$ the set $\phi(\delta S)$ is a spherical acute
set of size $|S|$. In particular this holds for
(i) the vertical lift $\phi(q)=(q,1)/\|(q,1)\|$ and
(ii) the inverse stereographic projection $\phi(q)=(2q,\|q\|^2-1)/(\|q\|^2+1)$, which maps
$\mathbb Q^{d-1}$ into $\mathbb Q^d$.
\end{lemma}
\begin{proof}
Write $T=d\phi_0$. Taylor's theorem gives $\phi(\delta s)-\phi(\delta t)=\delta T(s-t)+O(\delta^2)$
uniformly over the finitely many pairs. Hence
\[
\big(\phi(\delta s)-\phi(\delta t)\big)^\top\big(\phi(\delta s)-\phi(\delta u)\big)
=\delta^2\lambda^2(s-t)^\top(s-u)+O(\delta^3).
\]
Each of the finitely many quantities $(s-t)^\top(s-u)$ is strictly positive, so for $\delta$ below
some $\delta_0(S,\phi)$ every lifted inner product is positive. The points $\phi(\delta s)$ are
distinct for small $\delta$ since $T$ is injective. For (i), $d\phi_0=(I,0)$ and $\lambda=1$. For (ii),
$d\phi_0=(2I,0)$ and $\lambda=2$, and $\phi(q)$ has unit norm and rational coordinates when
$q$ is rational.
\end{proof}

\begin{theorem}[Gerencs\'er--Harangi]
\label{thm:GH}
For every $n\ge1$ there is an acute set of size $2^{n-1}+1$ in $\mathbb R^n$.
\end{theorem}
To construct such a set, \citet{gerencser2019acute} start from the vertices of $\{0,1\}^{n-1}\times\{0\}$, move each a little towards the centre of the cube and a little along the last coordinate, with decreasing magnitudes (their Lemma~3 and Proposition~4), and add the apex $(\frac12,\dots,\frac12,c)$ with $c>\sqrt{n-1}/2$. Together with the upper bound above, $2^{n-1}+1\le f(n)\le2^n-1$ for $n\ge2$, so the exponential growth rate of acute sets is exactly $2$.

\begin{corollary}
\label{cor:asph}
$\Asph(d)\ \ge\ 2^{d-2}+1$ for every $d\ge2$.
\end{corollary}
\begin{proof}
Lift the set of Theorem~\ref{thm:GH} in $\mathbb R^{d-1}$ by Lemma~\ref{thy:lem:lift}.
\end{proof}

\begin{theorem}[Identification lower bound]
\label{thm:T2}\label{thm:lb}
For all $d_k,d_v\ge2$,
\begin{align*}
\Nmax(d_k,d_v)\ &\ge\ \max\Big(d_k+1,\ d_v+1,\ \min\big(2d_k,\ \Asph(d_v)\big)\Big)\\
&\ge\ \max\Big(d_k+1,\ d_v+1,\ \min\big(2d_k,\ 2^{d_v-2}+1\big)\Big).
\end{align*}
\end{theorem}
\begin{proof}
\emph{Cross-polytope keys.} Take $N=\min(2d_k,\Asph(d_v))$ keys among $\pm e_1,\dots,\pm e_{d_k}$ and $N$ values
forming a spherical acute set. Fix a binding and a query $k_i$ with target $v_a$. If the antipode of $k_i$ is stored and carries $v_c$, then $y_i=v_a-v_c$, and by Eq.~\eqref{eq:acute} the score difference against a competitor $v_b$ is $(v_a-v_b)^\top(v_a-v_c)$. This is $\|v_a-v_c\|^2>0$ if $b=c$, and positive otherwise because $v_a,v_b,v_c$ are distinct points of an acute set. If the antipode is not stored, then $y_i=v_a$ and the score difference is $1-(G_V)_{ab}>0$.

\emph{Simplex keys.} For $N=d_k+1$, simplex keys with zero-mean values give $y_i=(1+\frac1{d_k})v_{\pi(i)}$ (Section~\ref{sec:simplex-read}), and such values exist in every $d_v\ge2$.

\emph{Simplex values.} Take $N=d_v+1$ values forming a centred regular simplex, so $(G_V)_{xy}=-\frac1{d_v}$ for $x\ne y$, and any $N$ distinct unit keys, which exist since $d_k\ge2$. For a competitor $v_b$ bound to $k_j$, every advantage $\delta_x$ with $x\ne b$ in Eq.~\eqref{eq:score-difference} vanishes, and the score difference is
$(1+\frac1{d_v})(1-(G_K)_{ij})>0$.

The second inequality is Corollary~\ref{cor:asph}.
\end{proof}

\begin{corollary}
\label{cor:diag}
$\Nmax(d_k,d_v)\ge 2d_k$ whenever $d_v\ge\lceil\log_2(2d_k-1)\rceil+2$. On the diagonal,
$\Nmax(d)\ge2d$ for every $d\ge5$.
\end{corollary}
\begin{proof}
The cross-polytope branch of Theorem~\ref{thm:lb} applies as soon as there are $2d_k$ acute unit values. Corollary~\ref{cor:asph} supplies them when $2^{d_v-2}+1\ge2d_k$, which includes every diagonal case $d\ge6$.

For the remaining case $d=5$, we give a rational configuration of twelve acute unit vectors, any ten of which suffice. The following coordinates specify the points by stereographic projection. For a row $(p,s)$, with $p\in\mathbb Z^4$ and $s\in\{-1,1\}$, set $m=56$ and
\[
 v(p,s)=\frac{(2mp,\ s(m^2-\|p\|^2))}{m^2+\|p\|^2}.
\]
The identity $4m^2\|p\|^2+(m^2-\|p\|^2)^2=(m^2+\|p\|^2)^2$ gives unit norm. Each half of the array lists six rows.
\[
\begin{array}{rrrr|r@{\qquad\qquad}rrrr|r}
\multicolumn{4}{c|}{p}&s&\multicolumn{4}{c|}{p}&s\\\hline
-2&-14&-5&20&-1 &24&-1&3&-11&1\\
11&0&-28&18&1 &-12&19&-2&-2&-1\\
1&-39&16&-9&1 &-43&-6&-9&-11&1\\
9&-20&-20&-18&-1 &-18&-12&-1&24&1\\
20&0&24&-3&-1 &-10&17&25&-10&1\\
-7&17&-33&-17&1 &12&39&11&31&1
\end{array}
\]
To check acuteness, write $G_{ij}=v_i^\top v_j$. Substitution gives
\[
 \min_i\ \min_{\substack{j<k\\j,k\ne i}}
 \bigl(1-G_{ij}-G_{ik}+G_{jk}\bigr)
 =\frac{4039168}{6440174835}>0 .
\]
The quantity in parentheses is the inner product of the two chords meeting at $v_i$, so every triangle is acute.
\end{proof}

\begin{figure}[htbp]
\centering
\begin{tikzpicture}[font=\small]
  \begin{scope}[xshift=-2.55cm]
    \coordinate (A) at (-1.30,0); \coordinate (B) at (1.30,0);
    \coordinate (C) at (0,1.80); \coordinate (D) at (0,-.67);
    \foreach \x in {-1.30,1.30} \draw[gray!65,densely dotted] (\x,-.82)--(\x,1.9);
    \draw[gray!80] (A)--(C)--(B)--(D)--cycle (C)--(D);
    \draw[blue!65!black,dashed] (A)--(B);
    \foreach \p in {C,D} \fill (\p) circle (2pt);
    \fill[blue!65!black] (A) circle (2.3pt) node[left] {$A$};
    \fill[blue!65!black] (B) circle (2.3pt) node[right] {$B$};
    \node at (0,-1.17) {Regular tetrahedron in $\mathbb R^3$};
  \end{scope}
  \begin{scope}[shift={(1.25,.47)},scale=2.75]
    \foreach \x in {0,1} \draw[gray!65,densely dotted] (\x,-.47)--(\x,.52);
    \draw[blue!65!black,dashed] (0,0)--(1,0);
    % Orthogonal projection onto the chord and the component of e_5 perpendicular to it.
    \foreach \x/\y in {.5306/-.3978,.6145/.2725,.5102/-.2621,.1351/-.0098,
      .4591/.4243,.6715/-.3418,.3198/.0471,.1864/.1616,.6648/.4517,.4882/.065}
      \fill (\x,\y) circle (.73pt);
    \fill[blue!65!black] (0,0) circle (.84pt) node[left] {$A$};
    \fill[blue!65!black] (1,0) circle (.84pt) node[right] {$B$};
    \node at (.5,-.596) {Twelve-point set in $\mathbb R^5$};
  \end{scope}
\end{tikzpicture}
\caption{The open slab perpendicular to a chord $AB$ is bounded by the dotted planes, seen edge-on. In a regular tetrahedron the two remaining vertices both project to the midpoint of every edge. On the right, $A$ and $B$ are the second and fifth points in the left half of the coordinate array above. The view preserves position along $AB$, so one can see that the other ten points lie strictly inside this slab. The proof checks all $\binom{12}{2}=66$ choices of chord.}
\label{fig:acute-slab}
\end{figure}
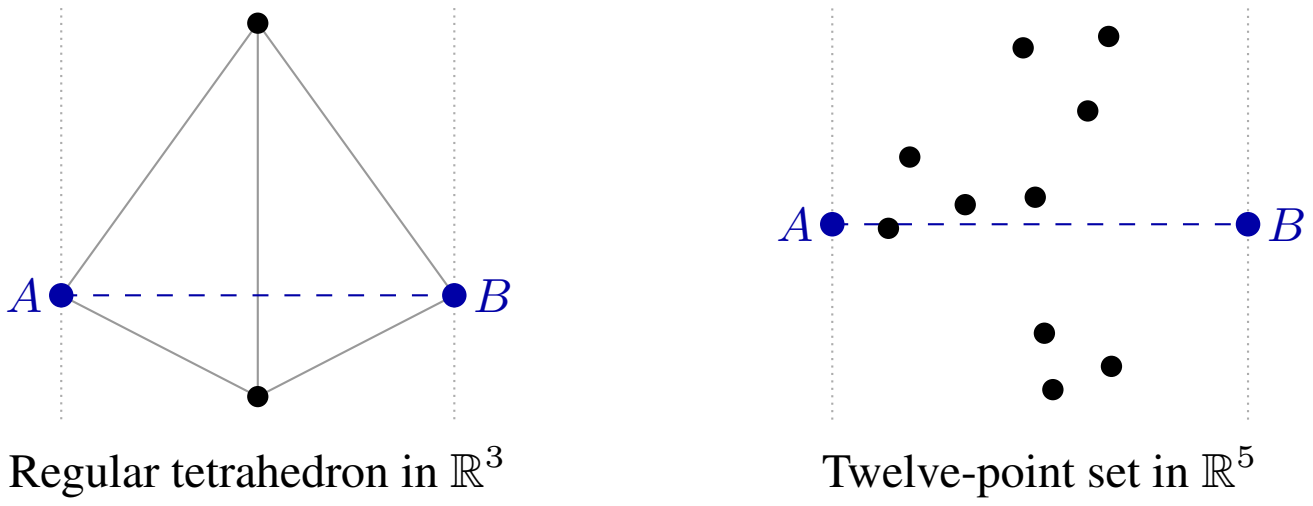

There is also a geometric way to read the chord inequalities. Fix two points $A,B$ and project a third point $C$ onto the line $AB$. The angles at $A$ and $B$ in this triangle are both acute precisely when the projection falls strictly between $A$ and $B$. Thus a set is acute if and only if this condition holds for every pair of endpoints and every remaining point. Figure~\ref{fig:acute-slab} shows one such pair in each of two spherical acute sets.

\subsection{At most one interfering neighbour}
\label{app:one-neighbour}
\begin{lemma}[Bounded row energy]
\label{lem:L2}
If every row energy satisfies $\mathcal E_i\le \mathcal E$, then $N\le(\mathcal E+1)d_k$. In particular, if every row of $G_K$ has at most $r$ nonzero off-diagonal entries, then $N\le(r+1)d_k$. The case $r=1$ is attained by the cross-polytope, with $N=2d_k$.
\end{lemma}
\begin{proof}
By Lemma~\ref{lem:L1}, $(N-d_k)/d_k\le\max_i\mathcal E_i\le \mathcal E$. For the second statement, unit keys give $|(G_K)_{ij}|\le1$, so $\mathcal E_i\le r$.
\end{proof}

\paragraph{Sharpness of the row energy bound.} The inequality in Lemma~\ref{lem:L2} can be attained by identifying configurations with more than $2d$ keys, so the hypothesis of at most one interfering neighbour is essential to the bound $2d$. To see this, take $d_k=d_v=d$ even and place a regular pentagon in each of $\frac d2$ orthogonal key planes. Each query sees only the other four keys of its pentagon. Its row energy is $\sum_{j=1}^4\cos^2\left(\frac{2\pi j}{5}\right)=\frac{3}{2}$, and the $\frac{5d}2$ keys attain equality in Lemma~\ref{lem:L2}. For identification, note that $\rho=\cos\left(\frac{2\pi}{5}\right)$ and $L=\sqrt5$ do not depend on $d$. Lemma~\ref{lem:signvalues} supplies $\frac{5d}2$ values with coherence tending to zero, so Lemma~\ref{lem:suff} applies for all sufficiently large even $d$.

\section{Random values for approximate reconstruction}\label{app:randomunamb}
We prove Theorem~\ref{thm:random-unamb} by replacing the mutually unbiased bases in the proof of Theorem~\ref{thm:unamb} with random sign vectors. For orthonormal values, Lemma~\ref{lem:cap-lift} separates correct from incorrect distances exactly, at the cost of one value dimension per association. A random sign matrix maps these values to fewer dimensions while approximately preserving the polynomially many squared distances involved, simultaneously for every binding.

\begin{proof}[Proof of Theorem~\ref{thm:random-unamb}]
Let $m=d-1$ and $r=\lfloor(m/\log m)^{1/3}/256\rfloor$, and take $d$ large enough that $r\ge3$. Placing copies of the root block $R_r$ (Definition~\ref{def:root-block}) in $\lfloor m/(r-1)\rfloor$ mutually orthogonal $(r-1)$-dimensional subspaces of $\mathbb R^m$ gives
\[
 N=r(r-1)\Big\lfloor\frac{m}{r-1}\Big\rfloor\ \ge\ r(m-r)
\]
distinct unit keys $k_1,\ldots,k_N$ with $\sum_ik_i=0$. By Proposition~\ref{prop:root-parameters}, $\rho=\frac12$, $\mathcal E_i=r-1$, and each row of $G_K$ has $4r-6$ nonzero entries. Put $g=1-\frac1N$.

\emph{Distances in coefficient space.} We first compute the relevant distances for orthonormal values, which the random matrix will then compress. To do this, take the orthonormal values $e_1,\ldots,e_N\in\mathbb R^N$, with mean $\bar e=\frac1N\mathbf1$. For a binding $\pi$, a query $i$ with target $a=\pi(i)$, and a candidate $b$, the read is $z=\sum_j(G_K)_{ij}e_{\pi(j)}$, whose coordinates $z_{\pi(j)}=(G_K)_{ij}$ are the entries of row $i$ of $G_K$. The vector $\bar v+g\,y_i-v_b$ of Eq.~\eqref{eq:capdistance} is $x=\bar e+g\,z-e_b$. The Gram matrix $I$ of these values has row sums one, and $\|z\|^2=1+\mathcal E_i=r$, so Lemma~\ref{lem:cap-lift} gives
\[
 \|x\|^2=\|g\,z-e_b\|^2-\frac1N=g^2r+g(1-2z_b).
\]
Here $z_a=1$, while $z_b\le\rho=\frac12$ for $b\ne a$. Thus every correct vector has $\|x\|^2=g^2r-g$, and every incorrect one has $\|x\|^2\ge g^2r$.

\emph{One draw for every binding.} Let $F$ be a random $m\times N$ sign matrix (Definition~\ref{def:sign-matrix}), and take as base values its columns $w_b=Fe_b$, which are unit vectors. By linearity, the vector of Eq.~\eqref{eq:capdistance} for these values is $Fx$. Since $\bar e$ does not depend on $\pi$, the vector $x$ is determined by $i$, $b$ and the labels $\pi(j)$ of the $4r-6$ keys with $(G_K)_{ij}\ne0$, so at most $N^{4r-4}$ vectors $x$ arise. For each such $x$ and $0<t<1$, Lemma~\ref{lem:sign-concentration} bounds the probability that $\big|\|Fx\|^2-\|x\|^2\big|>t\|x\|^2$ by $2e^{-mt^2/12}$. Take $t=\frac{1}{16r}$. Since $N\le rm\le m^2$, a union bound shows that $\big|\|Fx\|^2-\|x\|^2\big|>t\|x\|^2$ for some $x$ with probability at most
\[
 2N^{4r-4}\exp\Big(-\frac{m}{3072\,r^2}\Big)\le2\exp\Big(8r\log m-\frac{m}{3072\,r^2}\Big),
\]
which is less than one, because the choice of $r$ gives $m\ge256^3r^3\log m$ and hence $m/(3072r^2)\ge5461\,r\log m$. Fix a draw for which $\big|\|Fx\|^2-\|x\|^2\big|\le t\|x\|^2$ for every $x$, and put $T=(1+t)(g^2r-g)$. Then every correct vector has $\|Fx\|^2\le T$, and every incorrect one has $\|Fx\|^2\ge(1-t)g^2r$, which exceeds $T$ by $(1+t)g-2tg^2r\ge g(1-2tr)=\frac{7g}{8}>0$. In particular the $w_b$ are distinct, since $w_b=w_{b'}$ would give equal vectors $Fx$ for the candidates $b$ and $b'$ on a read with target $b$.

\emph{Calibrating the lift.} The keys $k_i$ and values $w_b$ now satisfy the last part of Lemma~\ref{lem:cap-lift} with threshold $T$. Since $T\ge r/4-1$ tends to infinity with $d$, we have $\varepsilon\le\sqrt T$ for all sufficiently large $d$, and $\tau=\varepsilon/\sqrt T$ gives $E(\tilde K,\tilde V)\le\varepsilon<D(\tilde K,\tilde V)$ in dimension $m+1=d$. Finally, $N\ge r(m-r)=\Omega\big(d^{4/3}/(\log d)^{1/3}\big)$.
\end{proof}

\section{Superlinear identification with polygon and spherical blocks}
\label{app:intermediate}
The root-block construction of Theorem~\ref{thm:root} keeps the key separation fixed as the blocks grow. This appendix gives two further superlinear identification constructions, in which the separation within a block shrinks as the block grows: regular polygons in orthogonal planes with deterministically chosen sign values (Theorem~\ref{thm:superlinear}), and separated points on spheres of a fixed dimension with random values (Theorem~\ref{thm:blockwise}). Both are verified through the identification criterion of Lemma~\ref{lem:suff}. We write $S^{r-1}=\{x\in\mathbb R^r:\|x\|=1\}$ for the unit sphere.

\subsection{Regular polygons with inductive sign values}\label{sec:inductive}
Recall the regular unit polygon $P_n$ from Eq.~\eqref{eq:unit-polygon}. Increasing $n$ places more keys in the same plane, but reduces the angular separation between neighbouring keys. In addition to the zero-sum and second-moment identities used in Eq.~\eqref{eq:polygon-identities-example}, we will need its pairwise overlaps.
\begin{lemma}[Polygon identities]\label{lem:polygon-identities}
For $n\ge3$, the points $x_j\in P_n$ satisfy
\[
 \sum_j x_j=0,\qquad \sum_j x_jx_j^\top=\frac n2 I_2,\qquad
 \langle x_i,x_j\rangle=\cos\left(\frac{2\pi(i-j)}{n}\right).
\]
In particular, the largest overlap between distinct vertices is $\cos\left(\frac{2\pi}{n}\right)$.
\end{lemma}
\begin{proof}
Writing $\theta_j=2\pi j/n$, the equally spaced angles satisfy $\sum_j\cos(m\theta_j)=\sum_j\sin(m\theta_j)=0$ for $m=1,2$. The case $m=1$ gives the zero sum of the vertices; the case $m=2$, together with the double-angle identities for $\cos^2\theta$, $\sin^2\theta$, and $\sin\theta\cos\theta$, gives their second-moment matrix. The pairwise inner products follow from the cosine subtraction formula. The largest overlap occurs between adjacent vertices.
\end{proof}

Let us arrange the keys as regular polygons in mutually orthogonal planes. To increase the number of keys, we would like to add neighbours to a query without letting every new association contribute to its interference, and this arrangement gives two independent choices. Adding a plane increases the number of associations without changing any old key overlaps. Adding a vertex to each polygon increases the number of associations per plane, at the cost of a closer competitor and a larger sum of weights. Superlinear growth requires the second choice. The polygon size itself must grow. By contrast, the values can use the whole ambient space, regardless of which plane their keys occupy.

\begin{theorem}[Superlinear identification capacity]
\label{thm:superlinear}
There are constants $c>0$, $\alpha>1$ and $d_0$ such that
\[
\Nmax(d)\ge cd^\alpha\qquad(d\ge d_0).
\]
The keys and values can be constructed deterministically. In particular, one may take $\alpha=\frac{13}{12}$.
\end{theorem}
Dividing by $d$ shows that the number identified per exactly reconstructible association grows at least as $cd^{\alpha-1}$. We prove this using polygon keys and a deterministic choice of sign values.

We work first in common dimension $2p$, with $p\ge2$. We use these dimensions in pairs. Each pair spans a plane in which we place an isometric copy of $P_n$. There are $N=pn$ keys. Different planes contribute no interference, and for $n\ge4$,
\begin{equation}
\rho=\max\left\{0,\cos\left(\frac{2\pi}{n}\right)\right\},\qquad
L\le n-1,\qquad 1-\rho\ge\frac8{n^2}.
\label{eq:polygon}
\end{equation}
These bounds follow from Lemma~\ref{lem:polygon-identities}, using $1-\cos\left(\frac{2\pi}{n}\right)=2\sin^2\left(\frac{\pi}{n}\right)$ and $\sin\left(\frac{\pi}{n}\right)\ge\frac2n$, and they are independent of the number of planes. We can therefore increase $n$ if additional value dimensions make $\mu$ sufficiently small.

The appeal of sign vectors for this construction comes from the way their coordinates contribute to an inner product. If we hold one sign vector fixed and sample another uniformly, their normalised inner product is an average of independent signs. Agreements and disagreements tend to balance, giving a typical correlation of order $m^{-\frac{1}{2}}$ in dimension $m$. However, the construction needs control of every pair, including the largest correlation among the many comparisons. The logarithm of the number of values enters at this step.

The \emph{method of conditional expectations} turns this observation into a choice of individual coordinates. To choose the next sign, imagine filling in the remaining signs at random. The current expectation is the average over two equally likely choices for the next sign, with all later signs still random. Fix the choice with the smaller conditional expectation and repeat. Once the final sign is fixed, the expectation is the actual penalty, bounded by the initial average. The penalty must detect a large correlation with even one earlier vector, whether positive or negative. This is the reason for using both exponentials in the proof.

\begin{lemma}[Inductive sign values]
\label{lem:signvalues}
For integers $m,N\ge2$ with $\lambda:=\sqrt{2\log(4N)/m}<1$, there is a deterministic construction of $N$ distinct unit sign vectors in $\mathbb R^m$ whose coherence is strictly less than $\lambda$.
\end{lemma}
\begin{proof}
Write $v_i=a_i/\sqrt m$ with $a_i\in\{-1,+1\}^m$, and start with $a_1=(1,\ldots,1)$. Suppose $a_1,\ldots,a_{j-1}$ have been chosen. For a prospective next sign vector $x$, consider
\[
\Phi(x)=\sum_{i<j}\left(e^{\lambda a_i^\top x}+e^{-\lambda a_i^\top x}\right).
\]
Large correlations in either direction increase this penalty. If the coordinates of $x$ were independent uniform signs, then
\[
\mathbb E\Phi(x)=2(j-1)(\cosh\lambda)^m
\le2(j-1)e^{m\frac{\lambda^2}{2}},
\]
using $\cosh t\le e^{\frac{t^2}{2}}$. The expectation supplies a bound; the algorithm itself makes no random choices.

We can now construct $x$ one coordinate at a time. After fixing the first $k-1$ signs, let $S_i^{(k-1)}=\sum_{\ell<k}a_{i\ell}x_\ell$. For $s\in\{-1,+1\}$, the conditional expected penalty after setting $x_k=s$ is
\[
2(\cosh\lambda)^{m-k}\sum_{i<j}\cosh\bigl(\lambda(S_i^{(k-1)}+a_{ik}s)\bigr).
\]
At each step we keep the sign with the smaller conditional expectation, choosing $+1$ in a tie. Before this choice, the conditional expectation is the average of the two options, so it cannot increase. Once all signs are fixed, set $a_j=x$. Then
\[
\Phi(a_j)\le2(j-1)e^{m\frac{\lambda^2}{2}}
<8N^2<16N^2=e^{m\lambda^2}.
\]
For each $i<j$, one summand is $e^{\lambda|a_i^\top a_j|}$, hence $|a_i^\top a_j|/m<\lambda$. This argument works for every previously chosen collection, so the induction continues through $N$ vectors. Since $\lambda<1$, none coincide or are antipodal. Dividing by $\sqrt m$ gives the claimed unit vectors.
\end{proof}
There are $m$ binary choices for each new vector, with $O(j)$ operations per choice at step $j$. Thus the construction uses $O(mN^2)$ operations in a real-arithmetic model that counts evaluation of $\cosh$ as one operation. The operation count assumes exact real arithmetic.

Before fixing the polygon size, consider the powers of $n$ in the criterion of Lemma~\ref{lem:suff}. Adjacent vertices differ by angle $\frac{2\pi}{n}$, so their inner-product gap $1-\cos\left(\frac{2\pi}{n}\right)$ is of order $n^{-2}$. Meanwhile $L\le n-1$. With $d=2p$ and $N=pn$, the sign-vector estimate makes the interference bound of order at most $n\sqrt{\tfrac{\log N}{d}}$. Comparing these scales suggests that $n^{-2}$ must exceed a constant multiple of $n\sqrt{\log N/d}$, or equivalently that $n^6\log N=O(d)$.
Three powers of $n$ enter before squaring, two from angular crowding and one from summing the interfering weights. Since the number of planes is proportional to $d$, a polygon size just below $d^{\frac{1}{6}}$ gives a total count just below the exponent $\frac{7}{6}$. The proof takes a fixed loss in the exponent to absorb the logarithm and uses strict inequalities to ensure a positive score gap.

\begin{proof}[Proof of Theorem~\ref{thm:superlinear}]
It remains to bring the two sides of the construction together. The polygon keys use $2p$ dimensions and give $pn$ positions to fill, so we apply Lemma~\ref{lem:signvalues} with $m=2p$ and $N=pn$. The values have
\[
\mu<\lambda=\sqrt{\tfrac{\log(4pn)}p}.
\]
A sufficient numerical condition is
\begin{equation}
n^6\log(4pn)<4p.
\label{eq:inductivebalance}
\end{equation}
Indeed, this gives $\lambda<\frac{2}{n^3}<\frac{1}{2}$ for $n\ge4$. Consequently,
\[
(1-\rho)(1-\mu)>\frac4{n^2},\qquad
2\mu L<2\lambda n<\frac4{n^2},
\]
so Lemma~\ref{lem:suff} proves strict identification for every binding.

For any fixed $0<\varepsilon<\frac{1}{6}$, take $n=\lfloor p^{\frac{1}{6}-\varepsilon}\rfloor$. Then $n\ge4$ eventually, and
\[
\frac{n^6\log(4pn)}p=O(p^{-6\varepsilon}\log p)\longrightarrow0.
\]
Thus $\Nmax(2p)\ge pn=\Omega(p^{\frac{7}{6}-\varepsilon})$. Setting $\varepsilon=\frac{1}{12}$ gives exponent $\frac{13}{12}$. For every sufficiently large dimension $d$, choose $p=\left\lfloor\frac{d}{2}\right\rfloor$ and append zero coordinates to the construction in dimension $2p$. Inner products and score gaps are unchanged, and $p\ge \frac{d}{3}$ for $d\ge3$, proving the assertion for all sufficiently large $d$.
\end{proof}

\subsection{Higher-dimensional blocks}\label{sec:blockwise-identification}\label{app:blockwise}
The planar exponent comes partly from putting all $n$ neighbours around a circle. This suggests placing each block in an $r$-dimensional subspace, where the keys can be separated along $r-1$ angular dimensions. The distance to the closest neighbour can scale as $n^{-1/(r-1)}$, and passing from distance to an inner-product gap squares that quantity. At fixed $r$, the number of orthogonal blocks still grows linearly with $d$. Concretely, for each fixed block dimension $r$, pack $n$ points on $S^{r-1}$ in each of $\left\lfloor\frac{d}{r}\right\rfloor$ orthogonal blocks. One can achieve $1-\rho\ge\beta_rn^{-2/(r-1)}$ for a constant $\beta_r>0$ while retaining $L\le n-1$. Random values have coherence $O\left(\sqrt{\tfrac{\log N}{d}}\right)$. Balancing these estimates in Lemma~\ref{lem:suff} gives the following result.
\begin{theorem}[Blockwise lower bound]
\label{thm:blockwise}
For every fixed integer $r\ge2$ there is a constant $\kappa_r>0$ such that, for all sufficiently
large $d$,
\[
\Nmax(d)\ \ge\ \kappa_r\,\frac{d^{\,\frac{3}{2}-1/(r+1)}}{(\log d)^{(r-1)/(2(r+1))}} .
\]
Consequently, for every $\varepsilon>0$ there are constants $\kappa_\varepsilon>0$ and
$d_\varepsilon$ with $\Nmax(d)\ge\kappa_\varepsilon d^{\frac{3}{2}-\varepsilon}$ for all $d\ge d_\varepsilon$.
\end{theorem}
We give the probabilistic proof below, including constants and the logarithmic factor. The block dimension is fixed before $d$ tends to infinity; this family alone does not imply an $\Omega(d^{\frac{3}{2}})$ bound. Random sampling is a convenient existence proof for the values. Lemma~\ref{lem:signvalues} supplies the same order of coherence deterministically.

% T10: the blockwise superlinear lower bound, in full
Higher-dimensional blocks can hold more keys at a given separation. We will quantify this using the area of spherical caps and then choose random values to control the interference.

Throughout, keys and values have unit norm and common ambient dimension $d$, and the block dimension $r$ is fixed before $d$ grows. We use the parameters $\rho$, $L$ and $\mu$ of Section~\ref{sec:criteria}. A block of $n$ keys gives $L\le n-1$ immediately. To determine how large $n$ may be, we need estimates of the other two parameters.

\subsubsection*{Separation within a block and coherence of the values}
A maximal separated set covers the sphere with caps of its separation radius. Comparing areas will therefore give the number of keys we need.

\begin{lemma}[Spherical packing]
\label{thy:packing}
For each fixed integer $r\ge2$ there is a constant $\alpha_r>0$ such that for every $n\ge2$ there
exist $n$ unit vectors in $\mathbb R^{r}$ with pairwise angular separation at least
$\theta_n:=\alpha_r n^{-1/(r-1)}$, and hence with
\[
1-\rho\ \ge\ \beta_r\,n^{-2/(r-1)},\qquad \beta_r:=\min\{1,2\alpha_r^2/\pi^2\} .
\]
\end{lemma}
\begin{proof}
Let $\sigma$ be the rotation-invariant probability measure on $S^{r-1}$ and let $C(\theta)$ be a
spherical cap of angular radius $\theta$. There is $a_r>0$ with $\sigma(C(\theta))\le a_r\theta^{r-1}$
for all $\theta\in(0,\pi]$. Take $P\subset S^{r-1}$ maximal subject to all pairwise angular distances
being at least $\theta$. By maximality the caps $C(\theta)$ centred at the points of $P$ cover
$S^{r-1}$, so $|P|\,a_r\theta^{r-1}\ge\sigma(S^{r-1})=1$ and therefore
$|P|\ge a_r^{-1}\theta^{-(r-1)}$. Choosing $\theta=\theta_n$ with
$\alpha_r:=a_r^{-1/(r-1)}$ gives $|P|\ge n$, and discarding points leaves exactly $n$.

For the second claim, note that $\theta_n\le\alpha_r\le\pi$, since $\sigma(C(\pi))=1$ forces $a_r\ge\pi^{1-r}$. Moreover, $1-\cos\theta=2\sin^2\left(\theta/2\right)\ge2(\theta/\pi)^2$ on
$[0,\pi]$, using $\sin x\ge2x/\pi$ on $[0,\pi/2]$. Hence
$1-\rho\ge1-\cos\theta_n\ge2\theta_n^2/\pi^2\ge\beta_r n^{-2/(r-1)}$.
\end{proof}

The values may use all $d$ coordinates. Although the identification requirement holds for every binding, it suffices to find one value set whose largest pairwise correlation is small. This is why we can estimate a probability over pairs of values before considering any bindings.
\begin{lemma}[Low-coherence values]
\label{thy:coherence}
Let $N\ge3$ and $d\ge2$. There exist $N$ distinct unit vectors in $\mathbb R^{d}$ with
\[
\mu\ \le\ \sqrt{\tfrac{6\log N}{d}} .
\]
\end{lemma}
\begin{proof}
Draw $v_1,\dots,v_N$ independently and uniformly from $S^{d-1}$. For fixed indices $a\ne b$ the
inner product $\langle v_a,v_b\rangle$ is distributed as the first coordinate of a uniform point
of $S^{d-1}$. Call this coordinate $X$. Its even moments satisfy
$\mathbb E X^{2k}=(2k-1)!!/[d(d+2)\cdots(d+2k-2)]\le(2k-1)!!/d^k$,
so symmetry and the exponential series give $\mathbb E e^{sX}\le e^{s^2/(2d)}$. Applying Markov's inequality with $s=dt$ to both tails yields $\Pr(|X|\ge t)\le2e^{-d\frac{t^2}{2}}$. Put
$t=\sqrt{6\tfrac{\log N}{d}}$ and take a union bound over the fewer than $N^2$ pairs:
\[
\Pr\big(\mu\ge t\big)\ \le\ N^{2}\cdot 2e^{-dt^{2}/2}\ =\ 2N^{2}e^{-3\log N}\ =\ 2N^{-1}\ <\ 1
\]
for $N\ge3$. So the event $\mu<t$ has positive probability. Since the vectors are distinct with probability one, some realisation in this event has the required properties.
\end{proof}

\subsubsection*{The construction}

\begin{proof}[Proof of Theorem~\ref{thm:blockwise}]
Fix $r\ge2$ and write $m=\left\lfloor\frac{d}{r}\right\rfloor$. Choose $m$ mutually orthogonal subspaces $U_1,\dots,U_m$ of $\mathbb R^d$ of dimension $r$. By
Lemma~\ref{thy:packing} choose $n$ unit vectors in $\mathbb R^{r}$ with pairwise angular separation
at least $\alpha_r n^{-1/(r-1)}$, and let the keys be the images of this
configuration under fixed isometries $\mathbb R^{r}\to U_h$, $h=1,\dots,m$. Then
\begin{equation}
N=mn=\left\lfloor\frac{d}{r}\right\rfloor\,n .
\label{eq:Ncount}
\end{equation}
Keys lying in different blocks are orthogonal, so for every $i$ the only nonzero off-diagonal
entries $(G_K)_{ij}$ are those with $j$ in the same block as $i$. Hence
\begin{equation}
L\le n-1,\qquad 1-\rho\ \ge\ \beta_r n^{-2/(r-1)} ,
\label{eq:Lrho}
\end{equation}
the second by Lemma~\ref{thy:packing} within a block, and by $\beta_r\le1$ for pairs in different blocks.

On the value side we need enough vectors to fill all the blocks while keeping their pairwise correlations small. We will choose $n$ so that $N\le d^{\frac{3}{2}}$, whence $\log N\le\tfrac32\log d$
and Lemma~\ref{thy:coherence} supplies $N$ distinct unit values in $\mathbb R^{d}$ with
\begin{equation}
\mu\ \le\ \sqrt{\tfrac{6\log N}{d}}\ \le\ \sqrt{\tfrac{9\log d}{d}}\ =:\ \mu_d .
\label{eq:mud}
\end{equation}
Note $\mu_d\to0$, so $\mu<\tfrac12$ for $d$ large, and then $1-\mu>\tfrac12$.

By Lemma~\ref{lem:suff} it suffices to have $(1-\rho)(1-\mu)>2\mu L$, for which, using
\eqref{eq:Lrho} and $1-\mu>\tfrac12$, it is enough that
\begin{equation}
\tfrac12\,\beta_r n^{-2/(r-1)}\ >\ 2\mu_d\,n ,
\qquad\text{that is}\qquad
n^{\frac{r+1}{r-1}}\ <\ \frac{\beta_r}{4\mu_d},
\label{eq:balance}
\end{equation}
since $1+\tfrac{2}{r-1}=\tfrac{r+1}{r-1}$. Substituting $\mu_d=3\sqrt{\tfrac{\log d}{d}}$ and solving,
\eqref{eq:balance} holds as soon as
\[
n\ <\ \Big(\frac{\beta_r}{12}\Big)^{\frac{r-1}{r+1}}\Big(\frac{d}{\log d}\Big)^{\frac{r-1}{2(r+1)}} .
\]
Accordingly set
\begin{equation}
n:=\Big\lceil \tfrac12 c_r\big(d/\log d\big)^{\frac{r-1}{2(r+1)}}\Big\rceil,
\qquad c_r:=\Big(\frac{\beta_r}{12}\Big)^{\frac{r-1}{r+1}} ,
\label{eq:nchoice}
\end{equation}
which satisfies \eqref{eq:balance} for all $d$ large enough that the ceiling adds less than a factor
$2$, and satisfies $n\ge2$ for large $d$.

It remains to check the two consistency requirements. First, $N\le d^{\frac{3}{2}}$ as assumed before
\eqref{eq:mud}: by \eqref{eq:Ncount} and \eqref{eq:nchoice},
$N\le (d/r)\cdot c_r (d/\log d)^{\frac{r-1}{2(r+1)}}\le c_r d^{1+\frac{r-1}{2(r+1)}}\le c_r d^{\frac{3}{2}}$,
and $\tfrac{r-1}{2(r+1)}<\tfrac12$, so the inequality $N\le d^{\frac{3}{2}}$ holds for $d$ large (absorbing
$c_r$ into the slack $d^{\frac12-\frac{r-1}{2(r+1)}}=d^{1/(r+1)}\to\infty$). Second, the values are
distinct, by Lemma~\ref{thy:coherence}.

Lemma~\ref{lem:suff} now gives $\graw>0$ for this configuration, so $\Nmax(d)\ge N$. Finally, by
\eqref{eq:Ncount} and \eqref{eq:nchoice}, and using $\left\lfloor\frac{d}{r}\right\rfloor\ge d/(2r)$ for $d\ge2r$,
\[
N\ \ge\ \frac{d}{2r}\cdot\frac{c_r}{2}\Big(\frac{d}{\log d}\Big)^{\frac{r-1}{2(r+1)}}
\ =\ \frac{c_r}{4r}\cdot\frac{d^{\,1+\frac{r-1}{2(r+1)}}}{(\log d)^{\frac{r-1}{2(r+1)}}}
\ =\ \kappa_r\,\frac{d^{\,\frac{3}{2}-\frac{1}{r+1}}}{(\log d)^{\frac{r-1}{2(r+1)}}}
\]
with $\kappa_r:=c_r/(4r)$, where the exponent was simplified by
$1+\tfrac{r-1}{2(r+1)}=\tfrac32-\tfrac1{r+1}$. This is the first claim.

For the second, fix $\varepsilon>0$ and choose $r$ with $1/(r+1)<\varepsilon/2$. For large $d$ the
logarithmic factor satisfies $(\log d)^{-\frac{r-1}{2(r+1)}}\ge(\log d)^{-\frac{1}{2}}\ge d^{-\varepsilon/2}$,
so $\Nmax(d)\ge\kappa_r d^{\frac{3}{2}-1/(r+1)-\varepsilon/2}\ge\kappa_r d^{\frac{3}{2}-\varepsilon}$, which is the
claim with $\kappa_\varepsilon=\kappa_r$.
\end{proof}

\paragraph{The constants are not optimised.} Theorem~\ref{thm:blockwise} is an asymptotic
statement and the constants above are deliberately crude: the covering bound for $\alpha_r$, the
factor $\tfrac12$ from $1-\mu>\tfrac12$, and the union bound in Lemma~\ref{thy:coherence} are each
loose. Taken literally at $r=2$, with the sharp constant $a_2=1/\pi$, the choice \eqref{eq:nchoice} gives $n=1$ at $d=5000$ and $n=2$ at
$d=10^{6}$, illustrating that these deliberately conservative constants need not give useful guarantees in small dimensions.

\paragraph{Where the exponent comes from.} The three constraints pull against one another in a way
worth isolating. Putting $n$ keys in a block costs separation, $1-\rho=\Theta(n^{-2/(r-1)})$, and buys
associations linearly. Interference grows as $L=\Theta(n)$. The value side can absorb interference only down
to the Welch bound, $\mu=\Omega(d^{-\frac{1}{2}})$ once $N\ge2d$. Balancing $n^{-2/(r-1)}$ against $n\,d^{-\frac{1}{2}}$ gives
$n=\Theta(d^{(r-1)/(2(r+1))})$, ignoring logarithms, and hence $N=\Theta(dn/r)=\Theta(d^{\frac{3}{2}-1/(r+1)})$. Raising $r$ flattens the
separation cost, since a sphere of higher dimension absorbs more points at a given angle, and the
exponent rises towards $\frac{3}{2}$. It cannot pass $\frac{3}{2}$ by this route: the value side contributes at most
the factor $d^{\frac{1}{2}}$ that the Welch bound allows, whatever the block geometry. Theorem~\ref{thm:root} attains $\frac{3}{2}$ by a different block geometry. The counting bound in Theorem~\ref{thm:count} leaves room for an exponent above $\frac{3}{2}$.

\section{Further questions on identification}
\label{app:further-ident}
This appendix records three questions about identification that the main text leaves open: what happens in the smallest dimensions, how a prescribed floor on the score gap changes the capacity, and which geometric constraints an upper bound sharper than Theorem~\ref{thm:count} could use.
% T7: small dimensions -- what is proved, what is not
\subsection{Small dimensions}
\label{thy:T7}

\paragraph{Dimension one.} $\Nmax(1,d_v)=\Nmax(d_k,1)=2$ for all $d_k,d_v\ge1$. Indeed, $\mathbb R^1$ contains only two unit vectors, and the keys and the values are each required to be distinct, so $N\le2$. Conversely, two associations can always be identified. If $d_k=1$, take the keys $\pm1$; each read is $v_a-v_c$, where $v_c$ is the only competitor, and the score difference is $\|v_a-v_c\|^2>0$. If $d_v=1$, take the values $\pm1$ and any two distinct unit keys $k_1,k_2$; since the two values are negatives of each other, each read is $y_i=(1-\langle k_1,k_2\rangle)v_{\pi(i)}$, a positive multiple of its target.

\paragraph{Value dimension two.} We reduce identification for $d_v=2$ to a condition on angles. On a circle, the advantages entering Theorem~\ref{thm:rearr} can be read off from angles. Fix a target $v_a$ and a competitor $v_b$, place the values at angles $\psi_x$, and suppose, after a reflection if necessary, that $\psi_b=\psi_a+\omega$ with $\omega\in(0,\pi]$. Put $\theta_x=\psi_x-\psi_a$. Then $1-(G_V)_{ab}=2\sin^2\left(\frac\omega2\right)$ and, for every $x\ne a$,
\[
\delta_x=(G_V)_{xa}-(G_V)_{xb}=2\sin\left(\frac\omega2\right)p_x,\qquad p_x=-\sin\left(\theta_x-\frac\omega2\right).
\]
Here $p_x$ is the signed projection of $v_x$ onto the unit vector in the direction of $v_a-v_b$; in particular $p_b=-\sin\left(\frac\omega2\right)$. By Theorem~\ref{thm:rearr}, the smallest score difference of the triple $(i,a,b)$ therefore has the sign of
\[
\sin\left(\frac\omega2\right)+\sum_tw_{(t)}p^{(t)},
\]
where $p^{(1)}\le\dots\le p^{(N-1)}$ are the $p_x$ in increasing order. We have $p_x<0$ exactly when $v_x$ is closer to $v_b$ than to $v_a$, that is, when $v_x$ lies in the open half-circle beyond the perpendicular bisector of the chord from $v_a$ to $v_b$, on the side of $v_b$. Such values lower the score difference when bound to keys of positive weight, and $p_x$ reaches $-1$ a quarter-turn beyond the bisector. For $d_v=2$, identification under every binding thus becomes a condition on $N$ angles and the key Gram matrix.

\paragraph{Is the simplex bound sharp in two dimensions?} When $\min(d_k,d_v)=2$, Theorem~\ref{thm:lb} gives $\Nmax(d_k,d_v)\ge\max(d_k,d_v)+1$. Whether this lower bound is sharp remains open, even for four associations in the plane. An upper bound must control configurations arbitrarily close to coincidence, since distinctness alone imposes no minimum separation.

% T9: identification with a prescribed floor on the score gap
\subsection{A floor on the score gap}
\label{thy:T9}

Two configurations of the same size that both identify every binding can tolerate very different perturbations of the read. To require a prescribed advantage of the target under every binding, we put a floor on the score gap.

\begin{definition}[Identification with a score-gap floor]\label{def:gap-floor}
For $\gamma_0>0$, the capacity for \emph{identification with score-gap floor} $\gamma_0$ is
$\Nmax(d_k,d_v;\gamma_0)=\sup\{N:\exists K,V,\ \graw(K,V)\ge\gamma_0\}$.
\end{definition}
This capacity is non-increasing in $\gamma_0$. Each configuration has finitely many bindings, queries and competitors, so $\graw(K,V)>0$ exactly when $\graw(K,V)\ge\gamma_0$ for some $\gamma_0>0$. Hence the supremum of $\Nmax(d_k,d_v;\gamma_0)$ over all $\gamma_0>0$ is $\Nmax(d_k,d_v)$. Setting $\gamma_0=0$ in the definition would instead admit ties, and define a different quantity. Output normalisation divides each score difference at query $i$ by $\|y_i\|$, which depends on the query and the binding. It therefore preserves identification (Remark~\ref{rem:unit-identification}), but need not preserve a prescribed floor.

\paragraph{The floor in the acute-set constructions.} Suppose that every key of a cross-polytope configuration has its antipode stored. By Eq.~\eqref{eq:acute}, the score gap is then the minimum of $(v_a-v_b)^\top(v_a-v_c)$ over values with $a\ne b$ and $a\ne c$. If $b\ne c$ and the angle at $v_a$ is $\alpha$, this quantity is
\[
 \|v_a-v_b\|\,\|v_a-v_c\|\cos\alpha .
\]
Thus both short edges and angles close to $\frac\pi2$ reduce the score gap. In the spherical lift of Lemma~\ref{lem:lift}, shrinking the initial configuration by $\delta$ makes the edge lengths of order $\delta$ and hence the score gap of order $\delta^2$, even though all angles remain acute. Related Euclidean constructions impose a uniform upper bound on the angles and still admit exponentially many points \citep{kupavskii2020angle,marinov2021angle}. To deduce a floor on the score gap from such an angle bound, one also needs a lower bound on the edge lengths.

If ties were admitted, the cross-polytope construction would accept any set of unit values with no obtuse angle. By the theorem of Danzer and Gr\"unbaum quoted in Appendix~\ref{thy:T2}, such a set in $\mathbb R^{d_v}$ has at most $2^{d_v}$ points, and the vertices of an inscribed cube attain this. Their right angles give score gap zero.

% T8: towards an identification upper bound -- lemmas and obstacles
\subsection{Towards a sharper upper bound}
\label{thy:T8}

An upper bound sharper than Theorem~\ref{thm:count} might exploit the geometry of the Hebbian read: many keys force interference, and many values force close competitors. Lemma~\ref{lem:L2} quantifies the first effect, and the next lemma quantifies the second. We then explain why they do not combine easily into an upper bound.

\begin{lemma}[Close values]
\label{lem:L4}
For every $d_v\ge2$ there is a constant $C_{d_v}$ such that among any $N\ge2$ distinct unit vectors in $\mathbb R^{d_v}$, some pair $a\ne b$ satisfies $1-(G_V)_{ab}\le C_{d_v}N^{-2/(d_v-1)}$.
\end{lemma}
\begin{proof}
Let $\theta$ be the smallest angle between two of the vectors. The spherical caps of angular radius $\frac\theta2$ centred at the vectors are disjoint. Each cap has normalised area at least $c\,\theta^{d_v-1}$ for a constant $c>0$ depending only on $d_v$, so $Nc\,\theta^{d_v-1}\le1$. Hence $1-\cos\theta\le\frac{\theta^2}2\le\frac12(cN)^{-2/(d_v-1)}$.
\end{proof}

\paragraph{Strategy and obstacle.} By Theorem~\ref{thm:rearr}, a triple $(i,a,b)$ fails under some binding if and only if $\sum_tw_{(t)}\delta^{(t)}\le-\eta$, where $\eta=1-(G_V)_{ab}$ and every advantage satisfies $|\delta_x|=|\langle v_x,v_a-v_b\rangle|\le\|v_a-v_b\|=\sqrt{2\eta}$. Choosing $v_a,v_b$ as the closest pair of values makes the threshold $\eta$ small (Lemma~\ref{lem:L4}), but it also shrinks every $|\delta_x|$ to $O(\sqrt\eta)$. A single large key weight does not force the anti-sorted sum below $-\eta$, since the other terms can offset it. Moreover, the remaining values can have arbitrarily small projections onto the direction of $v_a-v_b$ when they cluster near the hyperplane perpendicular to it. Thus the closest-pair observation alone does not prove an identification upper bound, even in low value dimension.

\section{Reconstruction within a tolerance}
\label{app:tolerance}
This appendix complements Section~\ref{sec:content}. Exact reconstruction is a strict requirement, so it is natural to ask how many associations a reconstruction error of at most $\varepsilon$ allows. Here we impose only the error bound $E(K,V)\le\varepsilon$ of Section~\ref{sec:capacities}, and not the condition $\varepsilon<D(K,V)$ of approximate reconstruction. We answer the question for orthonormal values, which requires $d_v\ge N$. The reconstruction error then does not depend on the binding. For the Hebbian read it is given by Eq.~\eqref{eq:orthonormal-energy}, $\|y_i-v_{\pi(i)}\|^2=\mathcal E_i$. For the least-squares read, $y_i-v_{\pi(i)}=\sum_j(\Pi-I)_{ij}v_{\pi(j)}$, and since $I-\Pi$ is a symmetric projector,
\begin{equation}
\|y_i-v_{\pi(i)}\|^2=\sum_j(\Pi-I)_{ij}^2=(I-\Pi)_{ii}=1-\Pi_{ii}.
\label{eq:ls-error}
\end{equation}
In both cases the error depends only on the keys. The optimum comes from the frame potential bound of Lemma~\ref{lem:L1} for the Hebbian read and from $\operatorname{tr}\Pi\le d_k$ for the least-squares read, and unit-norm tight frames attain both (Appendix~\ref{app:frame-potential}).

\begin{theorem}[Tolerance with orthonormal values]
\label{thm:T3a}
Let $d_k\ge2$, and consider $N$ distinct unit keys in $\mathbb R^{d_k}$ together with $N$ orthonormal values. For the Hebbian read, some such configuration has $E(K,V)\le\varepsilon$ if and only if $N\le d_k(1+\varepsilon^2)$. For the least-squares read and $0\le\varepsilon<1$, some such configuration has $E(K,V)\le\varepsilon$ if and only if $N\le d_k/(1-\varepsilon^2)$. Thus, provided $d_v$ is at least the stated number, the largest such $N$ is
\begin{equation}
\big\lfloor d_k(1+\varepsilon^2)\big\rfloor\ \text{ for the Hebbian read},\qquad
\Big\lfloor\frac{d_k}{1-\varepsilon^2}\Big\rfloor\ \text{ for the least-squares read}.
\label{eq:content-eps}
\end{equation}
\end{theorem}
\begin{proof}
For $N\le d_k$, orthonormal keys give $E(K,V)=0$ for both reads, so suppose that $N>d_k$. For the Hebbian read, $E(K,V)^2=\max_i\mathcal E_i$ by Eq.~\eqref{eq:orthonormal-energy}, which is at least $(N-d_k)/d_k$ by Lemma~\ref{lem:L1}. For a unit-norm tight frame, $G_K^2=K(K^\top K)K^\top=\frac N{d_k}G_K$, so every row energy equals $(G_K^2)_{ii}-1=\frac{N-d_k}{d_k}$ and equality holds; such frames of $N$ distinct vectors exist (Appendix~\ref{app:frame-potential}). For the least-squares read, $\sum_i\Pi_{ii}=\operatorname{tr}\Pi\le d_k$, so $\min_i\Pi_{ii}\le d_k/N$ and Eq.~\eqref{eq:ls-error} gives $E(K,V)^2\ge1-d_k/N$. For a unit-norm tight frame, $\Pi=K(K^\top K)^{-1}K^\top=\frac{d_k}NG_K$ has constant diagonal $d_k/N$, so equality holds. Solving $(N-d_k)/d_k\le\varepsilon^2$ and $1-d_k/N\le\varepsilon^2$ for $N$ gives the stated conditions.
\end{proof}

The two expressions in Eq.~\eqref{eq:content-eps} agree to first order in $\varepsilon^2$ and both equal $d_k$ at $\varepsilon=0$. They describe configurations with orthonormal values only, and other values can do better. For example, at $N=d_k+1$, simplex keys with zero-mean values give $y_i=(1+\frac1{d_k})v_{\pi(i)}$ (Section~\ref{sec:simplex-read}), so the Hebbian error is exactly $\frac1{d_k}$ under every binding. With orthonormal values the best error at this size is $\sqrt{1/d_k}$, and at $\varepsilon=\frac1{d_k}$ Eq.~\eqref{eq:content-eps} allows only $\lfloor d_k+\frac1{d_k}\rfloor=d_k$ associations. Similarly, at $\varepsilon=0$ the least-squares read reconstructs $d_k+1$ associations with simplex keys and zero-mean values (Theorem~\ref{thm:ls-exact}), one more than orthonormal values allow.

\section{Sparsity and multiple attention heads}
\label{sec:sparse}
The main text studies a dense Hebbian memory. Here we ask whether spreading a fixed number of stored entries across a larger matrix, or dividing them among several heads, can improve exact reconstruction under every binding. A binary mask describes both arrangements. It permits us to distinguish two constraints, one from the available key dimensions and one from the number of entries that can carry independent changes in the outputs.

% T6: exact reconstruction with masked and multi-head states
\subsection{Masked states and reconstruction}
\label{thy:T6}

We record which entries of the state are stored by a \emph{mask} $M\in\{0,1\}^{D_v\times D_k}$, and write $|M|$ for the number of entries of $M$ equal to one, that is, the number of stored entries. The keys $k_1,\ldots,k_N\in\mathbb R^{D_k}$ are used both to write and to query. Each value $x$ has an internal \emph{representation} $u_x\in\mathbb R^{D_v}$, which is written into the state, and a \emph{target} $v_x\in\mathbb R^{d_{\rm out}}$, which the read should return. The two may differ, and the targets are distinct. Writing $\odot$ for entrywise multiplication, the state for a binding $\pi\in S_N$ and its read at $k_i$ are
\[
 S_\pi=M\odot\sum_{j=1}^Nu_{\pi(j)}k_j^\top,\qquad
 S_\pi k_i=\sum_{j=1}^Nu_{\pi(j)}\odot h_{j,i},\qquad\text{where }h_{j,i}=M(k_j\odot k_i).
\]
The vector $h_{j,i}=h_{i,j}\in\mathbb R^{D_v}$ records how much of the representation written on $k_j$ reaches each coordinate of the read at $k_i$. For the dense mask, $h_{j,i}=\langle k_j,k_i\rangle\mathbf1$ and we recover the Hebbian read of Eq.~\eqref{eq:read}. A linear \emph{output projection} $W_O\colon\mathbb R^{D_v}\to\mathbb R^{d_{\rm out}}$ decodes the read, and exact reconstruction under every binding means that
\[
 W_OS_\pi k_i=v_{\pi(i)}\qquad\text{for every }i\text{ and every }\pi\in S_N.
\]
We write $U=\operatorname{span}\{u_x-u_y\}$ for the span of the differences of the representations, and $\delta=\dim\operatorname{span}\{v_x-v_y\}$ for the dimension of the affine span of the targets.

To bound the key dimension, observe that exchanging the values on two keys other than the query leaves the target of that query unchanged. The resulting identities show that, up to a subspace that the output projection cannot see, all other keys reach the read at $k_i$ in the same way. From this we extract an $N\times N$ matrix that has rank at least $N-1$ but factors through the key space.
\begin{theorem}[Key dimension bound for exact reconstruction]
\label{thm:T6A}\label{thm:A}
Let $N\ge3$. For every mask $M$, every output projection $W_O$ and every $d_{\rm out}$, exact reconstruction under every binding requires $N\le D_k+1$. The keys need not have unit norm.
\end{theorem}
\begin{proof}
Let $Z=\{z\in\mathbb R^{D_v}:W_O(w\odot z)=0\text{ for all }w\in U\}$, a subspace of $\mathbb R^{D_v}$. We first show that the vectors $h_{j,i}$ with $j\ne i$ agree modulo $Z$. Fix a query $i$, keys $j\ne j'$ different from $i$, and labels $a\ne b$. Since $N\ge3$, there is a binding $\pi$ with $\pi(j)=a$, $\pi(j')=b$ and $\pi(i)\notin\{a,b\}$. Let $\pi'$ agree with $\pi$ except that $\pi'(j)=b$ and $\pi'(j')=a$. Both bindings have target $v_{\pi(i)}$ at $k_i$, so subtracting their reconstruction equations gives
\[
 W_O\big((u_a-u_b)\odot(h_{j,i}-h_{j',i})\big)=0 .
\]
This is linear in $u_a-u_b$, so $h_{j,i}-h_{j',i}\in Z$. Thus for each $i$ the vectors $h_{j,i}$, $j\ne i$, lie in a single coset of $Z$. For $i\ne j$, the coset for $i$ contains $h_{j,i}$ and the coset for $j$ contains $h_{i,j}=h_{j,i}$, so all these cosets coincide. Hence there is $h_0\in\mathbb R^{D_v}$ with $h_{j,i}\in h_0+Z$ whenever $j\ne i$.

Next we compute the read. Let $\bar u=\frac1N\sum_xu_x$ and $w_x=u_x-\bar u$. Then $w_x\in U$ and $\sum_xw_x=0$, so $\sum_{j\ne i}w_{\pi(j)}=-w_{\pi(i)}$. Since $W_O(w\odot z)=0$ for $w\in U$ and $z\in Z$,
\[
 W_OS_\pi k_i
 =\bar y_i+W_O\big(w_{\pi(i)}\odot h_{i,i}\big)+\sum_{j\ne i}W_O\big(w_{\pi(j)}\odot h_0\big)
 =\bar y_i+W_O\big(w_{\pi(i)}\odot(h_{i,i}-h_0)\big),
\]
where $\bar y_i=W_O\big(\bar u\odot\sum_jh_{j,i}\big)$ does not depend on $\pi$. Every label occurs as $\pi(i)$ for some binding, so exact reconstruction gives $v_x=\bar y_i+W_O\big(w_x\odot(h_{i,i}-h_0)\big)$ for every $x$. If $h_{i,i}-h_0$ were in $Z$, then, as $w_x-w_y=u_x-u_y\in U$, all targets would coincide. Hence $h_{i,i}-h_0\notin Z$.

Finally we extract the matrix. Let $Z^\perp$ be the orthogonal complement of $Z$. For each $i$, the vectors $\ell\in Z^\perp$ with $\langle\ell,h_{i,i}-h_0\rangle=0$ form a proper subspace of $Z^\perp$, because $h_{i,i}-h_0\notin Z$. A finite union of proper subspaces is not the whole space, so some $\ell\in Z^\perp$ has $\beta_i=\langle\ell,h_{i,i}-h_0\rangle\ne0$ for every $i$. Define the $N\times N$ matrix $A$ by
\[
 A_{ji}=\langle\ell,h_{j,i}\rangle=\langle M^\top\ell,k_j\odot k_i\rangle=k_j^\top\operatorname{diag}(M^\top\ell)\,k_i .
\]
Then $A=K\operatorname{diag}(M^\top\ell)K^\top$, where $K$ has rows $k_j^\top$, so $\operatorname{rank}A\le D_k$. On the other hand, $A_{ji}=\langle\ell,h_0\rangle=:\alpha$ for $j\ne i$ and $A_{ii}=\alpha+\beta_i$, so $A=\alpha J+\operatorname{diag}(\beta_1,\ldots,\beta_N)$, where $J$ is the all-ones matrix. The diagonal part is invertible and $\alpha J$ has rank at most one, so $\operatorname{rank}A\ge N-1$. Therefore $N-1\le D_k$.
\end{proof}

A second restriction comes from the number of stored entries. Exchanging the values on two keys changes the outputs at those two keys by opposite amounts, and all such changes must pass through the $|M|$ stored entries.
\begin{theorem}[Storage bound for exact reconstruction]
\label{thm:T6B}\label{thm:B}
Let $N\ge2$. For every mask $M$, every output projection $W_O$, every $d_{\rm out}$ and all keys, exact reconstruction under every binding requires $(N-1)\,\delta\le|M|$.
\end{theorem}
\begin{proof}
For $X\in\mathbb R^{D_v\times N}$, whose $j$th column plays the role of the representation written on $k_j$, put
\[
 \Phi(X)=\big(W_O(M\odot XK)k_i\big)_{i=1}^N\in(\mathbb R^{d_{\rm out}})^N .
\]
The map $\Phi$ is linear and factors through the $|M|$-dimensional space of $D_v\times D_k$ matrices supported on $M$, so $\operatorname{rank}\Phi\le|M|$. To bound $\operatorname{rank}\Phi$ from below, let $X_\pi$ have columns $u_{\pi(1)},\ldots,u_{\pi(N)}$ for each binding $\pi$. Then $M\odot X_\pi K=S_\pi$, and exact reconstruction says that $\Phi(X_\pi)=(v_{\pi(1)},\ldots,v_{\pi(N)})$. Given $j\ne j'$ and $a\ne b$, choose $\pi$ with $\pi(j)=a$ and $\pi(j')=b$, and let $\pi'$ be obtained by exchanging these two labels. Then $\Phi(X_\pi)-\Phi(X_{\pi'})$ has $v_a-v_b$ in position $j$, $v_b-v_a$ in position $j'$ and zero elsewhere. As $j,j'$ and $a,b$ vary, these vectors span
\[
 \mathcal W=\Big\{(c_1,\ldots,c_N):c_i\in\operatorname{span}\{v_x-v_y\},\ \sum_ic_i=0\Big\},
\]
which has dimension $(N-1)\delta$. Since $\mathcal W$ lies in the image of $\Phi$, we obtain $(N-1)\delta\le|M|$.
\end{proof}

\paragraph{Sharpness.} For $2\le d_v\le d_k$, both bounds are attained by the simplex construction of Section~\ref{sec:simplex-read} with the dense mask, for which $D_k=d_k$, $D_v=d_v$ and $|M|=d_kd_v$. Take the $N=d_k+1$ keys of $\Sigma_{d_k}$, and let the representations equal the targets, chosen as distinct zero-mean unit vectors spanning $\mathbb R^{d_v}$. The read is $(1+1/d_k)v_{\pi(i)}$, so $W_O=d_k(d_k+1)^{-1}I$ gives exact reconstruction. Zero-mean targets span the same space as their differences, so $\delta=d_v$. Thus $N=D_k+1$ and $(N-1)\delta=d_kd_v=|M|$. By contrast, the multi-head construction of Corollary~\ref{cor:heads} below, with targets whose differences span $\mathbb R^{d_v}$, has $N=D_k=Hd_k$, $\delta=d_v$ and $|M|=Hd_kd_v$, and so falls one association short of both bounds.

Theorem~\ref{thm:T6B} bounds $(N-1)\delta$, roughly the number of associations times the dimension of their targets, by the number of stored entries. A sparse mask can enlarge the key dimension $D_k$ at fixed $|M|$, which relaxes the bound of Theorem~\ref{thm:T6A}. By Theorem~\ref{thm:T6B}, any additional associations must then have targets of lower affine dimension. Sparsity therefore redistributes the stored entries among the associations, but does not increase the total storage.

\subsection{Multiple heads and the output projection}
\label{sec:heads}
A layer with $H$ heads of size $d_v\times d_k$ corresponds to a block-diagonal mask with $H$ blocks of ones of that size, so that $D_k=Hd_k$, $D_v=Hd_v$ and $|M|=Hd_kd_v$. We split each key into head parts $k_j^{(g)}\in\mathbb R^{d_k}$ and each representation into head parts $u_x^{(g)}\in\mathbb R^{d_v}$, for $g=1,\ldots,H$. Head $g$ then returns the Hebbian read $\sum_j\langle k_j^{(g)},k_i^{(g)}\rangle u^{(g)}_{\pi(j)}$ of its own parts, and the output projection combines the $H$ head reads. Let $N^{\rm heads}_{\rm exact}$ be the largest $N$ for which there exist distinct unit keys, representations, distinct unit targets and an output projection achieving exact reconstruction under every binding.
\begin{corollary}[Multiple heads with an output projection]
\label{thy:cor:heads}\label{cor:heads}
For $d_v\ge2$ and $H$ heads of size $d_v\times d_k$ with a freely chosen output projection,
\[
 Hd_k\le N^{\rm heads}_{\rm exact}\le Hd_k+1 .
\]
\end{corollary}
\begin{proof}
The upper bound is Theorem~\ref{thm:T6A} with $D_k=Hd_k$. For the lower bound, let $N=Hd_k$ and take the keys to be the standard basis vectors of $\mathbb R^{Hd_k}$, so that each key $k_j$ lies in a single head $g(j)$. Choose distinct unit targets $v_1,\ldots,v_N\in\mathbb R^{d_v}$, which is possible since $d_v\ge2$, and store the same encoding of every value in every head, $u^{(g)}_x=v_x/\sqrt H$ for all $g$, so that each $u_x$ is a unit vector. Let $W_O=\sqrt H\,[I\ \cdots\ I]$, which adds the head reads and rescales. At $k_i$, every head $g\ne g(i)$ returns zero because $k_i^{(g)}=0$, while head $g(i)$ returns $u^{(g(i))}_{\pi(i)}=v_{\pi(i)}/\sqrt H$ because its nonzero key parts are orthonormal. Hence $W_OS_\pi k_i=v_{\pi(i)}$.
\end{proof}

Storing each value only in the head of its key fails under some binding, since a binding may assign to that key a value represented in another head. The construction of Corollary~\ref{cor:heads} instead stores an encoding of every value in every head and combines heads through $W_O$. Without an output projection, each coordinate of the read must reproduce the corresponding coordinate of the target on its own, and multiple heads then give at most one association more than a single head.
\begin{corollary}[Multiple heads without an output projection]
\label{thy:cor:noWO}\label{cor:noWO}
Let $d_k,d_v\ge2$ and $N\ge3$, and consider $H$ heads of size $d_v\times d_k$ with unit keys, $W_O=I$ and targets equal to the representations, $v_x=u_x$. If exact reconstruction holds under every binding, then all coordinates of the representations that vary with $x$ lie in a single head, and $N\le d_k+1$. For $H\ge2$ the value $N=d_k+1$ is attained, whereas for $H=1$ exact reconstruction forces $N\le d_k$.
\end{corollary}
\begin{proof}
Since the targets are distinct, some coordinate of some head $g$ varies with $x$. Write $\xi_x$ for this coordinate of $u_x^{(g)}$, and $G^{(g)}$ for the Gram matrix of the key parts $k_1^{(g)},\ldots,k_N^{(g)}$. As $W_O=I$, exact reconstruction in this coordinate reads
\[
 \sum_j(G^{(g)})_{ij}\,\xi_{\pi(j)}=\xi_{\pi(i)}\qquad\text{for every }i\text{ and every }\pi\in S_N .
\]
The scalars $\xi_x$ need not be distinct, but they take at least two values, so for any two keys some binding assigns them values with different $\xi$. The exchange argument in the proof of Lemma~\ref{lem:coefficient-rigidity} therefore still shows that every row of $G^{(g)}-I$ is constant. Since $G^{(g)}$ is symmetric, $G^{(g)}=I+\alpha J$ for some $\alpha\in\mathbb R$. This matrix has eigenvalue $1$ on the zero-sum vectors, with multiplicity $N-1$, and eigenvalue $1+\alpha N$ on $\mathbf1$. As the Gram matrix of $N$ vectors in $\mathbb R^{d_k}$, it has rank at most $d_k$, giving $N-1\le d_k$. To see that no other head varies, observe that nonnegativity of the remaining eigenvalue gives $\alpha\ge-\frac1N$, so for every $i$,
\[
 \|k_i^{(g)}\|^2=1+\alpha\ge1-\frac1N>\frac12,
\]
using $N\ge3$. A unit key cannot have squared norm greater than $\frac12$ in two different heads, so $g$ is the only head with varying coordinates. If $H=1$, then $\|k_i^{(1)}\|=1$ forces $\alpha=0$, so $G^{(1)}=I$ and $N\le d_k$; orthonormal keys attain this (Theorem~\ref{thm:content}).

For $H\ge2$ and $N=d_k+1$, we split the lift of Lemma~\ref{lem:cap-lift} with $\tau=1$ over two heads. Let $s_1,\ldots,s_N$ be the vertices of $\Sigma_{d_k}$, which sum to zero, and let $w_1,\ldots,w_N\in\mathbb R^{d_v}$ be distinct zero-mean unit vectors, such as the vertices of a regular polygon. Give key $i$ the part $\sqrt{1-1/N}\,s_i$ in head $1$, the part $N^{-1/2}e_1$ in head $2$ and zero in the other heads; this is the lifted key of Lemma~\ref{lem:cap-lift} with its first coordinate moved to head $2$. Let $u_x$ have part $w_x$ in head $1$ and zero in the other heads, as for the lifted values with $\tau=1$. Then every head other than head $1$ returns zero, and by Section~\ref{sec:simplex-read} head $1$ returns $(1-1/N)(1+1/d_k)w_{\pi(i)}=w_{\pi(i)}$, since $N=d_k+1$. Hence the concatenated read equals the target $u_{\pi(i)}$.
\end{proof}

For identification with a block-diagonal mask, the cost of placing a value on a key is a sum over heads, so the worst binding is no longer found by sorting. Remark~\ref{rem:oracle-variants}(ii) describes the resulting assignment problem.

\section{Related work}
\label{app:context}\label{sec:related}
\paragraph{Fixed-state sequence models and recall.}
Fast weight programmers
\citep{schlag2021fastweight} identified linear attention with an outer-product memory and introduced
the delta-rule update, whose converged form is the least-squares read of
Section~\ref{sec:content}. DeltaNet \citep{yang2024deltanet}, Gated DeltaNet
\citep{yang2025gateddelta}, Mamba-2 \citep{dao2024mamba2}, test-time-training layers
\citep{sun2024ttt}, Titans \citep{behrouz2025titans} and RWKV-7 \citep{peng2025rwkv7} all replace the
growing cache with a state of fixed size. Our lower bounds concern reads that are linear in the stored values with a binding-independent coefficient matrix, as in Eq.~\eqref{eq:read}; they do not directly cover the nonlinear, data-dependent updates of these architectures. The upper bound of Theorem~\ref{thm:count}, however, applies to any state of these models that is read linearly at the stored keys. Empirically, Zoology and Based \citep{arora2024zoology,arora2024based} showed that
multi-query associative recall predicts the recall gap between such models and softmax, and traded
recall against throughput by varying the state size; \citet{jelassi2024repeat} proved a copying
separation between transformers and state-space models. Permutation-independent retrieval is a worst-case analogue of that benchmark with fixed representations.

\paragraph{Expected reconstruction error.}
Another way to measure associative memory capacity is to ask how accurately a typical collection of representations can be retrieved. \citet{zhong2025associative} study retrieval through a signal-to-noise ratio. For the Hebbian read, the expected-error calculation in \citet{xiao2025capacity} starts from the same interference sum as Eq.~\eqref{eq:read}. In outline, suppose the keys are independently uniform on the unit sphere in $\mathbb R^{d_k}$ and the unit values are independent, centred, and independent of the keys. For a fixed query index $i$ and fixed binding, averaging over the values eliminates the cross terms. Averaging over the keys then gives $\mathbb E\langle k_i,k_j\rangle^2=\frac{1}{d_k}$ for $j\ne i$, and hence
\[
 \mathbb E_{K,V}\|y_i-v_{\pi(i)}\|^2=(N-1)/d_k .
\]
A fixed root-mean-square tolerance thus permits a number of random associations linear in $d_k$. Our superlinear constructions exploit freedoms absent from this average: the lift of Lemma~\ref{lem:cap-lift} shrinks all distances by a common factor, and identification requires only that each target rank first.

\paragraph{Associative memory.}
The Hebbian state analysed here is a correlation-matrix memory
\citep{anderson1970,kohonen1972}; \citet{pike1984} and \citet{humphreys1989} compare such matrix memories with convolution-based and other global-matching models of human memory. Section~\ref{sec:model} situates this read alongside dense associative memories and the connections of attention to modern Hopfield networks and sparse distributed memory \citep{kanerva1988sdm}. For isotropic Gaussian representations, \citet{barnfield2026sharp} establish a sharp threshold for simultaneous top-1 recall when the linear map can depend on the data. \citet{giorlandino2026factual} analyse the corresponding storage threshold through a model with independent sets of competitors and compare learned linear maps with the Hebbian rule. By contrast, in our setting the state is the Hebbian matrix $W_\pi$, determined by the binding rather than fitted to data, and retrieval must succeed for every binding. Even in the probabilistic construction of Appendix~\ref{app:randomunamb}, randomness is used to find one set of values whose distance bounds subsequently hold under every binding. A different
question, how many input-output pairs a trained attention layer can fit
\citep{mahdavi2024memorization,kim2023provable}, concerns fitting rather than what a single state can
hold.

\paragraph{Combinatorial geometry.}
The cross-polytope identification result rests on acute sets of unit vectors.
\citet{danzer1962} bounded non-obtuse sets by $2^d$; \citet{erdos1983acute} gave the first exponentially large acute sets, refuting the conjecture that
the maximum is $2d-1$; \citet{harangi2011acute} and \citet{zakharov2017acute}
improved the base; and \citet{gerencser2019acute} reached the optimal
exponential rate with explicit sets of size $2^{d-1}+1$. See \citet{gerencser2019tooacute} for a
survey and \citet{croft1961} for three dimensions. Angle-bounded sets
\citep{kupavskii2020angle,marinov2021angle} are relevant to the score-gap floor of
Appendix~\ref{thy:T9}. Frame theory \citep{benedetto2003frames,strohmer2003grassmannian}
supplies the tight-frame characterisation behind the tolerance results of Appendix~\ref{app:tolerance}, while spherical packing bounds \citep{rankin1955,shannon1959,kabatiansky1978} provide a related geometric perspective on the size of separated configurations. Closest in spirit to Appendix~\ref{sec:sparse} is \citet{adler2025multihead}, who argue
for multi-head attention from capacity in a setting that includes residual-stream interference,
where ours deliberately excludes it.

\end{document}